\documentclass{article} 
\usepackage{arxiv,times}

\usepackage{amsmath,amsfonts,bm}
\usepackage{amssymb,amsthm,mathtools}

\newtheorem{theorem}{Theorem}
\newtheorem{corollary}[theorem]{Corollary}
\newtheorem{proposition}[theorem]{Proposition}
\newtheorem{assumption}[theorem]{Assumption}

\def\eqref#1{equation~\ref{#1}}

\def\1{\bm{1}}

\DeclareMathAlphabet{\mathsfit}{\encodingdefault}{\sfdefault}{m}{sl}
\SetMathAlphabet{\mathsfit}{bold}{\encodingdefault}{\sfdefault}{bx}{n}

\newcommand{\E}{\mathbb{E}}

\newcommand{\KL}{D_{\mathrm{KL}}}
\newcommand{\Var}{\mathrm{Var}}

\usepackage{hyperref}
\usepackage{url}
\usepackage{fontawesome5} 
\usepackage{url}
\usepackage{booktabs}
\usepackage{siunitx}
\usepackage{caption}
\usepackage{enumitem}
\usepackage{graphicx}
\usepackage{algorithm}
\usepackage{algpseudocode}
\usepackage{tabularx}
\usepackage{adjustbox}
\usepackage{threeparttable}
\usepackage{comment}
\usepackage{xcolor}      
\usepackage{subscript}   
\usepackage{makecell}
\usepackage{multirow}
\usepackage{subcaption}
\usepackage{wrapfig}
\usepackage[percent]{overpic} 
\usepackage{caption}
\usepackage{listings}
\usepackage{xcolor}
\usepackage{microtype}
\usepackage[T1]{fontenc}
\usepackage{titletoc}
\usepackage{capt-of}

\title{Learning from Partially Corrected Labels: A Framework for Human-in-the-Loop Data Curation with Statistical Guarantees}

\author{Ren Yin \textsuperscript{1, 2} \quad
Katsuhiko Ishiguro \textsuperscript{2} \quad
Masaharu Hirose \textsuperscript{2} \quad
Keita Higuchi \textsuperscript{2} \quad
\\
\textsuperscript{1} The University of Tokyo
\quad \textsuperscript{2} SB Intuitions Corp.
}

\newcommand{\Prob}{\mathbb{P}}
\newcommand{\cX}{\mathcal{X}}
\newcommand{\cY}{\mathcal{Y}}
\newcommand{\cF}{\mathcal{F}}
\newcommand{\cG}{\mathcal{G}}
\newcommand{\yt}{\tilde{y}}
\newcommand{\Yt}{\tilde{Y}}

\newcommand{\Rad}{\mathfrak{R}}
\newcommand{\ghat}{\hat{g}}

\iclrfinalcopy

\begin{document}

\maketitle
\begin{abstract}
Large language models rely heavily on high-quality data, making annotation and curation central to their development. As models become more capable, curation is increasingly shifting from labeling from scratch toward reviewing, correcting, or rejecting existing outputs. These workflows naturally produce before/after correction records, a structure largely overlooked in conventional learning from noisy labels. We formalize this setting as \emph{Learning from Partially Corrected Labels} (PCL), where every instance has a potentially noisy label and a subset additionally reveals its correction. We show that this additional observation fundamentally changes identifiability under instance-dependent label noise: while the noise process is generally non-identifiable from noisy labels alone, partial correction pairs make the underlying correction process identifiable under mild audit conditions. Building on this result, we develop a learning framework with finite-sample guarantees, yielding an $O(1/\sqrt{n_e})$-type correction estimation rate under an additional estimation-rate condition. We evaluate PCL across image and text settings, including human-noise benchmarks and historical curation data, and further translate the approach into a real annotation pipeline through a prospective user study. Our results show that correction histories provide reusable supervision for improving downstream learning and data curation, suggesting a promising direction for future human-AI annotation systems.
\end{abstract}

\section{Introduction}
\label{sec:intro}
Artificial intelligence (AI) systems, particularly large language models (LLMs), rely heavily on the quality and composition of training and adaptation data, making data annotation and curation central to modern machine learning~\citep{whang2023data,li2024datacomp,zha2025data}.
Traditionally, large-scale supervision has often been collected by asking human annotators to label examples from scratch, as in crowdsourced language annotation and large-scale image classification~\citep{snow2008cheap,sheng2008get,deng2009imagenet}.
More recently, annotation pipelines increasingly combine machine-generated labels or suggestions with human verification and correction~\citep{kim2024meganno,wang2024human,schroeder2025just}.
Human supervision remains central as models become more capable: instruction-tuning and human-feedback pipelines use human demonstrations, preferences, and feedback to shape model behavior~\citep{ouyang2022training,scheurer2023training}.

At the same time, a growing class of annotation workflows no longer asks humans to construct every label or output from scratch. Instead, humans inspect an existing machine-generated or previously annotated candidate and verify, correct, or reject it~\citep{wang2024human,kim2024meganno}.
Machine translation systems, for example, record system outputs together with translator post edits~\citep{green2013efficacy,domingo2019demonstration}, language-feedback pipelines refine model-generated responses based on human feedback~\citep{scheurer2023training},
and data-cleaning systems iteratively identify and repair problematic records~\citep{krishnan2016activeclean, mahdavi2020baran}.
Such workflows naturally produce a before/after record: an instance \(x\), its original label or output \(\tilde y\), and its revised label \(y\) when corrected. Crucially, this creates paired label observations for the same instance, with both the original and revised labels being observable. 

Prior work has already explored learning from limited verified supervision. \citet{veit2017learning} learn an input-dependent noisy-to-clean label mapping using a residual cleaning network, while \citet{lee2018cleannet} learn transferable image-label correctness scores from human verification. More recently, \citet{tjandra2023leveraging} leverage paired observed and ground-truth labels for instance-dependent label correction, and \citet{li2026human} solicit human corrections for VLM-generated labels.
These studies demonstrate the practical value of correction-based supervision. However, a fundamental statistical question remains: under what conditions do partially observed correction records identify an unrestricted instance-dependent annotation process, and what guarantees can be established for downstream learning?

The central obstacle in learning with noisy labels is the noise transition function
\(
T_{yj}(x)=\Pr(\tilde Y=j\mid Y=y,X=x).
\)
When $T$ does not depend on $x$, corresponding to class-conditional noise, a mature family of correction methods exists. Noise rates or transition matrices can be identified or estimated under conditions such as irreducibility or anchor points~\citep{scott2013classification,liu2015classification},
and, once estimated, can be incorporated into corrected learning objectives~\citep{natarajan2013learning,patrini2017making}.
However, these guarantees rely critically on the corruption mechanism being shared across instances within each class. In practice, annotation errors may depend strongly on the particular instance, with ambiguous or difficult examples being more susceptible to mislabeling~\citep{xia2020part,chen2021beyond,cheng2022instance}. When the transition becomes instance-dependent, $T=T(x)$, the problem is substantially harder: the observed noisy-label distribution generally no longer determines the clean posterior and the transition function separately. With only noisy labels observed, the transition function is not identifiable in general and generic identification at the instance level can require multiple noisy labels per instance~\citep{liu2023identifiability}. Existing approaches therefore recover tractability by imposing additional
structure, such as part-dependent transition models~\citep{xia2020part}, structural causal models~\citep{yao2021instance}, Bayes-label transitions~\citep{yang2022estimating}, or geometric regularity of the instance-dependent transition function~\citep{cheng2022instance}.

We address this question by treating the correction record itself as an observation of the annotation process. Every reviewed instance can reveal not only a clean target $y$, but also the label $\tilde y$ that preceded it on the same instance. Unlike a fresh clean label, the pair $(\tilde y,y)$ therefore contains information about how the original annotation process behaved. We formalize this setting as \emph{Learning from Partially Corrected Labels} (PCL), where every instance carries a potentially noisy label and only a subset additionally reveals its reviewed label. We show that this seemingly small change in observation structure fundamentally changes what can be learned under instance-dependent label noise. While the underlying noise process is generally non-identifiable from noisy labels alone, partially observed correction pairs identify the correction mechanism under mild conditions on how instances are selected for review. 
Based on this result, we develop a learning framework with a finite-sample error bound whose correction-estimation term decreases at an \(O(1/\sqrt{n_e})\)-type rate under an additional estimation rate condition.
We then evaluate PCL on human-noise benchmarks and historical curation data, showing that correction histories contain reusable learning signal for both downstream learning and selective data curation. Finally, motivated by the same principle of reusing historical correction records, we investigate a real-world human-in-the-loop annotation workflow and conduct a prospective user study to evaluate its practical utility.

\section{Learning from Partially Corrected Labels}
\label{sec:method}
We introduce the partially corrected labels (PCL) setting as an observation model for learning from historical label corrections. We formalize the observed data and learning objective, define the correction posterior together with the audit assumptions used in the subsequent analysis, and characterize how partial corrections change the identifiability of instance-dependent label noise. Building on this structure, we then develop learning procedures and establish finite-sample guarantees.

\subsection{Setting and Correction Posterior}
Let $\cX$ denote the instance space and $\cY=\{1,\dots,K\}$ the label space, and let $\mathcal{D}$ be the joint distribution over $\cX\times\cY$. Nature draws
\(
(X,Y)\sim\mathcal{D}
\)
with clean posterior
\(
\eta_y(x):=\Prob(Y=y\mid X=x).
\)
An annotation process produces a potentially noisy label $\Yt$ via the instance-dependent transition
\(
T_{yj}(x):=\Prob(\Yt=j\mid Y=y,X=x),
\)
inducing the noisy-label marginal
\(
\mu_j(x):=\Prob(\Yt=j\mid X=x)
=\sum_{y\in\cY}\eta_y(x)T_{yj}(x).
\)
Some instances are reviewed. Let $O\in\{0,1\}$ indicate whether review reveals the clean label, with propensity
\(
\pi(x,\yt,y):=\Prob(O=1\mid X=x,\Yt=\yt,Y=y),
\)
and marginal review propensity
\(
\pi(x,\yt):=\Prob(O=1\mid X=x,\Yt=\yt).
\)
The learner observes
\(
(X,\Yt,O,O\cdot Y).
\)
If $O=1$, $(x,\yt,y)$ is observed; otherwise only $(x,\yt)$ is observed. Review may leave the label unchanged ($\yt=y$).
Given $N$ i.i.d.\ observations, let
\(
n_\mathrm{e}:=\sum_{i=1}^{N}o_i
\)
denote the number with revealed clean labels. Our goal is to learn a predictor $f\in\mathcal{F}$ with small clean risk
\(
R(f):=\E_{(X,Y)\sim\mathcal{D}}[\ell(f(X),Y)],
\)
where $\ell$ is bounded by $\bar{\ell}$.

The central object in PCL is the \emph{correction posterior}, \(
g_y(x,\yt)
:=
\Prob(Y=y\mid X=x,\Yt=\yt),
\)
which describes the distribution of the clean label given the instance and its observed noisy label. Intuitively, $g$ characterizes how an observed label should be corrected in the context of the particular instance.
Whether this correction posterior can be learned from reviewed examples depends on how instances are selected for review. We distinguish two regimes. In a \emph{solicited-audit} design, the system selects instances
for verification based only on observed information, such as $(x,\yt)$. In a \emph{voluntary-correction} regime, annotators may instead intervene because they notice that the displayed label is incorrect, so the review probability may additionally depend on the unknown clean label $y$.

\begin{assumption}[EAR with Coverage]
\label{ass:ear-cov}
The review mechanism satisfies:
{
\renewcommand{\labelenumi}{(\roman{enumi})}
\begin{enumerate}
\setlength{\itemsep}{0pt}
\setlength{\parskip}{0pt}
\setlength{\parsep}{0pt}
\setlength{\topsep}{2pt}

\item \emph{Edits at random (EAR):}
\(
\pi(x,\yt,y)=\pi(x,\yt)
\)
for $P_{X,\Yt,Y}$-almost every $(x,\yt,y)$.

\item \emph{Coverage:}
there exists $\pi_{\min}>0$ such that
\(
\pi(x,\yt)\geq\pi_{\min}
\)
for $P_{X,\Yt}$-almost every $(x,\yt)$.

\end{enumerate}
}
\end{assumption}

The first condition, \emph{Edits at Random} (EAR), rules out
outcome-dependent review conditional on $(X,\Yt)$, while the second ensures that
every relevant $(x,\yt)$ region can be reviewed. Randomized audits with a positive audit probability satisfy both
conditions by construction. Voluntary corrections, in contrast, may
violate EAR; we revisit this setting in
Section~\ref{sec:selective}.

\subsection{From Non-identifiability to Identification}
\label{sec:identification-main}
We begin with the negative result that motivates PCL. Consider the binary case, and write the clean posterior as
\(
\eta(x):=\Prob(Y=1\mid X=x),
\)
the instance-dependent flip probabilities as
\(
e_1(x):=\Prob(\Yt=0\mid Y=1,X=x)\), \(e_0(x):=\Prob(\Yt=1\mid Y=0,X=x)
\),
and the noisy-label marginal as
\(
\mu(x)
:=
\Prob(\Yt=1\mid X=x)
=
(1-e_1(x))\eta(x)+e_0(x)(1-\eta(x)).
\)

\begin{theorem}[Non-identifiability from noisy labels alone]
\label{thm:negative}
Suppose only $(X,\Yt)$ is observed, with noisy-label marginal $\mu(\cdot)$.
For every measurable pair $(e_0,e_1)$ satisfying
\(
e_0(x)+e_1(x)<1
\),
\(
e_0(x)\leq \mu(x)\leq 1-e_1(x)
\)
pointwise, the clean posterior
\(
\eta(x)
=
\frac{\mu(x)-e_0(x)}
     {1-e_0(x)-e_1(x)}
\)
defines a valid instance-dependent noise model that induces exactly the
same observed law of $(X,\Yt)$.
Consequently, the observed distribution is compatible with a continuum of
latent clean-label and noise models. Distinct compatible models may disagree
on both the Bayes classifier and the clean risk $R(f)$ of a fixed predictor.
In particular, for any $\varepsilon\in(0,\tfrac12)$, setting
$A_\varepsilon=\{x:\tfrac12<\mu(x)<\tfrac{1+\varepsilon}{2}\}$,
$e_0=\varepsilon\mathbf{1}_{A_\varepsilon}$, and $e_1=0$ yields an
observationally equivalent model with the opposite Bayes label on $A_\varepsilon$.
\end{theorem}

Theorem~\ref{thm:negative} shows that the difficulty is not merely estimation error: the observed noisy-label distribution itself does not determine the underlying clean problem. See Appendix~\ref{app:negative} for the proof. Intuitively, $\mu(x)$ provides only one observable quantity
at each $x$, while $\eta(x)$, $e_0(x)$, and $e_1(x)$ remain jointly unknown. Anchor-point and irreducibility conditions can resolve this ambiguity under class-conditional noise, where the transition is a single matrix, but not for an unrestricted instance-dependent transition function. Indeed,
\citet{liu2023identifiability} show that generic instance-level identification from noisy labels alone requires multiple noisy labels per instance. PCL, however, changes the observation structure: on a reviewed subset, the learner observes the original noisy label together with its clean correction. The next result shows that, under Assumption~\ref{ass:ear-cov}, this additional pairing is sufficient to resolve the ambiguity above.

\begin{theorem}[Identification from Partial Corrections]
\label{thm:ident}
Under EAR in Assumption~\ref{ass:ear-cov}, for $P_{X,\Yt}$ almost every
$(x,\yt)$ with $\pi(x,\yt)>0$ and every $y\in\cY$,
\begin{equation}
\Prob(Y=y\mid X=x,\Yt=\yt,O=1)=g_y(x,\yt).
\label{eq:mar-key}
\end{equation}
If the coverage condition in Assumption~\ref{ass:ear-cov} also holds, the observed law identifies:
\begin{enumerate}[label=(\roman*),leftmargin=*,nosep]
    \item 
    the correction posterior $g_y(x,\yt)$ $P_{X,\Yt}$-almost everywhere;
    \item 
    the clean posterior $\eta_y(x)=\sum_{j\in\cY}g_y(x,j)\mu_j(x)$;
    \item 
    wherever $\eta_y(x)>0$, the instance-dependent transition $T_{yj}(x)=g_y(x,j)\mu_j(x)/\eta_y(x)$ ;
    \item for every measurable $f$ and bounded loss, the clean risk
    \begin{equation}
    R(f)=
    \E_{X,\Yt}\!\left[
    \sum_{y\in\cY}g_y(X,\Yt)\ell(f(X),y)
    \right].
    \label{eq:correction-risk}
    \end{equation}
\end{enumerate}
In particular, $R(f)$ is identified without recovering or inverting $T$.
\end{theorem}

See  Appendix~\ref{app:ident} for the proof. Eq.~\ref{eq:mar-key} gives the key operational consequence of the
theorem: on reviewed instances, predicting the revealed clean label from
$(X,\Yt)$ is an ordinary supervised learning problem whose target is
exactly the population correction posterior $g$. EAR allows this
conditional relationship to be transported from the reviewed subset to
the full population, while coverage ensures that no region of
$(X,\Yt)$ is systematically unobserved.

\subsection{Learning with an Estimated Correction Posterior}
\label{sec:learning}
The identification result provides a statistical foundation for a two-stage correction strategy, related to earlier label-cleaning approaches~\citep{veit2017learning, tjandra2023leveraging}. Rather than claiming novelty in the two-stage procedure itself, our goal is to characterize its statistical properties under partial auditing, including identifiability and finite-sample learning guarantees. Let
\(
\mathcal{S}
=
\{(x_i,\yt_i,o_i,o_i y_i)\}_{i=1}^N
\)
denote the full pool, and let
\(
\mathcal{S}_\mathrm{e}
=
\{(x_i,\yt_i,y_i):o_i=1\}
\)
be the reviewed subset of size $n_\mathrm{e}$.
We first estimate how the observed label should be corrected conditional on the instance. Specifically, we fit $\ghat\in\cG$ to predict $Y$ from $(X,\Yt)$ on the reviewed subset:
\(
\ghat
\in
\arg\min_{q\in\cG}
-\frac{1}{n_\mathrm{e}}
\sum_{i:o_i=1}
w_i
\log q_{y_i}(x_i,\yt_i),
\)
where $\mathcal{G}$ is a class of candidate correction models, $w_i=1$ under uniform audits and $w_i\propto1/\pi(x_i,\yt_i)$ may be used when review propensities vary and are known. Under EAR, the reviewed conditional distribution has the same target $g$ as the full population; the weighting additionally accounts for
nonuniform representation of $(X,\Yt)$ in the reviewed subset.

For every instance, $\ghat(x_i,\yt_i)$ provides an instance-specific soft
distribution over the clean label. We therefore replace the observed noisy
label by this estimated correction posterior and minimize the resulting
empirical clean-risk surrogate over all $N$ instances:
\begin{equation}
\hat f
\in
\arg\min_{f\in\cF}
\hat R_{\ghat}(f),
\qquad
\hat R_{\ghat}(f)
:=
\frac1N
\sum_{i=1}^N
\sum_{y\in\cY}
\ghat_y(x_i,\yt_i)
\ell(f(x_i),y).
\label{eq:pcl-erm}
\end{equation}
Thus, the $n_\mathrm{e}$ reviewed examples are used to learn how labels should be
corrected, while the resulting correction is propagated to the entire pool.
If the true $g$ were known, Eq.~\ref{eq:correction-risk} implies that
$\hat R_g(f)$ is an unbiased estimate of  $R(f)$ using all
$N$ samples rather than only the reviewed subset. In the finite-sample
setting, the remaining error comes from two sources: estimating
$g$ from $n_\mathrm{e}$ corrections and estimating the corrected risk from $N$
pool samples. For the analysis below, \(\hat g\) is fit on an independent split; in practice, we use cross-fitting~\citep{chernozhukov2018double} to retain data efficiency.

\begin{theorem}[Learning with an estimated correction posterior]
\label{thm:erm}
Let $\ell\in[0,\bar{\ell}]$, and let $\ghat$ be fixed independently of the
pool used in Eq.~\ref{eq:pcl-erm}. With probability at least $1-\delta$,
\begin{equation}
\sup_{f\in\cF}\left|\hat R_{\ghat}(f)-R(f)\right|
\leq
\bar{\ell}\,\E_{X,\Yt}\!\left[\|\ghat(X,\Yt)-g(X,\Yt)\|_1\right]
+2\sum_{y\in\cY}\Rad_N(\ell_y\circ\cF)
+\bar{\ell}\sqrt{\frac{\log(2/\delta)}{2N}}.
\label{eq:uniform}
\end{equation}
where
$\ell_y\circ\cF
=
\{x\mapsto\ell(f(x),y):f\in\cF\}$.
Consequently,
\(
R(\hat f)
\leq
\inf_{f\in\cF}R(f)
+
2\times\textnormal{(right-hand side of Eq.~\ref{eq:uniform})}.
\)

If $\ghat$ additionally satisfies
$\E\|\ghat-g\|_1
=O(\sqrt{d_{\cG}/n_\mathrm{e}})$
in expectation over the correction sample, then the
expected excess risk is
$O(\sqrt{d_{\cG}/n_\mathrm{e}}
+\sqrt{\mathrm{Comp}(\cF)/N})$,
provided the downstream complexity term has the stated order.
Under misspecification, the correction-estimation error
additionally includes the approximation term
$\E\|g_{\cG}^{\star}-g\|_1$,
where $g_{\cG}^{\star}$ is the population KL projection
of $g$ onto $\cG$.
\end{theorem}

See Appendix~\ref{app:erm} for the proof.
Theorem~\ref{thm:erm} makes the role of the two sample sizes explicit:
$n_\mathrm{e}$ controls how accurately the correction posterior is learned, whereas
$N$ controls concentration of the corrected downstream risk. In the regime
of primary interest, $n_\mathrm{e}\ll N$, the audit fraction may therefore vanish
while consistency remains possible, provided that $n_\mathrm{e}\rightarrow\infty$.

The plug-in objective above is the learning rule used by PCL. When $\pi$
is known, the same observation model also admits standard IPW
\citep{horvitz1952generalization} and doubly robust (DR)
\citep{bang2005doubly} estimators for the clean risk of a fixed predictor;
their definitions, variance properties, and synthetic validation are given
in Appendix~\ref{app:dr} and~\ref{app:risk-estimators}. Beyond risk estimation, correction
pairs retain both noisy and clean labels on the same instance, providing
the same Fisher information about clean-label parameters as a fresh clean
label while additionally informing the annotation mechanism; see
Appendix~\ref{app:fisher}.

\subsection{Selective Review}
\label{sec:selective}

The identification result relies on both components of
Assumption~\ref{ass:ear-cov}. If coverage fails, e.g.,
$\pi(x,\yt)\in\{0,1\}$ under deterministic review, Eq.~\ref{eq:mar-key}
identifies $g$ only on the reviewed region $\{\pi=1\}$; $g$ remains
unconstrained on $\{\pi=0\}$. A small randomized audit probability over all
$(x,\yt)$ restores coverage.
A different failure occurs under voluntary correction, where review may
depend on the unknown clean label $y$. In this case EAR fails and reviewed examples can over-represent errors. Writing
\(
\tilde g_y(x,\yt):=
\Prob(Y=y\mid X=x,\Yt=\yt,O=1),
\)
Bayes' rule gives
\begin{equation}
\tilde g_y(x,\yt)
=
\frac{\pi(x,\yt,y)g_y(x,\yt)}
{\sum_{y'\in\cY}\pi(x,\yt,y')g_{y'}(x,\yt)}.
\label{eq:mnar-tilt}
\end{equation}
Thus $\tilde g$ is generally a selection-biased version of $g$.
Without restrictions on $\pi(x,\yt,y)$, $g$ is not identified; with known
relative propensities,
\(
g_y(x,\yt)\propto
\tilde g_y(x,\yt)/\pi(x,\yt,y),
\)
whereas bounded review-odds ratios yield sensitivity bounds when the
selection mechanism is unknown. Formal results are given in
Appendix~\ref{app:mnar}. In practice, a small set of randomly audited logs can be integrated with voluntary corrections to construct an unbiased baseline.

\section{Experiments}
\label{sec:experiments}
We evaluate PCL in three stages of increasing realism.
First, a controlled synthetic testbed with known clean and corruption mechanisms allows us to directly examine the theoretical predictions in Section~\ref{sec:method} (Section~\ref{sec:ex1}).
Second, we evaluate PCL on real-world noisy-label benchmarks across image and text domains to test whether the estimated correction posterior improves downstream learning under human annotation noise (Section~\ref{sec:ex2}).
Finally, we study a live human-in-the-loop curation pipeline, first testing whether historical correction records contain reusable predictive signal and then evaluating their use prospectively in the deployed workflow (Section~\ref{sec:real-world-curation}).

\subsection{Controlled Validation of Correction Posterior}
\label{sec:ex1}

\paragraph{Data generation and setting.}
We use a controlled one-dimensional testbed in which the clean posterior and the instance-dependent corruption process are known analytically.
We draw
$
X\sim\mathrm{Unif}([-3,3])
$, 
$
\eta(x)=\Pr(Y=1\mid X=x)=\sigma\!\left(3(x^2-1)\right)
$,
so that the clean Bayes decision boundaries lie at $x=\pm1$.
To introduce localized asymmetric corruption, we use Gaussian-shaped noise bumps centered near the two decision boundaries, with $1\!\to\!0$ errors concentrated near the left boundary and $0\!\to\!1$ errors near the right.
The exact corruption functions and additional testbed details are given in Appendix~\ref{app:testbed}.
We estimate the correction posterior \(g\) using three model classes of increasing flexibility: a quadratic logistic model (\(d_{\cG}=6\)), a logistic model with a cubic spline basis (\(d_{\cG}=20\)), and a logistic model with Gaussian random Fourier features (\(d_{\cG}=602\)).
All model classes and hyperparameters are fixed before evaluation.
For the rate experiment, we directly sample $n_\mathrm{e}$ independent correction triples $(X,Y,\Yt)$ from the population for each edit budget and average results over 20 independent seeds.
Under constant-propensity EAR, this is precisely the distribution of the reviewed sample conditional on its realized size $n_\mathrm{e}$.
Correction-posterior error is measured in the population norm appearing in Theorem~\ref{thm:erm},
\(
\mathcal E(\ghat)
=
\E_{X,\Yt}
\left[
\left\|
\ghat(X,\Yt)-g(X,\Yt)
\right\|_1
\right],
\)
and is evaluated by numerical quadrature rather than by a finite test set.

\begin{figure}[t]
\centering
\includegraphics[width=\textwidth]{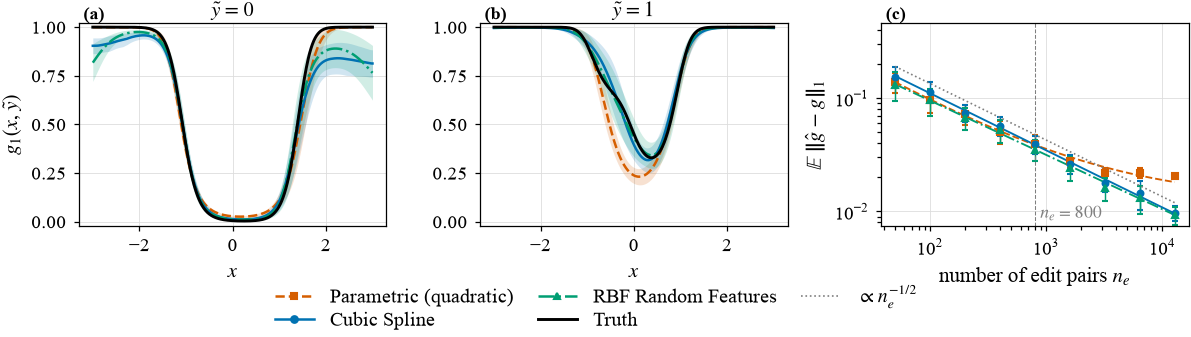}
\caption{
\textbf{Correction-posterior recovery under edits at random.}
\textbf{(a,b)} Estimated correction posteriors $g(x, \yt)$ at $n_\mathrm{e}=800$ for the two observed-label branches (Panel(a): $\yt=0$, (b): $\yt=1$), averaged over 20 seeds.
The quadratic model shows systematic shape error, whereas the spline and RBF estimators more closely track the population target.
\textbf{(c)} Population vector-$L^1$ error versus edit budget.
Solid curves show fits of $c n_\mathrm{e}^{-\hat\alpha}+\hat\varepsilon_{\cG}$; the dotted line has slope $-1/2$.
Error bars denote one standard deviation over 20 seeds.
}
\label{fig:e1-rate}
\end{figure}

\paragraph{Results.}
Figure~\ref{fig:e1-rate} first evaluates the correction-estimation component of Theorem~\ref{thm:erm}.
For a well-specified finite-dimensional model, under an additional estimation-rate condition, the bound yields
\(
\E\|\ghat-g\|_1
=
O\!\left(\sqrt{\frac{d_{\cG}}{n_\mathrm{e}}}\right),
\)
while misspecification contributes an additional model-class approximation term.
We therefore fit the empirical error curves to
\(
\mathrm{err}(n_\mathrm{e})
=
c n_\mathrm{e}^{-\alpha}
+
\varepsilon_{\cG}.
\)
At $n_\mathrm{e}=800$, the quadratic estimator fails to capture the local shape of the true correction posterior, particularly around the decision boundaries, whereas the spline and RBF estimators track the target more closely.
Across edit budgets, the fitted convergence rates are close to the parametric reference rate of \(n_\mathrm{e}^{-1/2}\) for all three model classes, with bootstrap confidence intervals containing the reference exponent \(1/2\).
At larger budgets, however, the misspecified quadratic model levels off at a nonzero error floor while the more flexible estimators continue to improve.
Overall, the results are consistent with the two components of the theoretical bound: a sampling-error term that decreases with $n_\mathrm{e}$ and a model-dependent approximation term that becomes dominant under misspecification.
Complete model specifications, rate estimates and confidence intervals are reported in Appendix~\ref{app:testmodel} and~\ref{app:testsweep}.
We further examine departures from the review assumptions in
Appendices~\ref{app:testcoverage} and~\ref{app:testselection}.
Under selective review, randomized exploration restores coverage at the
cost of reallocating a fixed finite audit budget; under error-triggered
MNAR review, unweighted correction-posterior fitting becomes
selection-biased, whereas inverse-propensity weighting with known review
propensities substantially reduces this bias.
Appendix~\ref{app:risk-estimators} separately validates the plug-in,
IPW, and doubly robust clean-risk estimators under known audit
propensities.

\subsection{Learning Under Real Human Label Noise}
\label{sec:ex2}
The controlled experiments in Section~\ref{sec:ex1} isolate correction-posterior estimation when the data-generating process is known. We next ask whether paired corrections remain useful under real human label noise. Our experiments address two questions: whether correcting the \emph{same instance} provides information beyond collecting the same number of clean labels on fresh instances, and how PCL compares with established trusted-data and noisy-label methods, including whether its correction signal complements robust learning. We further study the difficulty of correction-posterior estimation in extreme label spaces in Appendix~\ref{app:allenoise}.
For a noisy training pool of size $N$ and audit fraction $\rho=\frac{n_\mathrm{e}}{N}$, PCL observes $(x,\tilde y)$ for all examples and additionally receives $y$ on the $n_\mathrm{e}$ audited instances. Trusted-data methods receive the same audited subset, while noisy-label methods use only the original noisy pool.

\paragraph{Benchmarks and models.}
We evaluate on CIFAR-10N and CIFAR-100N~\citep{wei2022learning},
AlleNoise~\citep{raczkowska25a}, and a paired-training adaptation of
Clothing1M~\citep{xiao2015learning}.
For CIFAR-10N, we consider both the \emph{Aggregate} annotations and the more
challenging \emph{Worst} annotations.
The CIFAR-N experiments use PreAct ResNet-18~\citep{he2016identity} models trained from scratch.
Clothing1M uses an ImageNet-pretrained ResNet-50~\citep{he2016deep}.
AlleNoise uses a four-layer Transformer~\citep{vaswani2017attention} trained from scratch. 
Complete data construction, model architectures, optimization settings, and
baseline implementations are given in Appendix~\ref{app:benchconfig}.
For DivideMix, Table~\ref{tab:e2b} reports a trusted-data adaptation that uses the available audited labels, ensuring a matched-audit comparison with PCL. We additionally evaluate audit-free DivideMix and conduct ablations under different training recipes in Appendix~\ref{app:dividemix_ablation}.

\begin{figure}[t]
    \centering
    \includegraphics[width=0.8\textwidth]
        {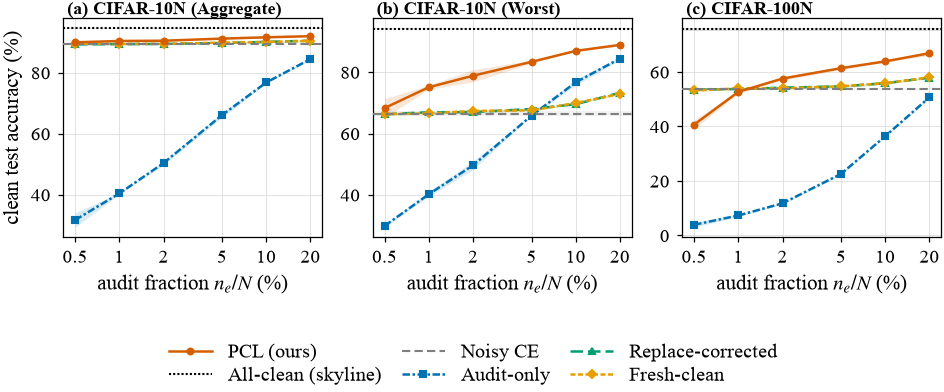}
    \caption{
        \textbf{Value of same-instance correction pairs.}
        Clean test accuracy as the audit fraction $\rho$ increases on
        CIFAR-10N Aggregate, CIFAR-10N Worst, and CIFAR-100N.
        PCL observes paired $(\tilde y,y)$ corrections on audited examples,
        whereas the comparison policies either discard the original noisy
        label or spend the same clean-label budget on different instances.
        The dotted line denotes the all-clean skyline.
        Results show means over three random seeds; error bars denote one
        standard deviation.
    }
    \label{fig:real-noise-audit-sweep}
\end{figure}

\paragraph{Does same-instance pairing provide additional information?}
We isolate the value of the observation structure by comparing PCL with four information-matched alternatives in Figure~\ref{fig:real-noise-audit-sweep}: ordinary noisy-label training (Noisy CE), training only on the audited clean subset (Audit-only), replacing audited noisy labels by their corrections (Replace-corrected), and collecting the same number of clean labels on disjoint fresh instances (Fresh-clean). The all-clean model is shown only as a skyline.

The three CIFAR-N settings reveal different regimes.
On CIFAR-10N Aggregate, noisy-label training is already strong, leaving limited headroom, although PCL still improves with the audit fraction.
The benefit of pairing is clearer on CIFAR-10N Worst, where PCL increasingly separates from Replace-corrected and Fresh-clean as more edit pairs become available.
This suggests that paired corrections provide reusable information about the relation between noisy and clean labels, beyond simply repairing audited examples or adding the same number of clean labels.
CIFAR-100N highlights the finite-sample cost of estimating a richer correction posterior.
PCL can underperform simpler uses of trusted labels at very small audit fractions, but improves substantially with additional edit pairs.
This is qualitatively consistent with the correction-estimation term in Theorem~\ref{thm:erm}: positive coverage ensures identification, while accurate estimation of an instance-dependent correction posterior still requires sufficient paired supervision.

To isolate the contribution of \(\tilde y\), we compare correction models estimating \(\hat g(y\mid\tilde y)\), \(\hat g(y\mid x)\), and \(\hat g(y\mid x,\tilde y)\) under matched audit subsets and downstream training procedures. The full model outperforms the \(x\)-only variant in 8 of 9 configurations and the noisy-label-only variant in all 9. The improvement is particularly pronounced on CIFAR-100N. These results support the empirical benefit of conditioning on both the instance and its original noisy label. Full results and experimental controls are provided in Appendix~\ref{app:conditioning_ablation}.

\begin{table}[t]
    \centering
    \footnotesize
    \setlength{\tabcolsep}{3pt}
    
    \resizebox{\linewidth}{!}{%
        \begin{tabular}{ll c cccc ccc cc c}
            \toprule
            \multirow{2}{*}[-0.5ex]{Dataset} 
            & \multirow{2}{*}[-0.5ex]{$\rho$} 
            & \multirow{2}{*}[-0.5ex]{Noisy CE} 
            & \multicolumn{4}{c}{Baselines \& SOTA} 
            & \multicolumn{3}{c}{Correction-pair baselines} 
            & \multicolumn{2}{c}{Ours} 
            & \multirow{2}{*}[-0.5ex]{All-clean} \\
            \cmidrule(lr){4-7} \cmidrule(lr){8-10} \cmidrule(lr){11-12}
            
            & & 
            & GLC & L2RW & DivideMix & BLTM 
            & \begin{tabular}{@{}c@{}}Label \\ cleaning\end{tabular} 
            & CleanNet 
            & \begin{tabular}{@{}c@{}}Alignment \\ set\end{tabular} 
            & PCL 
            & \begin{tabular}{@{}c@{}}PCL + \\ DivideMix\end{tabular} & \\
            \midrule

            \multirow{3}{*}{CIFAR-10N (Agg)}
            & 1\%  & \multirow{3}{*}{89.33$_{0.19}$} & 89.63$_{0.18}$ & \textbf{90.72}$_{0.30}$ & 89.39$_{0.81}$ & 89.59$_{0.21}$ & 89.78$_{0.24}$ & 90.69$_{0.17}$ & 69.58$_{1.30}$ & 90.20$_{0.27}$ & 89.56$_{0.73}$ & \multirow{3}{*}{94.41$_{0.21}$} \\
            & 5\%  & & 90.02$_{0.10}$ & 90.90$_{0.11}$ & 90.02$_{0.19}$ & 89.64$_{0.18}$ & 90.02$_{0.11}$ & \textbf{91.49}$_{0.17}$ & 85.35$_{0.95}$ & 91.14$_{0.12}$ & 89.71$_{0.20}$ & \\
            & 10\% & & 90.00$_{0.31}$ & 90.94$_{0.11}$ & 90.71$_{0.33}$ & 89.12$_{0.39}$ & 90.20$_{0.28}$ & \textbf{92.03}$_{0.35}$ & 89.90$_{0.14}$ & 91.75$_{0.09}$ & 90.69$_{0.43}$ & \\

            \addlinespace[3pt]
            \multirow{3}{*}{CIFAR-10N (Worst)}
            & 1\%  & \multirow{3}{*}{66.72$_{0.27}$} & 72.11$_{0.51}$ & 80.86$_{0.12}$ & \textbf{88.52}$_{0.84}$ & 68.84$_{1.92}$ & 68.54$_{1.29}$ & 68.28$_{0.79}$ & 55.27$_{0.62}$ & 74.78$_{1.58}$ & 86.27$_{0.23}$ & \multirow{3}{*}{94.38$_{0.06}$} \\
            & 5\%  & & 74.12$_{0.31}$ & 82.28$_{0.34}$ & 90.06$_{0.38}$ & 65.98$_{1.19}$ & 69.03$_{1.55}$ & 80.44$_{1.77}$ & 81.11$_{0.36}$ & 83.33$_{0.90}$ & \textbf{90.31}$_{0.24}$ & \\
            & 10\% & & 75.60$_{0.44}$ & 82.51$_{0.19}$ & 90.84$_{0.53}$ & 54.76$_{3.42}$ & 71.22$_{0.48}$ & 82.85$_{1.03}$ & 86.92$_{0.23}$ & 86.63$_{0.03}$ & \textbf{91.21}$_{0.49}$ & \\

            \addlinespace[3pt]
            \multirow{3}{*}{CIFAR-100N}
            & 1\%  & \multirow{3}{*}{53.69$_{0.25}$} & 53.59$_{0.56}$ & 56.97$_{0.29}$ & \textbf{65.04}$_{0.90}$ & 52.77$_{0.86}$ & 52.98$_{0.47}$ & 54.37$_{0.44}$ & 15.02$_{6.09}$ & 52.58$_{0.75}$ & 63.05$_{0.60}$ & \multirow{3}{*}{76.04$_{0.38}$} \\
            & 5\%  & & 56.34$_{0.02}$ & 57.84$_{0.14}$ & 66.41$_{0.29}$ & 53.53$_{0.56}$ & 54.05$_{0.94}$ & 55.24$_{0.33}$ & 36.78$_{1.44}$ & 61.46$_{0.27}$ & \textbf{67.27}$_{0.16}$ & \\
            & 10\% & & 57.89$_{0.26}$ & 58.19$_{0.43}$ & 67.56$_{0.11}$ & 53.76$_{0.47}$ & 56.13$_{0.31}$ & 57.84$_{0.33}$ & 49.56$_{0.79}$ & 63.72$_{0.39}$ & \textbf{68.76}$_{0.26}$ & \\

            \addlinespace[3pt]
            \multirow{3}{*}{AlleNoise}
            & 1\%  & \multirow{3}{*}{61.46$_{0.12}$} & 47.20$_{2.78}$ & 60.34$_{0.18}$ & 60.96$_{0.21}$ & \textbf{62.47}$_{0.23}$ & 61.60$_{0.06}$ & 61.25$_{0.07}$ & 17.80$_{1.96}$ & 27.59$_{1.59}$ & 41.64$_{0.71}$ & \multirow{3}{*}{71.99$_{0.03}$} \\
            & 5\%  & & 56.65$_{0.23}$ & 60.47$_{0.07}$ & 62.37$_{0.02}$ & \textbf{63.21}$_{0.49}$ & 62.02$_{0.25}$ & 63.05$_{0.29}$ & 40.93$_{0.61}$ & 56.24$_{0.26}$ & 56.63$_{0.41}$ & \\
            & 10\% & & 64.25$_{0.54}$ & 60.92$_{0.17}$ & 62.96$_{0.02}$ & 63.68$_{0.28}$ & 62.59$_{0.11}$ & 64.92$_{0.68}$ & 56.06$_{0.20}$ & \textbf{66.54}$_{0.17}$ & 65.51$_{0.19}$ & \\

            \addlinespace[3pt]
            \multirow{3}{*}{Clothing1M}
            & 1\%  & \multirow{3}{*}{57.13$_{0.41}$} & 64.32$_{1.16}$ & 66.31$_{0.38}$ & 62.94$_{1.02}$ & 61.59$_{0.11}$ & 55.61$_{0.37}$ & 57.14$_{0.27}$ & 56.40$_{1.16}$ & 63.16$_{1.23}$ & \textbf{67.24}$_{1.23}$ & \multirow{3}{*}{76.30$_{0.38}$} \\
            & 5\%  & & 65.45$_{0.10}$ & 66.51$_{0.46}$ & 65.63$_{0.29}$ & 61.60$_{0.68}$ & 58.16$_{1.23}$ & 62.87$_{3.01}$ & 65.34$_{0.47}$ & 69.75$_{0.88}$ & \textbf{72.35}$_{0.56}$ & \\
            & 10\% & & 66.57$_{0.64}$ & 66.67$_{0.72}$ & 68.05$_{0.35}$ & 61.89$_{0.24}$ & 57.52$_{1.31}$ & 67.11$_{0.50}$ & 68.35$_{0.82}$ & 71.93$_{0.42}$ & \textbf{73.04}$_{0.26}$ & \\

            \bottomrule
        \end{tabular}%
    }
    \caption{
    \textbf{Comparison with noisy-label and trusted-data baselines.}
    Clean test accuracy (\%), mean $\pm$ one standard deviation (in subscript) over seeds, at audit rates $\rho=\frac{n_{\mathrm e}}{N}$. 
    All methods use the same audited subset. Correction-pair baselines, PCL, and PCL+DivideMix additionally use paired corrections $(\tilde y,y)$. 
    Best non-skyline result per row in bold.
    }
    \label{tab:e2b}
\end{table}

\paragraph{Comparison with established noisy-label and trusted-data methods.}
We compare against GLC~\citep{hendrycks2018using}, L2RW~\citep{ren2018learning}, DivideMix~\citep{Li2020DivideMix}, and BLTM~\citep{yang2022estimating}, covering trusted-data correction, meta-reweighting, robust noisy-label learning, and instance-dependent transition modeling. We additionally include correction-pair baselines: label cleaning~\citep{veit2017learning}, CleanNet~\citep{lee2018cleannet}, and the alignment-set method~\citep{tjandra2023leveraging}. Implementation details are provided in Appendix~\ref{app:benchconfig}.

Table~\ref{tab:e2b} reveals different regimes in which correction-based learning is effective. Compared with correction-pair baselines, PCL performs favorably on Clothing1M and CIFAR-100N, particularly as more corrections become available. On CIFAR-10N Worst, PCL outperforms label cleaning and CleanNet, while remaining competitive with the alignment-set method. In contrast, on CIFAR-10N Aggregate, where noisy-label training is already strong, CleanNet slightly outperforms PCL, suggesting limited room for improvement.

At small audit rates, PCL can underperform simpler trusted-data or robust-learning methods. This limitation is particularly pronounced on AlleNoise, where the large label space makes correction-posterior estimation challenging, although PCL achieves the best non-skyline performance at 10\% audits (Appendix~\ref{app:allenoise}). Correction-pair supervision can also complement robust learning: combining PCL with DivideMix improves performance on Clothing1M and CIFAR-100N at moderate and higher audit rates, although the gains are not uniform across datasets.

Overall, these results suggest that correction pairs provide reusable supervision that can complement existing noisy-label learning methods, rather than universally outperforming them. Their practical benefit depends on the available correction budget and the difficulty of estimating the instance-dependent correction posterior, consistent with our theoretical analysis.

\subsection{Real-World Human-in-the-Loop Data Curation}
\label{sec:real-world-curation}

The experiments above establish that paired corrections provide useful
supervision for downstream learning, but evaluate corrections only offline.
We next ask whether information learned from historical corrections can
improve the curation process that generates them.
We study an existing Japanese-language annotation pipeline in which
reviewers accept, edit, or reject machine-generated multiple-choice
questions (MCQs), and evaluate a history-informed workflow prospectively.
System protocols and implementation details are provided in
Appendix~\ref{app:system} and Appendix~\ref{app:clustering}.

Our formal analysis treats the pre-review output as $\tilde{Y}$ and its
reviewed outcome as $Y$, with correction posterior
$g(Y\mid X,\tilde{Y})$.
In the MCQ workflow, however, the reviewed outcome is a structured object
rather than a finite-class label.
We therefore do not attempt to estimate a structured $g$ directly.
Instead, we learn the downstream curation action
\(
A \in \{\textsc{Accept},\textsc{Edit},\textsc{Reject}\}
\)
from the pre-review candidate
$Z=(\text{question},\text{answer},\text{distractors})$, i.e.,
$q_\phi(A\mid Z)$.
This operationalizes the broader PCL hypothesis that historical correction
records contain reusable information about future curation needs; extending
the formal PCL model to structured corrections is left to future work.

\paragraph{Learning from historical curation.}
Historical records from previous runs of the same annotation pipeline contain 684 completed judgments spanning 156 question, answer families and 167 distinct MCQ versions. Before deployment, we use these records to test whether past curation outcomes provide predictive signal that transfers to unseen questions. To avoid outcome leakage, the model observes only the pre-review candidate, excluding final edits, annotator identity, interaction history, and the eventual curation decision; full details of the family-level cross-validation protocol and input construction are provided in Appendix~\ref{app:historical-curation}. Under this protocol, Japanese BERT~\citep{devlin2019bert,tohoku2023bertjapanese} achieves a three-way macro-F1 of $0.3974$, outperforming a constant predictor. Exact action prediction remains inherently limited because identical inputs can receive different human judgments, yielding an empirical deterministic content-only ceiling of $0.6734$. Nevertheless, the learned rejection scores are useful for prioritization: ranking held-out MCQ versions by out-of-fold $p(\textsc{Reject})$ captures $27.39\%$ of historical reject mass within a $10\%$ review budget, corresponding to $2.69\times$ enrichment over uniform selection. These results suggest that historical curation records contain transferable signal for routing future candidates even when the exact human action is only partially predictable.

\paragraph{Prospective deployment.}
Having established that the historical records contain reusable routing
signal, we fit BERT as the predictor $q_\phi(A\mid Z)$ and integrate its
predictions into the annotation pipeline.
The \emph{model-guided} condition combines model-based curation
with action recommendations, whereas the \emph{baseline} samples candidates
uniformly and provides no recommendation.
All model probabilities are computed before the user study and fixed in the
interface, so model-inference latency does not affect the comparison.
Eight participants take part in the experiment.
Each participant completes two annotation blocks, with the order
counterbalanced across two groups: four participants use the model-guided
workflow first and the rest use the baseline first.
Across the study, participants review 510 candidate presentations:
235 under the model-guided workflow and 275 under the baseline.
For every presented question, annotators may accept it without modification,
edit and accept it, reject it, or leave it unresolved.
Further details of the study protocol are provided in
Appendix~\ref{app:user-study-protocol}.

\begin{table}[t]
    \centering
    \small
    \setlength{\tabcolsep}{5pt}
    \caption{
    \textbf{Final dataset quality in the prospective study.}
    Model-guided curation uses learned candidate ranking and action recommendations, while the baseline uses random presentation without recommendations.
    }
    \label{tab:real-world-quality}
    \begin{tabular}{lccc}
        \toprule
        Metric
        & Model-guided
        & Baseline
        & Fisher $p$ \\
        \midrule
        Accepted-set accuracy
        & \textbf{193/193 (100\%)}
        & 197/210 (93.8\%)
        & 0.0002 \\
        Missed-error rate
        & \textbf{0/80 (0\%)}
        & 9/82 (11.0\%)
        & 0.0031 \\
        Failed-edit rate
        & \textbf{0/113 (0\%)}
        & 4/128 (3.1\%)
        & -- \\
        \bottomrule
    \end{tabular}
\end{table}

Table~\ref{tab:real-world-quality} higher observed final-answer correctness among accepted items under the combined model-guided condition (193/193, 100\%) than under the baseline (197/210, 93.8\%), with similar numbers of correctly accepted questions. Baseline errors arise from both missed errors and failed edits, neither of which occurs under model guidance. Item-level Fisher tests give \(p=0.0002\) for accepted-set accuracy and \(p=0.0031\) for missed errors.
Taken together, these results close the loop from historical corrections to
future curation.
Historical review records first provide a learnable signal for routing new
candidates. This signal is then integrated as decision support in the
annotation system, and prospective deployment produces a cleaner accepted
dataset while retaining a similar number of correctly accepted questions.
Additional protocol details, participant-level results, order-stratified
analyses, and complete behavioral outcomes are reported in
Appendix~\ref{app:real-world-curation-details}.

\section{Related work}
\label{sec:related-ext}

\paragraph{Noise-transition estimation and identifiability.}
For class-conditional noise, transition matrices are estimable under assumptions such as irreducibility~\citep{scott2013classification}, anchor points~\citep{liu2015classification,patrini2017making}, transition revision~\citep{xia2019anchor}, factorization through intermediate labels~\citep{yao2020dual}, or minimal-volume conditions~\citep{zhang2021learning}.
Instance-dependent noise makes identification substantially harder:
\citet{liu2023identifiability} characterize identifiability through Kruskal-rank arguments and show that generic instance-level identification from noisy labels alone requires multiple noisy labels per instance; crowdsourcing exploits precisely such annotator redundancy~\citep{zhang2016spectral,guo2023label}.
Other approaches restore tractability by imposing structure on the corruption process, including part-dependent transitions~\citep{xia2020part}, causal generative models~\citep{yao2021instance}, Bayes-label transitions~\citep{yang2022estimating}, and confidence-scored labels
\citep{berthon2021confidence}.
Our route is different: rather than further restricting the instance-dependent channel, we exploit noisy-clean label pairs observed on a reviewed subset. We characterize when these observations identify the correction posterior and, consequently, the clean posterior, forward transition, and clean risk with only one original noisy label per instance.

\paragraph{Clean subsets, paired validation, and label audits.}
A practical literature combines noisy data with a small amount of trusted supervision.
Gold Loss Correction estimates a class-conditional corruption matrix from model predictions on trusted examples~\citep{hendrycks2018using}; learning-to-reweight tunes example weights using a clean validation set~\citep{ren2018learning}; FasTEN estimates a class-conditional transition from clean batches
\citep{kye2022learning};
\citet{xiao2015learning} use both noisy and clean annotations on a subset of Clothing1M.
Semi-verified learning similarly studies learning from a limited verified set alongside a larger untrusted sample
\citep{charikar2017learning}.
\citet{veit2017learning} explicitly learn a feature-dependent mapping from noisy to verified labels using a residual label-cleaning network, providing a direct algorithmic precedent for two-stage correction. CleanNet~\citep{lee2018cleannet}
instead uses limited human verification to estimate and transfer image-label reliability across classes. While these methods demonstrate the empirical benefits of correction-based supervision, they do not characterize the identification conditions and finite-sample learning guarantees under the general audit mechanisms studied here.
More closely related, \citet{tjandra2023leveraging} use an \emph{alignment set} containing both observed and ground-truth labels to learn instance-dependent label correctness and improve downstream prediction, with a particular motivation from healthcare applications. Active label-correction methods similarly choose which existing noisy labels to verify or repair
\citep{kremer2018robust,kim2024active}.
These works demonstrate the algorithmic and empirical value of paired or trusted subsets. We instead take the correction record itself as the object of statistical study: under an unrestricted instance-dependent corruption process, we characterize what partial noisy-clean pairs identify, when information from the reviewed subset can be transported to the full population, and how identification changes under incomplete coverage or clean-label-dependent review.
Closer to our data-annotation motivation, \citet{li2026human} introduce Human-Corrected Labels for VLM-based annotation, soliciting human corrections when VLM predictions disagree and deriving a risk-consistent learning objective. Their setting corresponds to a particular discrepancy-triggered correction policy. In our notation, such a deterministic policy has zero review propensity outside the selected region, so the correction posterior there is not identified without additional assumptions. PCL instead treats review and correction as a general observation process, encompassing randomized audits, selective review, and voluntary corrections; also it characterizes the statistical guarantees available under each regime.

\paragraph{Learning from human corrections in applications.}
Correction records arise naturally in human-in-the-loop systems.
Post-edit streams adapt machine-translation systems online~\citep{turchi2017continuous,peris2017online}; human edits and language feedback are used to fine-tune language models~\citep{ouyang2022training,scheurer2023training}; interactive imitation learning treats interventions as corrective supervision~\citep{kelly2019hg}.
Recent human-LLM annotation systems similarly use automated verification to identify machine-generated labels for human re-annotation~\citep{wang2024human}.
These approaches demonstrate the practical utility of corrections and selective verification, but primarily consume corrected examples as additional training signal or optimize which items should be reviewed. We instead treat the historical before/after record as an observation of the annotation channel itself and ask when information learned from the corrected subset can be transported to the remaining data. Related work on robust preference optimization handles noisy preferences using known or estimated flip rates~\citep{chowdhury2024provably}; our framework suggests that analogous instance-dependent correction mechanisms can in principle be learned directly from logged revisions.

\paragraph{Internal validation, missing data, and counterfactual estimation.}
Our observation structure is also related to classical \emph{internal validation} or \emph{double-sampling} designs, in which an inexpensive fallible measurement is collected broadly and an expensive gold-standard measurement is additionally obtained on a subsample
\citep{tenenbein1970double}.
From this perspective, the review indicator is a missingness indicator on $Y$: edits at random correspond to a MAR condition
\citep{rubin1976inference,little2019statistical}, while voluntary error-triggered corrections produce a nonignorable selection problem related to verification bias.
Inverse-propensity and doubly robust estimators therefore have well-established antecedents
\citep{robins1994estimation}, as do sensitivity analyses for departures from ignorable selection
\citep{rosenbaum2005observational,manski2003partial}.
More recently, prediction-powered inference
\citep{angelopoulos2023prediction}
and design-based supervised learning
\citep{egami2023using}
combine large collections of imperfect predictions or annotations with a smaller gold-standard sample to obtain valid downstream statistical inference.
These literatures primarily target population parameters or estimating equations. Our focus is instead predictive learning under an instance-dependent annotation channel: paired corrections identify the correction posterior $g(y\mid x,\yt)$, which in turn determines the clean posterior, transition mechanism, and predictive risk, yielding separate statistical dependence on the number of reviewed pairs $n_\mathrm{e}$ and the full pool size $N$.

\section{Discussion and Limitations}
PCL leverages correction histories from existing annotation workflows rather than optimizing audit budgets; our audit-fraction experiments characterize when paired corrections are beneficial. PCL may underperform simpler trusted-data or robust learning methods when correction pairs are scarce, particularly in large label spaces. While EAR and positive coverage ensure population-level identifiability, finite-sample performance also depends on audit coverage, model complexity, and approximation error. Cross-validation on held-out audited labels can guide method selection, although it becomes unreliable with scarce supervision. Equal audit counts also need not imply equal annotation costs.

Voluntary error-triggered corrections may violate EAR and introduce selection bias. Without known selection propensities, such records alone generally cannot identify the population correction posterior; randomized audits can provide an identifiable reference, while using voluntary corrections requires bias adjustment. Finally, approximations such as the top-16 posterior used for AlleNoise may introduce truncation error, and extending our guarantees to structured corrections remains future work.

\section{Conclusion}
We introduced Learning from Partially Corrected Labels (PCL), a framework for learning from historical correction records. Under edits at random with coverage, correction pairs identify the correction posterior; this, in turn, enables identification of the clean posterior, the instance-dependent noise transition, and the clean risk. We derived finite-sample guarantees for learning from partial corrections and empirically characterized when same-instance corrections are beneficial. A prospective study of eight annotators provides feasibility evidence that models trained on historical curation records can be integrated into a human-in-the-loop workflow, with higher observed final answer correctness among accepted items under the combined model-guided condition. Overall, correction histories provide reusable supervision for learning from noisy data and show promise for supporting future human-in-the-loop curation. 

\newpage

\section*{Ethics Statement}
The study followed a process approved by our institution's ethics review board. This work is motivated by improving the quality and efficiency of human-in-the-loop data curation. Our prospective study involves human annotators interacting with model-generated recommendations. The model is used only as decision support, and final decisions to accept, edit, reject, or defer an item remain with the human annotator. Because the historical annotation records and candidate questions contain private curation data, the deployed model is run locally rather than through an external API. 

More broadly, model-guided curation may influence annotator behavior or introduce systematic biases if model recommendations are inaccurate or over-trusted. We therefore view such systems as tools for supporting, rather than replacing, human judgment. As with other data-curation methods, improvements in dataset quality may also benefit downstream systems whose eventual applications can have both beneficial and harmful consequences; these downstream uses are outside the scope of this work.

\section*{Reproducibility statement}

Complete proofs of all theoretical results, including the assumptions they
rely on, are provided in Appendix~\ref{app:method}.
For the controlled testbed (Section~\ref{sec:ex1}) and the real-noise
benchmark experiments (Section~\ref{sec:ex2}), we submit the source code
of PCL and a few baselines as supplementary material, together with the
scripts for data generation, training, and evaluation; the corresponding
settings, model classes, and hyperparameters are described in
Appendices~\ref{app:ex1} and~\ref{app:benchsetting}.
For the real-world curation study (Section~\ref{sec:real-world-curation}),
we do not release the historical curation records, the user-study logs,
or the deployed system: the records and logs contain personal information
of the participating annotators, and the system is tied to internal
deployment and infrastructure. Instead, to support reproducibility, we
describe the pre-processing pipeline, the review interface, and the
annotation guidelines (Appendix~\ref{app:system}), the construction of the
historical data and the family-disjoint evaluation protocol, the model selection and all
hyperparameters of the deployed predictor, which uses publicly available
checkpoints (Appendix~\ref{app:historical-curation}), and the full study
protocol, outcome definitions, and statistical analyses
(Appendices~\ref{app:user-study-protocol}--\ref{app:user-study-statistics}).
The source corpus is a publicly available Japanese Wikipedia article.

\section*{AI Use Statement}

In this work, we used generative AI tools to help develop theoretical models or conceptual frameworks, formulate mathematical claims, provide critical ingredients for proving mathematical claims, assist in the writing of proofs, design or provide feedback on research methodology and experiments, implement methods, and support qualitative and thematic data analysis. We did not use generative AI tools to generate synthetic datasets, propose or refine hypotheses, assist with translation, clean or reformat datasets, or interpret experimental results.

Additionally, we used generative AI tools to assist with the preparation or modification of scientific figures, suggest experimental parameters, create or edit software code, draft and edit parts of the paper, summarize or analyze existing literature, discover research topics or identify gaps, brainstorm research directions, source or search for information, identify relevant literature, format references, suggest the structure of the paper, and propose titles or keywords.

We reviewed all AI-assisted work. Mathematical claims and proofs were independently checked by the authors, and LLM-generated or LLM-assisted code was verified and tested for correctness. Literature references suggested by generative AI tools were manually verified against the original sources. We take responsibility for the final content of this work, including all text, claims, code, figures, and other artifacts produced with the aid of generative AI.

\bibliography{arxiv}
\bibliographystyle{arxiv}

\clearpage
\appendix

\startcontents[appendices]
\printcontents[appendices]{l}{1}{
    \section*{Appendix Contents}
    \setcounter{tocdepth}{2}
}

\newpage
\section{Proofs and Additional Theoretical Results}
\label{app:method}
\subsection{Proof of Theorem~\ref{thm:negative}}
\label{app:negative}

\begin{proof}
Fix any measurable pair $(e_0,e_1)$ satisfying the conditions of the theorem, and define
\[
\eta(x)
:=
\frac{\mu(x)-e_0(x)}
{1-e_0(x)-e_1(x)}.
\]

\paragraph{Observational equivalence.}
Since $e_0(x)+e_1(x)<1$, the denominator is strictly positive. Moreover,
\(
e_0(x)\leq\mu(x)\leq1-e_1(x)
\)
implies
\[
0
\leq
\mu(x)-e_0(x)
\leq
1-e_0(x)-e_1(x),
\]
and hence $\eta(x)\in[0,1]$ holds pointwise. Thus $\eta$ defines a valid clean posterior.

Under this model, the probability of observing noisy label $1$ is
\begin{align*}
\Prob(\Yt=1\mid X=x)
&=
(1-e_1(x))\eta(x)
+
e_0(x)(1-\eta(x)) \\
&=
e_0(x)
+
(1-e_0(x)-e_1(x))\eta(x) \\
&=
e_0(x)+\mu(x)-e_0(x) 
=
\mu(x).
\end{align*}
Thus every admissible pair $(e_0,e_1)$ induces exactly the same conditional
law of $\Yt$ given $X$. Since the marginal law of $X$ is unchanged, all
such models induce the same observed joint distribution of $(X,\Yt)$.
The admissible class contains a continuum of such pairs, so the observed
law is compatible with a continuum of latent models.

\paragraph{Disagreement of Bayes classifiers.}
Consider first the noise-free model
\[
\mathcal{M}_\mathrm{A}:
\qquad
e_0^\mathrm{A}(x)=e_1^\mathrm{A}(x)=0,
\qquad
\eta_\mathrm{A}(x)=\mu(x).
\]
Fix $\varepsilon\in(0,\tfrac12)$ and define
\[
A_\varepsilon
:=
\left\{
x:
\frac12<\mu(x)<\frac{1+\varepsilon}{2}
\right\}.
\]
Now consider the alternative model
\[
\mathcal{M}_\mathrm{B}:
\qquad
e_0^\mathrm{B}(x)=\varepsilon\mathbf{1}\{x\in A_\varepsilon\},
\qquad
e_1^\mathrm{B}(x)=0,
\]
with clean posterior
\[
\eta_\mathrm{B}(x)
=
\frac{
\mu(x)-\varepsilon\mathbf{1}\{x\in A_\varepsilon\}
}{
1-\varepsilon\mathbf{1}\{x\in A_\varepsilon\}
}.
\]

This is an admissible model. Indeed, if $x\in A_\varepsilon$, then
$\mu(x)>\tfrac12>\varepsilon$, so
$e_0^\mathrm{B}(x)=\varepsilon<\mu(x)$; if $x\notin A_\varepsilon$, then
$e_0^\mathrm{B}(x)=0$. Also $e_0^\mathrm{B}(x)+e_1^\mathrm{B}(x)<1$ everywhere.
Hence by the observational-equivalence argument above, $\mathcal{M}_\mathrm{A}$
and $\mathcal{M}_\mathrm{B}$ induce the same observed law of $(X,\Yt)$.

For every $x\in A_\varepsilon$,
\[
\eta_\mathrm{A}(x)=\mu(x)>\frac12,
\]
whereas
\[
\eta_\mathrm{B}(x)
=
\frac{\mu(x)-\varepsilon}{1-\varepsilon}
<
\frac12
\iff
\mu(x)<\frac{1+\varepsilon}{2}.
\]
Thus the Bayes classifier predicts class $1$ under $\mathcal{M}_\mathrm{A}$ and
class $0$ under $\mathcal{M}_\mathrm{B}$ on $A_\varepsilon$. In particular, if
$\Prob_X(A_\varepsilon)>0$, the two observationally equivalent models
disagree on the Bayes classifier on a set of positive probability.

\paragraph{Disagreement of clean risks.}
Under $0$-$1$ loss, consider the fixed classifier $f\equiv1$. Its clean
risk under a model with posterior $\eta$ is
\[
R(f)=\E[1-\eta(X)].
\]
Since $\eta_A(x)=\eta_B(x)$ outside $A_\varepsilon$,
\begin{align*}
R_A(f)-R_B(f)
&=
\E[\eta_B(X)-\eta_A(X)] \\
&=
-\frac{\varepsilon}{1-\varepsilon}
\E\left[
(1-\mu(X))
\mathbf{1}\{X\in A_\varepsilon\}
\right].
\end{align*}
Therefore, whenever $\Prob_X(A_\varepsilon)>0$, this quantity is strictly
negative, so the two observationally equivalent models also assign
different clean risks to the same fixed predictor.
\end{proof}
\subsection{Proof of Theorem~\ref{thm:ident}}
\label{app:ident}
\begin{proof}
We proceed in four steps.

\paragraph{Step 1: the reviewed conditional distribution equals the
correction posterior.}
Fix $(x,\yt)$ with $\pi(x,\yt)>0$. By Bayes' rule,
\begin{align}
&\Prob(Y=y\mid X=x,\Yt=\yt,O=1)
\nonumber\\
&\qquad=
\frac{
    \Prob(O=1\mid X=x,\Yt=\yt,Y=y)
    \Prob(Y=y\mid X=x,\Yt=\yt)
}{
    \sum_{y'\in\cY}
    \Prob(O=1\mid X=x,\Yt=\yt,Y=y')
    \Prob(Y=y'\mid X=x,\Yt=\yt)
}.
\end{align}
By EAR,
\[
\Prob(O=1\mid X=x,\Yt=\yt,Y=y)
=
\pi(x,\yt)
\]
for every $y$. Hence the selection propensity cancels:
\begin{align*}
\Prob(Y=y\mid X=x,\Yt=\yt,O=1)
&=
\frac{
    \pi(x,\yt)g_y(x,\yt)
}{
    \pi(x,\yt)\sum_{y'}g_{y'}(x,\yt)
} \\
&=
g_y(x,\yt).
\end{align*}
This proves Eq.~\ref{eq:mar-key}.

\paragraph{Step 2: identification of the correction posterior.}
The conditional distribution on the left-hand side of
Eq.~\ref{eq:mar-key} is determined by the observed law wherever
$\pi(x,\yt)>0$. Coverage guarantees this positivity
$P_{X,\Yt}$-almost everywhere. Therefore $g$ is identified almost
everywhere.

\paragraph{Step 3: identification of the clean posterior and transition.}
Using the law of total probability,
\begin{align*}
\eta_y(x)
&=
\Prob(Y=y\mid X=x) \\
&=
\sum_{j\in\cY}
\Prob(Y=y\mid X=x,\Yt=j)
\Prob(\Yt=j\mid X=x) \\
&=
\sum_{j\in\cY}
g_y(x,j)\mu_j(x).
\end{align*}
Since both $g$ and the observable noisy-label marginal $\mu$ are
identified, so is $\eta$.

Whenever $\eta_y(x)>0$, Bayes' rule then yields
\[
T_{yj}(x)
=
\Prob(\Yt=j\mid Y=y,X=x)
=
\frac{
    g_y(x,j)\mu_j(x)
}{
    \eta_y(x)
},
\]
so the forward transition is also identified on its natural support.

\paragraph{Step 4: identification of clean risk.}
For any measurable $f$ and bounded loss $\ell$,
\begin{align*}
R(f)
&=
\E[\ell(f(X),Y)] \\
&=
\E_{X,\Yt}
\left[
    \E[
        \ell(f(X),Y)
        \mid X,\Yt
    ]
\right] \\
&=
\E_{X,\Yt}
\left[
    \sum_{y\in\cY}
    g_y(X,\Yt)\ell(f(X),y)
\right].
\end{align*}
The right-hand side depends only on identified quantities. Therefore the
clean risk is identified directly, without first recovering or inverting
$T$.
\end{proof}

\subsection{Proof of Theorem~\ref{thm:erm}}
\label{app:erm}

\begin{proof}
For a fixed estimate $\ghat$, define the population corrected risk
\[
R_{\ghat}(f)
:=
\E_{X,\Yt}
\left[
\sum_{y\in\cY}
\ghat_y(X,\Yt)\ell(f(X),y)
\right].
\]
For every $f\in\cF$, decompose
\begin{equation}
\hat R_{\ghat}(f)-R(f)
=
\bigl[
\hat R_{\ghat}(f)-R_{\ghat}(f)
\bigr]
+
\bigl[
R_{\ghat}(f)-R(f)
\bigr].
\label{eq:erm-decomp}
\end{equation}

\paragraph{Error from estimating the correction posterior.}
By Eq.~\ref{eq:correction-risk},
\[
R(f)
=
\E_{X,\Yt}
\left[
\sum_{y\in\cY}
g_y(X,\Yt)\ell(f(X),y)
\right].
\]
Hence
\begin{equation}
|R_{\ghat}(f)-R(f)|
=
\left|
\E\!\left[\sum_{y\in\cY}(\ghat_y-g_y)\ell(f(X),y)\right]
\right|
\leq
\bar{\ell}\,
\E\!\left[\|\ghat(X,\Yt)-g(X,\Yt)\|_1\right].
\label{eq:erm-bias}
\end{equation}
The bound is uniform in $f$, so
\[
\sup_{f\in\cF}
|R_{\ghat}(f)-R(f)|
\leq
\bar{\ell}\,
\E\|\ghat-g\|_1.
\]

\paragraph{Concentration of the corrected empirical risk.}
For fixed $\ghat$, define
\[
\mathcal{H}_{\ghat}
:=
\left\{
(x,\yt)\mapsto
\sum_{y\in\cY}\ghat_y(x,\yt)\ell(f(x),y)
:
f\in\cF
\right\}.
\]
Since $\ghat(\cdot,\cdot)$ is a probability vector and
$\ell\in[0,\bar{\ell}]$, every function in $\mathcal{H}_{\ghat}$ takes
values in $[0,\bar{\ell}]$. By standard symmetrization and concentration
arguments for bounded function classes~\citep{bartlett2002rademacher,mohri2012foundations},  
with probability at
least $1-\delta$,
\begin{align}
\sup_{f\in\cF}
\left|
\hat R_{\ghat}(f)-R_{\ghat}(f)
\right|
\leq
2\Rad_N(\mathcal{H}_{\ghat})
+
\bar{\ell}
\sqrt{\frac{\log(2/\delta)}{2N}}.
\label{eq:erm-concentration}
\end{align}

By subadditivity of Rademacher complexity,
\[
\Rad_N(\mathcal{H}_{\ghat})
\leq
\sum_{y\in\cY}
\Rad_N
\left(
\ghat_y\cdot(\ell_y\circ\cF)
\right).
\]
Because $\ghat_y(x,\yt)\in[0,1]$ is fixed independently of the sample used
to evaluate the empirical risk, the contraction principle for Rademacher
complexity~\citep{mohri2012foundations} gives
\[
\Rad_N
\left(
\ghat_y\cdot(\ell_y\circ\cF)
\right)
\leq
\Rad_N(\ell_y\circ\cF).
\]
Substituting this into Eq.~\ref{eq:erm-concentration} and combining with
Eq.~\ref{eq:erm-bias} proves Eq.~\ref{eq:uniform}.

\paragraph{Excess risk.}
Let
\[
f^\star\in\arg\min_{f\in\cF}R(f)
\]
and let
\[
\Delta
:=
\sup_{f\in\cF}
\left|
\hat R_{\ghat}(f)-R(f)
\right|.
\]
Since $\hat f$ minimizes $\hat R_{\ghat}$,
\[
R(\hat f)
\leq
\hat R_{\ghat}(\hat f)+\Delta
\leq
\hat R_{\ghat}(f^\star)+\Delta
\leq
R(f^\star)+2\Delta,
\]
which gives the stated excess-risk bound.

\paragraph{Rate for estimating $g$.}
Under EAR with constant audit propensity, the reviewed
triples $(X,\Yt,Y)$ have the same population distribution
as the corresponding triples before review selection,
conditional on the number of reviewed examples.

For the sample-splitting analysis in Theorem~\ref{thm:erm}, let
$S_{\mathrm e}^{\mathrm{fit}}$ denote an independent sample
of $n_{\mathrm e}$ reviewed triples used to estimate $\ghat$.
This sample is independent of the downstream pool used
in Eq.~\ref{eq:uniform}.

The general uniform deviation bound does not require
a specific convergence rate for $\ghat$.
Classical regular parametric MLE theory motivates
a parametric estimation rate
\citep{van2000asymptotic}, but asymptotic regularity
alone does not establish a nonasymptotic expected
KL bound.

We therefore state the additional estimation condition
explicitly. Suppose that, for some constant $C>0$,
the estimator satisfies
\[
\E_{S_{\mathrm e}^{\mathrm{fit}}}
\E_{X,\Yt}
\left[
\KL\left(
g(\cdot\mid X,\Yt)
\;\|\;
\ghat(\cdot\mid X,\Yt)
\right)
\right]
\leq
C\frac{d_{\cG}}{n_{\mathrm e}}.
\]
Here, $(X,\Yt)$ is an independent population draw,
and the outer expectation is over the correction
sample used to estimate $\ghat$.
This condition requires additional model-specific
finite-sample assumptions.

By Pinsker's inequality
\citep{tsybakov2009introduction}
and Jensen's inequality,
\[
\begin{aligned}
\E_{S_{\mathrm e}^{\mathrm{fit}}}
\E_{X,\Yt}
\|\ghat-g\|_1 
&\quad\leq
\E_{S_{\mathrm e}^{\mathrm{fit}}}
\E_{X,\Yt}
\sqrt{2\KL(g\|\ghat)} \\
&\quad\leq
\sqrt{
2\E_{S_{\mathrm e}^{\mathrm{fit}}}
\E_{X,\Yt}\KL(g\|\ghat)
} 
\quad\leq
\sqrt{\frac{2Cd_{\cG}}{n_{\mathrm e}}}.
\end{aligned}
\]
Taking expectations in the uniform convergence
argument used to prove Eq.~\ref{eq:uniform},
and applying the same excess-risk decomposition,
gives
\[
\E[R(\hat f)]-\inf_{f\in\cF}R(f)
\leq
2\bar{\ell}
\E_{S_{\mathrm e}^{\mathrm{fit}}}
\E_{X,\Yt}\|\ghat-g\|_1
+
4\sum_{y\in\cY}
\Rad_N(\ell_y\circ\cF).
\]
The expectation on the left is over both
the correction sample and the downstream training pool.

Consequently, if
\[
\sum_{y\in\cY}\Rad_N(\ell_y\circ\cF)
=
O\left(
\sqrt{\frac{\mathrm{Comp}(\cF)}{N}}
\right),
\]
then
\[
\E[R(\hat f)]-\inf_{f\in\cF}R(f)
=
O\left(
\sqrt{\frac{d_{\cG}}{n_{\mathrm e}}}
+
\sqrt{\frac{\mathrm{Comp}(\cF)}{N}}
\right).
\]
This rate is conditional on the stated finite-sample
correction-estimation bound.

\paragraph{Misspecification.}
If $\cG$ is misspecified, let
\[
g_{\cG}^{\star}
\in
\arg\min_{q\in\cG}
\E_{X,\Yt}
\left[\KL(g\|q)\right]
\]
denote the population KL projection.
Then the triangle inequality gives
\[
\E_{S_{\mathrm e}^{\mathrm{fit}}}
\E_{X,\Yt}\|\ghat-g\|_1
\leq
\E_{S_{\mathrm e}^{\mathrm{fit}}}
\E_{X,\Yt}
\|\ghat-g_{\cG}^{\star}\|_1
+
\E_{X,\Yt}
\|g_{\cG}^{\star}-g\|_1.
\]
Thus, the expected excess-risk bound contains
an approximation term
\[
2\bar{\ell}
\E_{X,\Yt}
\|g_{\cG}^{\star}-g\|_1,
\]
in addition to the estimation error relative to
the KL projection.
A finite-sample convergence rate for
$\E\|\ghat-g_{\cG}^{\star}\|_1$ requires
additional assumptions and is not established
by the preceding well-specified rate condition.
\end{proof}

\subsection{Risk Estimation with Known Audit Propensities}
\label{app:dr}
The plug-in objective in Section~\ref{sec:learning} is the learning rule used by PCL. When $\pi$ is known, the same observation model also admits standard IPW~\citep{horvitz1952generalization} and doubly robust (DR) estimators~\citep{bang2005doubly} for a fixed predictor:
\[
\resizebox{\linewidth}{!}{$\displaystyle
\hat R_{\mathrm{IPW}}(f)=\frac1N\sum_{i=1}^N\frac{o_i}{\pi(x_i,\yt_i)}\ell(f(x_i),y_i),
\qquad
\hat R_{\mathrm{DR}}(f)=\hat R_{\ghat}(f)+\frac1N\sum_{i=1}^N\frac{o_i}{\pi(x_i,\yt_i)}
\left[\ell(f(x_i),y_i)-\sum_{y\in\cY}\ghat_y(x_i,\yt_i)\ell(f(x_i),y)\right]
$}
\]

\begin{proposition}[Exact variance identities]
\label{prop:dr}
Under EAR with known $\pi$, $\hat R_{\mathrm{IPW}}(f)$ is unbiased and
$\hat R_{\mathrm{DR}}(f)$ is unbiased for every fixed $\ghat$. Let
\(
\ell_Y:=\ell(f(X),Y)
\)
and
\(
\ell_{\ghat}:=\sum_y\ghat_y(X,\Yt)\ell(f(X),y).
\)
Then
\begingroup
\small
\begin{equation}
N\Var(\hat R_{\mathrm{IPW}})
=
\Var(\ell_Y)+
\E\!\left[\frac{1-\pi}{\pi}\ell_Y^2\right],
\qquad
N\Var(\hat R_{\mathrm{DR}})
=
\Var(\ell_Y)+
\E\!\left[\frac{1-\pi}{\pi}(\ell_Y-\ell_{\ghat})^2\right].
\label{eq:variances}
\end{equation}
\endgroup
With $\ghat=g$, the additional DR variance reduces to
\(
\E[\frac{1-\pi}{\pi}\Var(\ell_Y\mid X,\Yt)].
\)
\end{proposition}

These estimators are not additional PCL training procedures; rather, they
characterize clean-risk estimation when the audit mechanism is known. IPW uses only reviewed outcomes, whereas DR also exploits the full noisy pool through $\ghat$ and corrects its residual error on reviewed examples. Because this result concerns estimator bias and variance rather than
downstream representation learning, we validate it separately in a controlled synthetic experiment in Appendix~\ref{app:risk-estimators}, where the population clean risk is directly available.

\begin{proof}
Fix a predictor $f$ and write
\[
\ell_Y:=\ell(f(X),Y),
\qquad
\ell_{\ghat}
:=
\sum_{y\in\cY}
\ghat_y(X,\Yt)\ell(f(X),y).
\]

Under EAR,
\[
\E[O\mid X,\Yt,Y]
=
\pi(X,\Yt).
\]

\paragraph{Unbiasedness of IPW.}
The per-sample IPW contribution is
\[
Z_{\mathrm{IPW}}
=
\frac{O}{\pi(X,\Yt)}\ell_Y.
\]
Conditioning on $(X,\Yt,Y)$ gives
\[
\E[
Z_{\mathrm{IPW}}
\mid X,\Yt,Y
]
=
\ell_Y.
\]
Taking the outer expectation therefore yields
\[
\E[\hat R_{\mathrm{IPW}}(f)]
=
\E[\ell_Y]
=
R(f).
\]

\paragraph{Unbiasedness of DR.}
The corresponding DR contribution is
\[
Z_{\mathrm{DR}}
=
\ell_{\ghat}
+
\frac{O}{\pi(X,\Yt)}
(\ell_Y-\ell_{\ghat}).
\]
Again conditioning on $(X,\Yt,Y)$,
\begin{align*}
\E[
Z_{\mathrm{DR}}
\mid X,\Yt,Y
]
&=
\ell_{\ghat}
+
\frac{
\E[O\mid X,\Yt,Y]
}{
\pi(X,\Yt)
}
(\ell_Y-\ell_{\ghat})
=
\ell_Y.
\end{align*}
Thus
\(
\E[\hat R_{\mathrm{DR}}(f)]
=
R(f)
\)
for every fixed $\ghat$.

\paragraph{Variance identities.}
By the law of total variance,
\begin{align*}
\Var(Z_{\mathrm{DR}})
&=
\Var\left(
\E[Z_{\mathrm{DR}}\mid X,\Yt,Y]
\right)
+
\E\left[
\Var(Z_{\mathrm{DR}}\mid X,\Yt,Y)
\right]
\\
&=
\Var(\ell_Y)
+
\E\left[
(\ell_Y-\ell_{\ghat})^2
\Var\left(
\frac{O}{\pi}
\Bigm|
X,\Yt,Y
\right)
\right].
\end{align*}
Since $O$ is Bernoulli with conditional mean $\pi$,
\[
\Var\left(
\frac{O}{\pi}
\Bigm|
X,\Yt,Y
\right)
=
\frac{1-\pi}{\pi}.
\]
Therefore
\[
\Var(Z_{\mathrm{DR}})
=
\Var(\ell_Y)
+
\E\left[
\frac{1-\pi}{\pi}
(\ell_Y-\ell_{\ghat})^2
\right].
\]
Because $\hat R_{\mathrm{DR}}$ averages $N$ independent contributions,
\[
N\Var(\hat R_{\mathrm{DR}})
=
\Var(\ell_Y)
+
\E\left[
\frac{1-\pi}{\pi}
(\ell_Y-\ell_{\ghat})^2
\right].
\]
The IPW identity follows identically by setting the augmentation term
$\ell_{\ghat}$ to zero:
\[
N\Var(\hat R_{\mathrm{IPW}})
=
\Var(\ell_Y)
+
\E\left[
\frac{1-\pi}{\pi}\ell_Y^2
\right].
\]

When $\ghat=g$ and 
\(
\ell_g
=
\E[\ell_Y\mid X,\Yt]
\)
hold, and consequently
\[
\E[
(\ell_Y-\ell_g)^2
\mid X,\Yt
]
=
\Var(\ell_Y\mid X,\Yt).
\]
Substitution gives the stated variance expression.

\paragraph{Double robustness.}
Suppose first that $\pi$ is correctly specified. The unbiasedness
calculation above holds for any fixed $\ghat$, so consistency does not
require a correct correction model.

Conversely, suppose the propensity used by the estimator is
$\pi'(X,\Yt)$, possibly different from the true $\pi$, but
$\ghat=g$. Then
\begin{align*}
\E[Z_{\mathrm{DR}}]
&=
\E[\ell_g]
+
\E\left[
\frac{O}{\pi'}
(\ell_Y-\ell_g)
\right]
\\
&=
R(f)
+
\E\left[
\frac{\pi}{\pi'}
\E[
\ell_Y-\ell_g
\mid X,\Yt
]
\right]
=
R(f),
\end{align*}
because
\(
\E[
\ell_Y-\ell_g
\mid X,\Yt
]
=
0.
\)
Thus the DR estimator remains consistent if either the propensity model is
correct or the correction posterior is consistently estimated.
\end{proof}

\subsection{Information Value of Paired Corrections}
\label{app:fisher}

Consider a parametric model
$\theta=(\alpha,\beta)$ with clean posterior
$p_\alpha(y\mid x)$ and instance-dependent annotation mechanism
$T_\beta(\yt\mid y,x)$.

\begin{corollary}[Information in a correction pair]
\label{cor:fisher}
Under standard regularity conditions, conditional on $X=x$,
\[
I_{\mathrm{corr}}(\theta\mid x)
=
\begin{pmatrix}
I_{\mathrm{clean}}(\alpha\mid x) & 0\\
0 & I_{\mathrm{ann}}(\beta\mid x)
\end{pmatrix},
\qquad
I_{\mathrm{fresh}}(\theta\mid x)
=
\begin{pmatrix}
I_{\mathrm{clean}}(\alpha\mid x) & 0\\
0 & 0
\end{pmatrix}.
\]
Thus a correction pair carries the same information about $\alpha$ as a
fresh clean label, while additionally providing a supervised observation
of the annotation mechanism $\beta$.
\end{corollary}

\begin{proof}
Condition on $X=x$. For a correction pair $(Y,\Yt)$, the joint likelihood
factorizes as
\[
p_{\alpha,\beta}(y,\yt\mid x)
=
p_\alpha(y\mid x)T_\beta(\yt\mid y,x),
\]
so the log-likelihood is
\[
\ell_{\mathrm{corr}}(\theta)
=
\log p_\alpha(y\mid x)
+
\log T_\beta(\yt\mid y,x).
\]

Write the corresponding score as
\[
s_\theta
=
\begin{pmatrix}
s_\alpha\\
s_\beta
\end{pmatrix},
\qquad
s_\alpha
=
\nabla_\alpha\log p_\alpha(Y\mid x),
\qquad
s_\beta
=
\nabla_\beta\log T_\beta(\Yt\mid Y,x).
\]
Because the first term depends only on $\alpha$ and the second only on
$\beta$, the cross-information term satisfies
\begin{align*}
\E[s_\alpha s_\beta^\top\mid X=x]
&=
\E_Y\left[
s_\alpha\,
\E[s_\beta^\top\mid Y,X=x]
\right]\\
&=0,
\end{align*}
where the last equality follows from the zero-mean score identity under
the stated regularity conditions. Hence
\[
I_{\mathrm{corr}}(\theta\mid x)
=
\begin{pmatrix}
I_{\mathrm{clean}}(\alpha\mid x) & 0\\
0 & I_{\mathrm{ann}}(\beta\mid x)
\end{pmatrix}.
\]

For a fresh clean label, only $(X,Y)$ is observed, with conditional
log-likelihood
\(
\ell_{\mathrm{fresh}}(\theta)
=
\log p_\alpha(Y\mid x),
\)
which does not depend on $\beta$. Therefore,
\[
I_{\mathrm{fresh}}(\theta\mid x)
=
\begin{pmatrix}
I_{\mathrm{clean}}(\alpha\mid x) & 0\\
0 & 0
\end{pmatrix}.
\]

Finally, consider a differentiable path
$\theta(t)=(\alpha(t),\beta(t))$ along which the noisy-label marginal
\[
q_{\theta(t)}(\yt\mid x)
=
\sum_y
p_{\alpha(t)}(y\mid x)
T_{\beta(t)}(\yt\mid y,x)
\]
is constant in $t$. Then
\[
\frac{d}{dt}
\log q_{\theta(t)}(\Yt\mid x)
=
0,
\]
so the noisy-only score has zero projection along the tangent direction
$\dot\theta(t)$. Hence the noisy-only Fisher information has a null
direction along such an observationally equivalent path, providing the
local counterpart of the non-identifiability in
Theorem~\ref{thm:negative}.
\end{proof}

\subsection{Selective Review under MNAR}
\label{app:mnar}

When review depends on the unknown clean label, Eq.~\ref{eq:mnar-tilt}
relates the observed reviewed posterior $\tilde g$ to the population
correction posterior $g$.

\begin{proposition}[Selective corrections under MNAR]
\label{prop:mnar}
If the review propensity may depend on $y$, then:

\textup{(i) \emph{Non-identification.}}
Let
\[
q(x,\yt):=\Prob(O=1\mid X=x,\Yt=\yt).
\]
At any $(x,\yt)$ with $0<q(x,\yt)<1$, the observed law is compatible
with a continuum of population correction posteriors $g(x,\yt)$, absent
further restrictions on $\pi(x,\yt,y)$. If $q(x,\yt)=0$, $g(x,\yt)$ is
unconstrained by reviewed outcomes.

\textup{(ii) \emph{Known selection mechanism.}}
If $\pi(x,\yt,y)>0$ and the relative propensities
\[
\frac{\pi(x,\yt,y)}{\pi(x,\yt,y')}
\]
are known, then
\[
g_y(x,\yt)
\propto
\frac{\tilde g_y(x,\yt)}
{\pi(x,\yt,y)},
\]
with normalization over $y$. If the propensities themselves are known,
fitting $g$ on reviewed examples with inverse-propensity weights
\(
\frac{1}{\pi(x_i,\yt_i,y_i)}
\)
is consistent.

\textup{(iii) \emph{Sensitivity bounds.}}
In the binary case, suppose
\(
\Lambda^{-1}
\leq
\frac{\pi(x,\yt,1)}{\pi(x,\yt,0)}
\leq
\Lambda
\)
for some $\Lambda\geq1$. Then
\begin{equation}
\frac{\tilde g_1}
{\tilde g_1+\Lambda(1-\tilde g_1)}
\leq
g_1(x,\yt)
\leq
\frac{\Lambda\tilde g_1}
{\Lambda\tilde g_1+(1-\tilde g_1)}.
\label{eq:mnar-bounds}
\end{equation}
Substituting these pointwise bounds into
Eq.~\ref{eq:correction-risk} yields corresponding bounds on $R(f)$
whose width vanishes as $\Lambda\rightarrow1$.
\end{proposition}

\begin{proof}
We prove the three claims separately.

\paragraph{(i) Non-identification.}
Fix $(x,\yt)$ and write
\[
q:=\Prob(O=1\mid X=x,\Yt=\yt),
\qquad
\tilde g_y:=\Prob(Y=y\mid X=x,\Yt=\yt,O=1).
\]
Both quantities are determined by the observed law whenever $q>0$.

Suppose first that $0<q<1$. Let $h$ be any probability vector with
strictly positive coordinates, and define
\[
g_y:=q\tilde g_y+(1-q)h_y,
\qquad
\pi(x,\yt,y):=
\frac{q\tilde g_y}{g_y}.
\]
Since $g_y\geq q\tilde g_y$, we have
$0\leq\pi(x,\yt,y)\leq1$. Moreover,
\(
\pi(x,\yt,y)g_y=q\tilde g_y,
\)
and hence
\[
\sum_y \pi(x,\yt,y)g_y=q.
\]
Therefore the constructed model reproduces the observed review
probability. It also reproduces the reviewed posterior:
\[
\Prob(Y=y\mid x,\yt,O=1)
=
\frac{\pi(x,\yt,y)g_y}
{\sum_{y'}\pi(x,\yt,y')g_{y'}}
=
\tilde g_y.
\]
Thus every choice of $h$ yields the same observed law of the review
indicator and reviewed outcomes, while generally inducing a different
population correction posterior
\[
g=q\tilde g+(1-q)h.
\]
For a label space with at least two classes, varying $h$ gives a continuum
of observationally equivalent population posteriors. Hence $g$ is not
identified.

If $q=0$, no clean outcome is observed at $(x,\yt)$, so the observed law
places no restriction on $g(x,\yt)$.

\paragraph{(ii) Known selection mechanism.}
From Eq.~\ref{eq:mnar-tilt},
\(
\tilde g_y(x,\yt)
\propto
\pi(x,\yt,y)g_y(x,\yt),
\)
and therefore
\[
g_y(x,\yt)
=
\frac{\tilde g_y(x,\yt)/\pi(x,\yt,y)}
{\sum_{y'}\tilde g_{y'}(x,\yt)/\pi(x,\yt,y')}.
\]
Any multiplicative factor common to all values of $y$ cancels in the
normalization, so only the relative propensities across $y$ are required
for this identification formula.

When the propensities themselves are known, the same correction admits an
inverse-propensity-weighted formulation. For any integrable function
$h(X,\Yt,Y)$,
\begin{align*}
\E\left[
\frac{O}{\pi(X,\Yt,Y)}
h(X,\Yt,Y)
\right]
&=
\E\left[
\E\left[
\frac{O}{\pi(X,\Yt,Y)}
h(X,\Yt,Y)
\mid X,\Yt,Y
\right]
\right] \\
&=
\E[h(X,\Yt,Y)],
\end{align*}
because
\[
\E[O\mid X,\Yt,Y]
=
\pi(X,\Yt,Y).
\]
Thus inverse-propensity weighting recovers population expectations from
the selectively reviewed sample. In particular, weighting the conditional
log-likelihood of $Y$ given $(X,\Yt)$ by
$1/\pi(X,\Yt,Y)$ yields a consistent objective for estimating $g$.

\paragraph{(iii) Sensitivity bounds.}
Consider the binary case and write
\(
t:=\tilde g_1(x,\yt)
\), 
\(
r:=
\frac{\pi(x,\yt,1)}
{\pi(x,\yt,0)}.
\)
From Eq.~\ref{eq:mnar-tilt},
\[
t
=
\frac{\pi_1 g_1}
{\pi_1 g_1+\pi_0(1-g_1)}.
\]
For $t\in(0,1)$, solving for $g_1$ gives
\[
g_1(x,\yt)
=
\frac{t}{t+r(1-t)}.
\]
The cases $t\in\{0,1\}$ follow by continuity. For fixed $t\in(0,1)$,
this expression is decreasing in $r$. Hence if
$r\in[\Lambda^{-1},\Lambda]$, then
\[
\frac{t}{t+\Lambda(1-t)}
\leq
g_1(x,\yt)
\leq
\frac{t}{t+\Lambda^{-1}(1-t)}
=
\frac{\Lambda t}{\Lambda t+(1-t)}.
\]
Substituting $t=\tilde g_1(x,\yt)$ gives
Eq.~\ref{eq:mnar-bounds}.
Finally, for binary labels the integrand in
Eq.~\ref{eq:correction-risk} is
\[
g_1(x,\yt)\ell(f(x),1)
+
(1-g_1(x,\yt))\ell(f(x),0),
\]
which is affine in $g_1(x,\yt)$. Hence its minimum and maximum over the
sensitivity interval are attained at the interval endpoints, with the
relevant endpoint determined by the sign of
\[
\ell(f(x),1)-\ell(f(x),0).
\]
Integrating these pointwise extrema gives corresponding lower and upper
bounds on $R(f)$. As $\Lambda\rightarrow1$, the two bounds on $g_1$
coincide with $\tilde g_1$, so the resulting risk interval collapses to
a point.
\end{proof}

\section{Controlled Testbed and Additional Analyses}
\label{app:ex1}

\subsection{Testbed construction and design choices}
\label{app:testbed}
\begin{figure}[t]
\centering
\includegraphics[width=\textwidth]{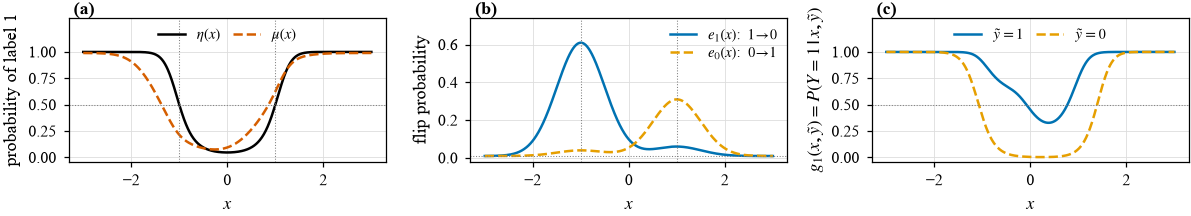}
\caption{
\textbf{Controlled testbed.}
\textbf{(a)}
Clean posterior $\eta(x)=\Pr(Y=1\mid x)$ and noisy marginal
$\mu(x)=\Pr(\Yt=1\mid x)$.
Vertical guides indicate the clean Bayes boundaries at $x=\pm1$.
\textbf{(b)}
Instance-dependent flip probabilities.
Their class-conditional averages are nearly identical despite strong local asymmetry.
\textbf{(c)}
Correction posterior
$g_v(x)=\Pr(Y=1\mid X=x,\Yt=v)$,
the quantities directly estimable from reviewed correction pairs under EAR.
}
\label{fig:e1-testbed}
\end{figure}

We now give the full specification of the controlled testbed (Figure~\ref{fig:e1-testbed}) used in
Section~\ref{sec:ex1}. We draw
\[
X\sim\mathrm{Unif}([-3,3]),
\qquad
\eta(x)=\sigma\!\left(3(x^2-1)\right),
\]
and define the localized corruption functions as
\begin{align}
e_1(x)
&=
0.01+0.60b_{-1}(x)+0.05b_{+1}(x), \notag \\ 
e_0(x)
&=
0.01+0.03b_{-1}(x)+0.30b_{+1}(x), \notag
\end{align}
where
\[
b_c(x)=
\exp\!\left(
-\frac{(x-c)^2}{2(0.5)^2}
\right).
\]
The noisy-label posterior is
\[
\mu(x)
=
\eta(x)(1-e_1(x))
+
(1-\eta(x))e_0(x).
\]

The construction is deliberately chosen to distinguish instance-dependent correction from class-conditional correction.
Despite strong local asymmetry, the population class-conditional flip rates are nearly identical:
\[
\Pr(\Yt=0\mid Y=1)=0.1141,
\qquad
\Pr(\Yt=1\mid Y=0)=0.1137.
\]
A method that collapses the corruption mechanism to a single class-conditional transition therefore sees an almost symmetric average channel even though the true transition changes substantially around the two decision boundaries.

The clean Bayes classifier achieves accuracy $0.9162$, whereas thresholding the noisy posterior,
$\mathbf 1\{\mu(x)>\frac{1}{2}\}$,
achieves clean accuracy $0.8807$.
The resulting $3.55$ percentage-point gap makes instance-dependent correction visible in downstream classification.
The overall population corruption rate is $0.1140$.

The additive $0.01$ corruption floor ensures that both observed noisy-label branches retain support over the domain. This concerns support of $\Yt$, rather than review coverage in Assumption~\ref{ass:ear-cov}; the latter is varied explicitly in the coverage experiment below.

For $v\in\{0,1\}$, define
\[
g_v(x)
=
\Pr(Y=1\mid X=x,\Yt=v).
\]
Bayes' rule gives
\[
g_0(x)
=
\frac{\eta(x)e_1(x)}{1-\mu(x)},
\qquad
g_1(x)
=
\frac{\eta(x)(1-e_1(x))}{\mu(x)}.
\]
The identity
\[
\eta(x)
=
(1-\mu(x))g_0(x)
+
\mu(x)g_1(x)
\]
provides a population consistency check.

\subsection{Model classes and population error}
\label{app:testmodel}
We compare three fixed model classes.
The quadratic model uses the joint feature representation
\[
\phi(x,v)
=
(x,x^2,v,xv,x^2v)
\]
with an intercept, giving six fitted coefficients.
The spline and RBF estimators fit the two noisy-label branches separately.
The cubic B-spline model uses degree three with eight knots and has 20 coefficients in total.
The RBF estimator uses 300 Gaussian random Fourier features per branch with $\gamma=1$ and has 602 coefficients including intercepts.
The spline and RBF logistic regressions use $C=10$.
No hyperparameter is tuned across edit budgets or review mechanisms.

For $v\in\{0,1\}$, define the scalar posterior
\[
g_v(x)
=
\Pr(Y=1\mid X=x,\Yt=v),
\]
and its corresponding class-probability vector
\[
\mathbf g_v(x)
=
\bigl(1-g_v(x),\,g_v(x)\bigr).
\]
Define $\widehat{\mathbf g}_v(x)$ analogously from $\widehat g_v(x)$.
The rate experiment reports the population vector-$L^1$ error
\[
\mathcal E_{L^1}(\widehat{\mathbf g})
=
\E_{X,\Yt}
\left[
\left\|
\widehat{\mathbf g}_{\Yt}(X)
-
\mathbf g_{\Yt}(X)
\right\|_1
\right].
\]
For binary labels,
\[
\mathcal E_{L^1}(\widehat{\mathbf g})
=
2\E_{X,\Yt}
\left[
\left|
\widehat g_{\Yt}(X)-g_{\Yt}(X)
\right|
\right].
\]
Hence the scalar posterior MAE reported in the coverage and MNAR experiments is exactly one half of the vector-$L^1$ metric used for the rate experiment.
All population errors are evaluated numerically using composite Simpson's rule
rather than a finite clean test set.

\subsection{Edit-budget sweep and rate fitting}
\label{app:testsweep}
For each
\[
n_\mathrm{e}\in
\{50,100,200,400,800,1600,3200,6400,12800\},
\]
we directly draw $n_\mathrm{e}$ independent correction triples from the population and repeat the experiment over 20 seeds.
The empirical mean error is fitted to
\[
\overline{\mathcal E}_{L^1}(n_\mathrm{e})
\approx
c n_\mathrm{e}^{-\alpha}
+
\varepsilon_{\cG}.
\]
The free exponent is searched over the grid $[0.05,1.5]$ in increments of $0.005$.
We additionally fit a constrained model with $\alpha=\frac{1}{2}$.
Confidence intervals are percentile intervals obtained from 2,000 bootstrap resamples of complete seed-level curves, thereby preserving the dependence of a seed across edit budgets.

\begin{table}[t]
\centering
\small
\resizebox{\textwidth}{!}{
\begin{tabular}{cccccc}
\toprule
& & \multicolumn{2}{c}{Free fit:
$c n_\mathrm{e}^{-\alpha}+\varepsilon_{\cG}$}
& Fixed $\alpha=\tfrac12$
& Error at $n_\mathrm{e}=12{,}800$\\
\cmidrule(lr){3-4}
Model class $\cG$
& $d_{\cG}$
& $\hat\alpha$ [95\% CI]
& $\hat\varepsilon_{\cG}$ [95\% CI]
& $\hat c$
& Vector-$L^1$ error\\
\midrule
Quadratic logistic
& 6
& $0.570\,[0.485,0.670]$
& $0.0128\,[0.0087,0.0163]$
& $0.9067$
& $0.0204\pm0.0008$\\

Cubic spline
& 20
& $0.505\,[0.470,0.590]$
& $0.0000\,[0.0000,0.0050]$
& $1.1064$
& $0.0098\pm0.0015$\\

RBF random features
& 602
& $0.480\,[0.435,0.585]$
& $0.0000\,[0.0000,0.0050]$
& $0.9353$
& $0.0093\pm0.0016$\\
\bottomrule
\end{tabular}
}
\caption{
Rate fits for correction-posterior estimation.
Intervals are 95\% percentile bootstrap intervals over complete seed-level curves.
All three exponent intervals contain the reference value $\frac{1}{2}$.
The fitted floor is separated from zero for the quadratic model but not for the spline or RBF families.
The fitted floor is a descriptive extrapolation over the observed budget range rather than a direct measurement of asymptotic approximation error.
}
\label{tab:e1-rate}
\end{table}

The constrained $\alpha=\frac{1}{2}$ fits yield coefficients
$0.9067$, $1.1064$, and $0.9353$
for the quadratic, spline, and RBF families.
We do not interpret these constants as implying that raw parameter count is a sharp empirical complexity measure:
the theoretical finite-dimensional rate suppresses model- and distribution-dependent constants, while the spline and random-feature estimators are regularized and structurally constrained.

To complement the aggregate rate analysis, we inspect the representative
budget \(n_{\mathrm e}=800\) shown in
Figure~\ref{fig:e1-rate}(a,b).
At this budget, the most visible mismatch occurs for the quadratic
estimator in regions where the true correction posterior changes rapidly,
whereas the spline and RBF estimators more closely track the population
target.
A separate finite-sample effect appears in the far tails of the
\(\Yt=0\) branch. 
Under the population model above,
\[
\Pr(|X|>2,\tilde{Y}=0)
=
\mathbb{E}\!\left[
\mathbf{1}\{|X|>2\}(1-\mu(X))
\right]
\approx 0.0064.
\]
Thus, the event
\[
\{|X|>2,\tilde{Y}=0\}
\]
accounts for only about \(0.64\%\) of the population. Among \(n_{\mathrm e}\) reviewed observations, this corresponds to an expected count of approximately \(0.0064\,n_{\mathrm e}\), or about five observations when \(n_{\mathrm e}=800\).
Because this region has little population mass, its contribution to the
population-weighted error is correspondingly small and decreases as
\(n_{\mathrm e}\) grows.

\subsection{Coverage under a fixed expected audit budget}
\label{app:testcoverage}

Let
\[
\mathcal A
=
(-1.5,-0.5)\cup(0.5,1.5),
\qquad
\Pr(X\in\mathcal A)=\frac13,
\]
denote neighborhoods of the two clean decision boundaries.
We fix the target expected review probability at
\(\rho_\star=0.05\)
and define
\[
\pi_\epsilon(x)
=
\begin{cases}
a_\epsilon, & x\in\mathcal A,\\
\epsilon, & x\notin\mathcal A,
\end{cases}
\qquad
a_\epsilon=0.15-2\epsilon.
\]
For
\[
\epsilon\in\{0,0.01,0.02,0.05\},
\]
this gives
\[
a_\epsilon\in\{0.15,0.13,0.11,0.05\},
\qquad
\E[\pi_\epsilon(X)]=0.05.
\]
Using pools of size \(N=20{,}000\), every policy therefore has the same
expected audit count,
\[
N\rho_\star=1{,}000,
\]
while reallocating that budget differently over the domain.
The equality holds in expectation rather than as an enforced equality of
realized audit counts.

For each seed, the same population pool, audit uniforms, and RBF feature map
are shared across the four policies.
The correction-posterior estimator is fitted using reviewed observations only;
no propensity weighting is used in this experiment.

Define
\[
h_{\widehat g}(x)
=
\sum_{v=0}^1
\Pr(\Yt=v\mid X=x)
\left|
\widehat g^{(v)}(x)-g^{(v)}(x)
\right|.
\]
We report the overall population error
\[
\mathcal E_{\mathrm{all}}
=
\E\!\left[h_{\widehat g}(X)\right],
\]
together with the regional errors
\[
\mathcal E_{\mathrm{in}}
=
\E\!\left[
h_{\widehat g}(X)
\mid X\in\mathcal A
\right],
\qquad
\mathcal E_{\mathrm{out}}
=
\E\!\left[
h_{\widehat g}(X)
\mid X\notin\mathcal A
\right].
\]

\begin{table}[t]
\centering
\begin{tabular}{lcccc}
\toprule
\multirow{2}{*}{Region / Metric} & \multicolumn{4}{c}{Exploration Rate ($\epsilon$)} \\
\cmidrule(lr){2-5}
& $0.00$ & $0.01$ & $0.02$ & $0.05$ \\
\midrule
Overall MAE ($\mathcal E_{\mathrm{all}}$) & $1.78 \pm 0.47$ & $1.33 \pm 0.24$ & $\mathbf{1.30 \pm 0.21}$ & $1.55 \pm 0.32$ \\
Inside $\mathcal A$ ($\mathcal E_{\mathrm{in}}$) & $\mathbf{1.99 \pm 0.38}$ & $2.04 \pm 0.41$ & $2.24 \pm 0.45$ & $3.26 \pm 0.79$ \\
Outside $\mathcal A$ ($\mathcal E_{\mathrm{out}}$) & $1.68 \pm 0.69$ & $0.98 \pm 0.24$ & $0.83 \pm 0.21$ & $\mathbf{0.69 \pm 0.19}$ \\
\bottomrule
\end{tabular}
\caption{
Coverage experiment under a fixed expected \(5\%\) review budget.
Entries are scalar class-\(1\) posterior MAE (\(\times 10^{-2}\)), reported as mean \(\pm\) one standard deviation over 20 seeds. 
Regional errors are conditional on the corresponding population region.
Best performing overall and regional allocations are highlighted in bold.
}
\label{tab:e1-coverage}
\end{table}

Table~\ref{tab:e1-coverage} quantifies the finite-sample allocation
trade-off. As randomized exploration increases, the outside-region error
decreases monotonically, while the inside-region error increases because
fewer reviews remain concentrated near the decision boundaries.
Among the evaluated policies, the overall error is lowest at the
intermediate allocation \(\epsilon=0.02\).

\begin{figure}[t]
\centering
\includegraphics[width=0.8\textwidth]
{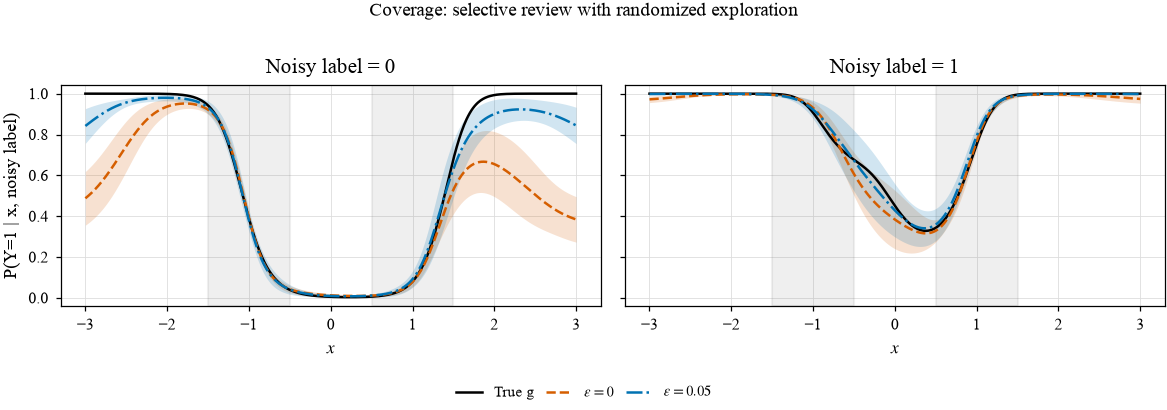}
\caption{
\textbf{Correction-posterior recovery with and without randomized exploration.}
True and fitted correction posteriors under \(\epsilon=0\) and uniform
\(\epsilon=0.05\) auditing.
Shaded regions indicate the selected boundary neighborhoods \(\mathcal A\).
Without exploration, predictions outside \(\mathcal A\) arise entirely from
model extrapolation; positive exploration supplies reviewed observations over
the full support.
Curves show means with one-standard-deviation bands over 20 seeds.
}
\label{fig:e1-coverage-curves}
\end{figure}

Figure~\ref{fig:e1-coverage-curves} illustrates the corresponding
identification issue more directly.
At \(\epsilon=0\), the RBF estimator can extrapolate smoothly outside
\(\mathcal A\), producing finite prediction error despite the absence of
reviewed observations there.
This should not be interpreted as identification without coverage:
the correction data themselves impose no constraints on the population
correction posterior outside the reviewed region.
With positive exploration ($\epsilon=0.05$), reviewed observations are supplied over the
full population support, although this need not minimize finite-sample
error under a fixed audit budget.

\subsection{MNAR review and propensity weighting}
\label{app:testselection}

We next violate EAR through error-triggered review.
An observation is reviewed according to
\[
\pi_m(Y,\Yt)
=
\begin{cases}
0.05, & Y=\Yt,\\
0.05m, & Y\neq\Yt,
\end{cases}
\qquad
m\in\{1,2,3,5\}.
\]
At \(m=1\), review is uniform and satisfies EAR.
For \(m>1\), mislabeled examples are more likely to be reviewed, so the
review decision depends on the unobserved clean label even after conditioning
on \((X,\Yt)\).

Consequently, unweighted fitting on the reviewed subset targets the selected
correction posterior rather than the population correction posterior.
For \(v\in\{0,1\}\), define
\[
\widetilde g^{(v)}(x)
=
\Pr(Y=1\mid X=x,\Yt=v,O=1).
\]
Under the review mechanism above,
\[
\widetilde g^{(0)}(x)
=
\frac{m g^{(0)}(x)}
     {m g^{(0)}(x)+1-g^{(0)}(x)},
\qquad
\widetilde g^{(1)}(x)
=
\frac{g^{(1)}(x)}
     {g^{(1)}(x)+m(1-g^{(1)}(x))}.
\]
Thus error-triggered review shifts the two observed-label branches in
opposite directions.

We compare unweighted fitting with propensity-weighted
correction-posterior fitting using the known review probabilities,
\[
w_i
=
\frac{1}{\pi_m(y_i,\yt_i)}.
\]
At each \(m\), the two methods use exactly the same reviewed observations
and the same RBF feature representation.
Because mislabeled examples are reviewed more frequently as \(m\) increases,
the expected number of reviewed examples also increases, from approximately
\(1{,}000\) at \(m=1\) to \(1{,}456\) at \(m=5\).

Table~\ref{tab:e1-mnar} quantifies the resulting selection effect. As error-triggered review becomes stronger, the error of the unweighted estimator increases substantially even though the expected number of reviewed examples grows. In contrast, propensity-weighted fitting remains close to the population correction posterior, indicating that the deterioration of the unweighted estimator is driven by the composition of the reviewed sample rather than by insufficient supervision. At \(m=1\), all inverse-propensity weights are constant; because the implemented logistic estimator is regularized and uses raw, unnormalized sample weights, this constant rescaling slightly changes the effective regularization strength. We therefore do not interpret the small difference between the unweighted and weighted fits at \(m=1\) as a selection-correction effect. For \(m>1\), however, the relative weights correct the clean-label-dependent selection tilt characterized by Proposition~\ref{prop:mnar}. When these relative review propensities are unknown, Proposition~\ref{prop:mnar} implies non-identification, motivating sensitivity analysis rather than a generic point-correction procedure.

\begin{table}[t]
\centering
\begin{tabular}{lcccc}
\toprule
 & \multicolumn{4}{c}{$m$} \\
\cmidrule(lr){2-5}
 & 1 & 2 & 3 & 5 \\
\midrule
Expected Reviews & $1000$ & $1114$ & $1228$ & $1456$ \\
\midrule
\multicolumn{5}{l}{MAE ($\times 10^{-2}$)} \\
\quad Unweighted & $\mathbf{1.55 \pm 0.32}$ & $3.38 \pm 0.52$ & $5.35 \pm 0.53$ & $8.11 \pm 0.55$ \\
\quad Weighted (IPW) & $1.74 \pm 0.37$ & $\mathbf{1.37 \pm 0.27}$ & $\mathbf{1.20 \pm 0.26}$ & $\mathbf{1.12 \pm 0.20}$ \\
\bottomrule
\end{tabular}
\caption{\textbf{Correction-posterior error under MNAR review.}
Population class-$1$ posterior MAE, reported as mean $\pm$ one standard
deviation over 20 seeds. Best-performing methods are highlighted in bold.}
\label{tab:e1-mnar}
\end{table}

\subsection{Clean-risk estimation under known propensities}
\label{app:risk-estimators}

\begin{table}[t]
\centering
\small
\setlength{\tabcolsep}{4.5pt}
\renewcommand{\arraystretch}{1.05}
\begin{tabular*}{\linewidth}{@{\extracolsep{\fill}}c l r c r r@{}}
\toprule
Audit frac. $\rho$
& Estimator
& \multicolumn{1}{c}{Bias}
& 95\% CI
& \multicolumn{1}{c}{SD}
& \multicolumn{1}{c}{RMSE} \\
\midrule

\multirow{3}{*}{0.01}
& Plug-in &  \phantom{-}0.0210 & $[\phantom{-}0.0194,\ \phantom{-}0.0227]$ & 0.0118 & 0.0241 \\
& IPW     &           -0.0001 & $[-0.0031,\ \phantom{-}0.0030]$           & 0.0221 & 0.0221 \\
& DR      &  \phantom{-}0.0011 & $[-0.0013,\ \phantom{-}0.0034]$           & 0.0172 & \textbf{0.0172} \\
\addlinespace[2pt]

\multirow{3}{*}{0.02}
& Plug-in & \phantom{-}0.0119 & $[\phantom{-}0.0107,\ \phantom{-}0.0131]$ & 0.0085 & 0.0146 \\
& IPW     & \phantom{-}0.0010 & $[-0.0011,\ \phantom{-}0.0031]$           & 0.0151 & 0.0151 \\
& DR      & \phantom{-}0.0003 & $[-0.0011,\ \phantom{-}0.0017]$           & 0.0100 & \textbf{0.0100} \\
\addlinespace[2pt]

\multirow{3}{*}{0.05}
& Plug-in & \phantom{-}0.0058 & $[\phantom{-}0.0050,\ \phantom{-}0.0066]$ & 0.0061 & 0.0084 \\
& IPW     & \phantom{-}0.0016 & $[\phantom{-}0.0002,\ \phantom{-}0.0031]$ & 0.0103 & 0.0104 \\
& DR      & \phantom{-}0.0007 & $[-0.0003,\ \phantom{-}0.0016]$           & 0.0067 & \textbf{0.0067} \\
\addlinespace[2pt]

\multirow{3}{*}{0.10}
& Plug-in & \phantom{-}0.0031 & $[\phantom{-}0.0025,\ \phantom{-}0.0037]$ & 0.0043 & 0.0052 \\
& IPW     & \phantom{-}0.0001 & $[-0.0008,\ \phantom{-}0.0011]$           & 0.0070 & 0.0070 \\
& DR      & \phantom{-}0.0001 & $[-0.0006,\ \phantom{-}0.0007]$           & 0.0048 & \textbf{0.0048} \\
\addlinespace[2pt]

\multirow{3}{*}{0.20}
& Plug-in & \phantom{-}0.0014 & $[\phantom{-}0.0010,\ \phantom{-}0.0019]$ & 0.0032 & \textbf{0.0035} \\
& IPW     & \phantom{-}0.0003 & $[-0.0004,\ \phantom{-}0.0010]$           & 0.0049 & 0.0049 \\
& DR      &          -0.0001 & $[-0.0006,\ \phantom{-}0.0004]$           & 0.0036 & 0.0036 \\
\bottomrule
\end{tabular*}

\caption{
\textbf{Clean-risk estimation under partial auditing.}
Results are averaged over 200 independent pool-and-audit repetitions for each
audit fraction $\rho$.
Plug-in and doubly robust (DR) estimators use five-fold cross-fitted correction
posteriors.
Bias denotes the mean estimation error, with normal-approximation 95\%
confidence intervals; SD is the across-repetition standard deviation.
Bold indicates the lowest RMSE for each audit fraction.
}
\label{tab:risk-estimators}
\end{table}

Unlike Appendix~\ref{app:testselection}, where propensity weighting is used
to correct selection bias in correction-posterior estimation, we now study
estimation of the clean risk \(R(f)\) of a fixed predictor.
Proposition~\ref{prop:dr} characterizes inverse-propensity and doubly robust
estimators under known review propensities.
We examine their finite sample bias-variance behavior using the controlled testbed defined in Appendix~\ref{app:testbed}.
This experiment evaluates risk estimation only; it does not train an additional downstream PCL predictor.

We fix
\[
f(x)
=
\mathbf 1\{|x|>1.2\},
\qquad
\ell(f(x),y)
=
\mathbf 1\{f(x)\neq y\}.
\]

The threshold differs from the clean Bayes boundary at \(|x|=1\), making
the probe deliberately imperfect.
Its population clean risk, computed by numerical integration, is
\(
R(f)
=
0.1037.
\)

For each
\[
\rho
\in
\{0.01,0.02,0.05,0.10,0.20\},
\]
we generate 200 independent pools of size \(N=20{,}000\) and draw uniform
EAR audits
\[
O_i\sim\operatorname{Bernoulli}(\rho).
\]
The reported variation therefore includes both population-pool sampling
and audit sampling.

To prevent an observation's own reviewed clean label from entering its
nuisance prediction, we estimate the correction posterior by five-fold
cross-fitting.
For each fold, the RBF correction model is trained on reviewed observations
in the remaining four folds and evaluated on the held-out fold.
Writing \(k(i)\) for the fold containing observation \(i\), define
\[
\widehat g^{\mathrm{OOF}}_y(x_i,\yt_i)
=
\widehat g^{(-k(i))}_y(x_i,\yt_i),
\qquad y\in\{0,1\}.
\]
Thus every observation receives an out-of-fold correction-posterior
prediction from a model that excludes its own clean outcome.

Let
\[
L_i
=
\ell(f(x_i),y_i), 
\quad \text{and} \quad
\widehat L_{g,i}
=
\sum_{y\in\{0,1\}}
\widehat g_y^{\mathrm{OOF}}(x_i,\yt_i)
\ell(f(x_i),y).
\]
We evaluate
\[
\widehat R_{\mathrm{Plug\text{-}in}}
=
\frac1N
\sum_{i=1}^N
\widehat L_{g,i},
\]
\[
\widehat R_{\mathrm{IPW}}
=
\frac1N
\sum_{i=1}^N
\frac{O_i}{\rho}L_i,
\]
and
\[
\widehat R_{\mathrm{DR}}
=
\frac1N
\sum_{i=1}^N
\left[
\widehat L_{g,i}
+
\frac{O_i}{\rho}
\left(
L_i-\widehat L_{g,i}
\right)
\right].
\]

Conditional on the nuisance-training data outside observation \(i\)'s fold
and on \((x_i,y_i,\yt_i)\), the out-of-fold prediction does not depend on
\(O_i\).
Hence under the known uniform review mechanism,
\[
\E_{O_i}
\left[
\widehat L_{g,i}
+
\frac{O_i}{\rho}
(L_i-\widehat L_{g,i})
\right]
=
L_i,
\]
and analogously
\[
\E_{O_i}
\left[
\frac{O_i}{\rho}L_i
\right]
=
L_i.
\]
Cross-fitting therefore preserves the relevant unbiasedness mechanism while
allowing the nuisance posterior to be estimated from the same overall pool.
Because out-of-fold terms can share nuisance-training data, we interpret this
experiment as a finite-sample validation of the bias-variance behavior in
Proposition~\ref{prop:dr}, rather than as a direct numerical verification of
its fixed-\(\widehat g\) variance identity.

\begin{figure}[t]
\centering
\includegraphics[width=0.49\textwidth]{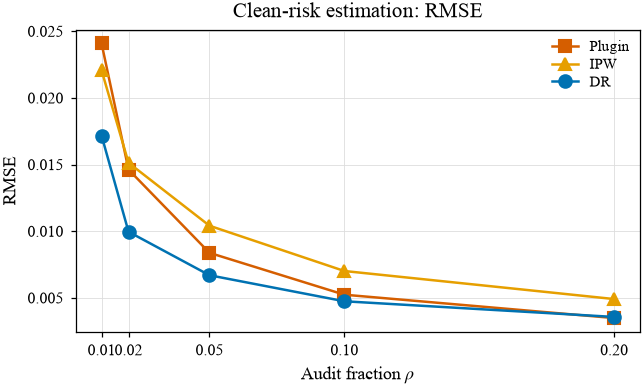}
\hfill
\includegraphics[width=0.49\textwidth]{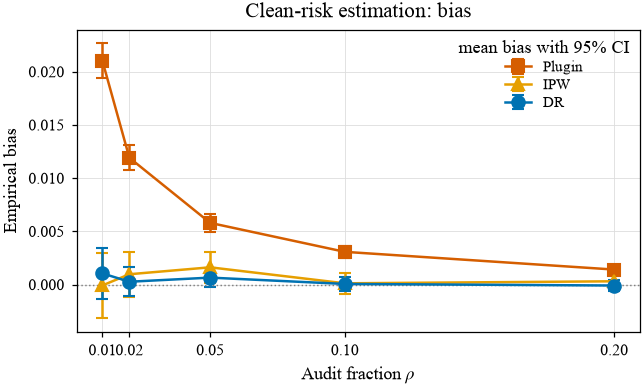}
\caption{
\textbf{Clean-risk estimation under known uniform audit propensities.}
\textbf{Left:} RMSE of the plug-in, IPW, and doubly robust estimators.
At low audit rates, IPW incurs a large variance penalty, whereas DR uses the
estimated correction posterior to reduce RMSE.
\textbf{Right:} Empirical bias with 95\% confidence intervals for the mean.
The plug-in bias decreases with the audit budget, while all reported DR
intervals contain zero.
}
\label{fig:risk-estimators}
\end{figure}

Table~\ref{tab:risk-estimators} reports empirical bias, standard deviation,
and RMSE over the 200 independent repetitions, while
Figure~\ref{fig:risk-estimators} summarizes the corresponding bias-variance
trade-off across audit fractions.
At low audit rates, the plug-in estimator has relatively low variance but
substantial bias from correction-posterior estimation, whereas IPW remains
approximately unbiased but incurs a large variance penalty.
DR combines the two sources of information: its empirical bias remains small
while its RMSE is lower than that of IPW across all reported audit fractions.
As the audit fraction increases, the plug-in bias shrinks and its RMSE
approaches that of DR; at \(\rho=0.20\), the plug-in estimator attains slightly
lower RMSE, illustrating that unbiased augmentation need not minimize
finite-sample mean squared error in every regime.

All five DR bias confidence intervals contain zero.
One finite Monte Carlo interval for IPW, at \(\rho=0.05\), does not contain
zero despite the estimator's theoretical unbiasedness under the specified
audit mechanism.
We report the realized simulations without altering seeds or estimators to
enforce nominal coverage.

\section{Real-Noise Benchmarks and Large-Label-Space Analysis}
\label{app:benchsetting}

\subsection{Real-noise benchmark setup}
\label{app:benchconfig}
\paragraph{Datasets and backbones.}
We evaluate on five real-noise classification settings:
CIFAR-10N Aggregate, CIFAR-10N Worst, CIFAR-100N, AlleNoise, and a
paired-training adaptation of Clothing1M.

The three CIFAR-N settings contain 50,000 training and 10,000 clean test
images.
Their empirical training-label noise rates are $9.03\%$, $40.21\%$, and
$40.20\%$, respectively.
We use the released \texttt{aggre\_label}, \texttt{worse\_label}, and
\texttt{noisy\_label} annotations.
All CIFAR-N experiments use a PreAct ResNet-18 trained from scratch.
Training images are randomly cropped to $32\times32$ after four-pixel
reflective padding and randomly horizontally flipped.

AlleNoise contains 502,310 e-commerce product titles from 5,692 leaf
categories, with seller-assigned noisy labels and expert-corrected labels.
We use a fixed, run-independent 90/10 split, yielding 452,079 training and
50,231 test examples.
A lower-cased word-level vocabulary is constructed from the training split
only; 1,024 hashed buckets are reserved for out-of-vocabulary tokens, and
titles are truncated to 32 tokens.
The classifier is a four-layer Transformer with hidden dimension 256, four
attention heads, 1,024-dimensional feed-forward layers, dropout 0.1,
learned positional embeddings, and masked-mean pooling.

The standard Clothing1M noisy-training pool does not contain a clean label
for every noisy training image and therefore does not directly instantiate
our paired-observation setting.
We construct a paired training pool using only official clean-training images
for which an original noisy annotation is also available.
We do not synthesize missing clean or noisy labels.
Evaluation is performed on the official clean test set, and the clean
validation set is not used for training, early stopping, or model selection.
All methods use an ImageNet-1K-V1-pretrained ResNet-50 with a newly
initialized 14-class output layer.
Images are resized to 256 pixels; training uses random $224\times224$ crops
and horizontal flips, and evaluation uses center crops.
This paired-training adaptation is distinct from the standard full-million
Clothing1M protocol, and the corresponding results should not be directly
compared with numbers reported under the standard protocol.

Table~\ref{tab:e2-hyperparameters} summarizes the dataset-level model
configurations and optimization settings used throughout the real-noise
experiments.
\begin{table*}[t]
\centering
\small
\setlength{\tabcolsep}{4pt}
\begin{tabular}{lcccc}
\toprule
Configuration & CIFAR-10N & CIFAR-100N & AlleNoise & Clothing1M paired \\
\midrule
Backbone & PreAct-RN18 & PreAct-RN18 & Transformer & RN50-ImageNet \\
Classes & 10 & 100 & 5,692 & 14 \\
Final training epochs & 100 & 100 & 20 & 10 \\
Training batch size & 128 & 128 & 256 & 32 \\
Evaluation batch size & 512 & 512 & 1,024 & 128 \\
Optimizer & SGD & SGD & AdamW & SGD \\
Initial learning rate & 0.02 & 0.02 & $3\times10^{-4}$ & 0.002 \\
Momentum & 0.9 & 0.9 & -- & 0.9 \\
Weight decay & $5\times10^{-4}$ & $5\times10^{-4}$ & 0.01 & 0.001 \\
Nesterov momentum & yes & yes & -- & yes \\
LR schedule & cosine & cosine & cosine & cosine \\
LR warm-up & 0 & 0 & 1 epoch & 0 \\
Gradient clipping & none & none & 1.0 & none \\
Evaluation interval & 5 & 5 & 2 & 1 \\
\midrule
PCL noisy-label warm-up & 30 & 30 & 6 & 3 \\
PCL channel epochs & 60 & 60 & 12 & 6 \\
PCL channel learning rate & 0.02 & 0.02 & $3\times10^{-4}$ & 0.002 \\
PCL channel weight decay & $5\times10^{-4}$ & $5\times10^{-4}$ & 0.01 & 0.001 \\
PCL channel head & per-label & embedding & embedding & per-label \\
PCL cross-fitting folds & 2 & 2 & 2 & 2 \\
PCL corrected targets & dense & dense & top-16 & dense \\
\midrule
GLC warm-up epochs & 30 & 30 & 6 & 3 \\
L2RW meta learning rate & 0.02 & 0.02 & $3\times10^{-4}$ & 0.002 \\
BLTM warm-up epochs & 30 & 30 & 6 & 3 \\
BLTM transition epochs & 30 & 30 & 6 & 3 \\
DivideMix warm-up epochs & 10 & 30 & 4 & 1 \\
DivideMix $\lambda_u$ & 25 & 150 & 25 & 0 \\
DivideMix Beta parameter $\alpha$ & 4 & 4 & 4 & 0.5 \\
DivideMix temperature & 0.5 & 0.5 & 0.5 & 0.5 \\
DivideMix ramp-up epochs & 16 & 30 & 4 & 4 \\
\bottomrule
\end{tabular}
\caption{Dataset-level optimization settings for the real-noise experiments.
``Final training epochs'' excludes the additional warm-up and channel
estimation stages of PCL, GLC, and BLTM.
DivideMix includes its warm-up within its configured total training schedule.}
\label{tab:e2-hyperparameters}
\end{table*}

\paragraph{Audit construction and information regimes.}
For a noisy training pool of size $N$ and audit rate $\rho$, we reveal the
clean labels of
\[
    n_\mathrm{e}=\operatorname{round}(\rho N)
\]
examples.
Audits are sampled without replacement and stratified by the observed noisy
label.
The resulting selection probability may depend on $\tilde Y$ but not on the
unobserved clean label, satisfying the edits-at-random condition.

Every method evaluated on the same dataset, audit rate, and random seed
receives exactly the same audited subset whenever the method uses trusted
supervision.
Noisy-only methods do not receive the audited labels.
Different audit rates are sampled independently rather than being nested.

The audit-fraction study on the three CIFAR-N settings uses
\[
    \rho\in\{0.5,1,2,5,10,20\}\%
\]
and compares Noisy CE, Audit-only, Replace-corrected, Fresh-clean, PCL, and
the All-clean skyline.

For Fresh-clean, the clean label budget is matched to PCL, but the clean
labels are taken from instances disjoint from the audited correction set.
Thus Fresh-clean observes the same number of clean labels but does not observe
same-instance $(\tilde y,y)$ correction pairs.

The broader benchmark comparison uses
\[
    \rho\in\{1,5,10\}\%
\]
and compares Noisy CE, GLC, L2RW, DivideMix, BLTM, PCL,
PCL+DivideMix, and All-clean.

\paragraph{PCL implementation.}
PCL first trains a noisy-label classifier to initialize the representation
used by the correction model.
The correction posterior 
\[
    \widehat g_y(x,\tilde y)
    \approx
    P(Y=y\mid X=x,\tilde Y=\tilde y)
\]
is then fitted on audited correction pairs using two-fold cross-fitting.

For each fold, the correction model is trained on audited examples outside the
fold and is used to construct corrected targets for examples inside the fold.
Audited examples use a point mass on the observed clean label.
A newly initialized classifier is subsequently trained on the complete
training pool using
\[
    \widehat R_{\mathrm{PCL}}(f)
    =
    \frac{1}{N}
    \sum_{i=1}^{N}
    \sum_y
    \widehat g_y(x_i,\tilde y_i)
    \ell(f(x_i),y).
\]

For CIFAR-10N and paired Clothing1M, the correction posterior uses a separate
linear output head for each conditioning noisy label.
CIFAR-100N and AlleNoise instead use an embedding-conditioned head in order
to share parameters across noisy labels and avoid the
$O(K^2d)$ parameter cost of a fully interacted design.
The channel additionally contains a residual-to-identity bias reflecting the
fact that most observed labels are correct.

For AlleNoise, storing the full
$452{,}079\times5{,}692$ corrected-target matrix would require approximately
10\,GB in single precision.
We therefore retain the top-16 posterior entries for each training example
and renormalize them before downstream training. We further examine the sensitivity of downstream performance to this top-k approximation in Appendix~\ref{app:allenoise}.

Theorem~\ref{thm:erm} assumes a bounded loss and a correction estimator fixed independently of the downstream pool. Our deep benchmarks optimize ordinary, unbounded cross-entropy. Moreover, although the correction-posterior likelihood is two-fold cross-fitted, the representation warm up uses the full noisy pool. Thus, the benchmark learner should be viewed as a practical counterpart of the theoretical estimator, rather than a setting to which Theorem~\ref{thm:erm} applies verbatim.

\paragraph{Baselines.}
Noisy CE trains on the complete noisy training pool.
Audit-only trains only on the $n_\mathrm{e}$ audited clean examples.
Replace-corrected replaces the noisy label of each audited example by its
clean label and otherwise performs ordinary cross-entropy training.
Fresh-clean performs an analogous clean-label replacement on an equally sized
set of instances disjoint from the correction set, thereby matching the
clean-label budget without observing same-instance edit pairs.
All-clean trains using the clean label of every training example and serves
only as a skyline.

GLC first trains a noisy-label classifier and estimates a class-conditional
corruption matrix from the audited examples.
It then applies forward loss correction, while audited examples use their
clean labels directly.

L2RW treats audited examples as a clean meta-validation stream and
differentiates through a virtual noisy-data update to obtain non-negative
per-example training weights.

DivideMix trains two networks that alternately fit a two-component Gaussian
mixture model to the peer network's per-example losses.
In our trusted-data adaptation, audited examples are always assigned to the
labeled partition, use their clean labels, and receive clean probability one.
The labeled-partition size is calibrated using the disagreement rate
observed on the audited subset.
For AlleNoise, the two textual input views are identical and input MixUp is
disabled because integer token IDs cannot be convexly interpolated; label
refinement and the unlabeled consistency objective are retained.

BLTM estimates an instance-dependent forward transition
\[
    T_{yj}(x)
    =
    P(\tilde Y=j\mid Y=y,X=x).
\]
The transition model is initialized from a Laplace-smoothed
class-conditional confusion matrix estimated from audited pairs.
The noisy-label-pretrained backbone is frozen while the transition model is
fitted.
No distilled pseudo-labeled examples are used.
PCL and BLTM use the same channel-head family and the same capacity rule.
For AlleNoise, BLTM approximates the forward mixture using the top-16
candidate clean labels rather than summing over all 5,692 classes.

Correction-pair baselines. We additionally implement the label-cleaning approach of \citet{veit2017learning}, CleanNet~\citep{lee2018cleannet}, and the alignment-set method of \citet{tjandra2023leveraging}. Each method is evaluated using the same noisy training pool and audited examples available to PCL at the corresponding audit rate. We adapt the methods to the benchmark label spaces and model backbones while preserving their respective correction-learning objectives.

PCL+DivideMix uses the same cross-fitted estimated correction posterior
as PCL.
It replaces DivideMix's one-hot noisy-label refinement prior by
$\widehat g(x,\tilde y)$ while retaining the remaining two-network DivideMix
procedure.

\paragraph{Evaluation and compute.}
Every configuration is run with seeds $\{0,1,2\}$.
We report final-epoch clean-test top-1 accuracy as the mean and one sample
standard deviation over the three seeds.
Test accuracy is evaluated periodically for diagnostics, but best-test
checkpoint selection is never used.
AlleNoise top-5 accuracy is additionally logged for diagnostics.

Experiments run on a single compute node with eight NVIDIA A100 GPUs and
96 allocated CPU cores.
Eight independent workers are launched, each assigned one GPU and a disjoint,
cost-balanced subset of the experiment grid.
Individual models do not use distributed data parallelism.
Standard CUDA phases use automatic mixed precision;
L2RW disables mixed precision because it requires double backward through a
virtual update, and the custom DivideMix loop runs in full precision.

\subsection{Controlled Ablation on Noisy-Label Conditioning}
\label{app:conditioning_ablation}

\paragraph{Objective.}
To isolate the empirical contribution of conditioning on the
original noisy label $\Yt$, we compare three correction targets:
\[
\ghat(y\mid\Yt),\qquad
\ghat(y\mid x),\qquad
\ghat(y\mid x,\Yt).
\]
All three variants use the same audited examples and the same
downstream corrected-risk training procedure. In particular,
the comparison between $\ghat(y\mid x)$ and
$\ghat(y\mid x,\Yt)$ examines the incremental benefit of
providing $\Yt$ to the correction model.

\paragraph{Audited subsets and data splits.}
For each dataset, audit fraction $\rho$, and random seed,
we generate a single audited subset, stratified by the
observed noisy label, and reuse exactly the same example
indices for all correction-model variants.
The two-fold cross-fitting partitions of the audited
examples are identical across variants, as are the
standard CIFAR-N train/test splits.
For audited examples, the downstream training target is
the observed clean one-hot label in every variant.

\paragraph{Representation initialization.}
Both instance-conditioned models use a PreAct ResNet-18
backbone with the same noisy-label warm-start procedure.
The backbone is pretrained for 30 epochs using
cross-entropy on the noisy-label training pool, with
matched random seeds, data order, and optimization settings.
No audited clean labels are used during warm-start training.
Both correction models subsequently fine-tune their
backbones.

\paragraph{Correction-model capacity.}
The two instance-conditioned correction models share
the same backbone architecture but use different heads.
For CIFAR-10N, $\ghat(y\mid x,\Yt)$ uses a
noisy-label-indexed linear head, whereas
$\ghat(y\mid x)$ uses a single linear head.
For CIFAR-100N, the full model includes a noisy-label
embedding and an identity bias, which are absent from
the $x$-only model.
The additional noisy-label-specific parameters account
for less than 1\% of the total model capacity:
approximately 46K parameters on CIFAR-10N and 77K
on CIFAR-100N, compared with approximately 11.2M
parameters in the full model.

\paragraph{Training budgets.}
All correction models are trained for 60 epochs with
matched learning rates, weight decay, and batch sizes.
For downstream evaluation, each variant trains a
freshly initialized classifier for 100 epochs using
the same corrected-risk objective and training protocol.
Thus, the audited labels, data partitions, backbone
architecture, and training budgets are controlled,
while the correction head and its conditioning inputs
differ as specified above.

\paragraph{Results.}
Table~\ref{tab:conditioning_ablation} reports downstream
classification accuracy across three datasets and three
audit fractions. Conditioning on both $x$ and $\Yt$
outperforms the $x$-only model in eight of nine
configurations and the noisy-label-only model in all
nine configurations. The differences are small for
CIFAR-10N Worst at the 5\% and 10\% audit fractions,
while the gains on CIFAR-100N are more pronounced.

\begin{table}[t]
\centering
\small
\setlength{\tabcolsep}{5pt}
\caption{Downstream classification accuracy (\%)
for correction targets with different conditioning
inputs. The same audited examples and downstream
training procedure are used across variants.}
\label{tab:conditioning_ablation}
\begin{tabular}{llccc}
\toprule
Dataset & Audit
& $\ghat(y\mid\Yt)$
& $\ghat(y\mid x)$
& $\ghat(y\mid x,\Yt)$ \\
\midrule
CIFAR-10N Agg. & 1\%
& $89.69\pm0.37$ & $87.03\pm2.99$
& $\mathbf{90.29\pm0.06}$ \\
& 5\%
& $90.09\pm0.16$ & $90.49\pm0.36$
& $\mathbf{91.20\pm0.07}$ \\
& 10\%
& $90.33\pm0.22$ & $90.55\pm0.17$
& $\mathbf{91.62\pm0.38}$ \\
\midrule
CIFAR-10N Worst & 1\%
& $65.80\pm0.11$ & $73.75\pm5.63$
& $\mathbf{75.09\pm0.80}$ \\
& 5\%
& $68.68\pm0.20$ & $\mathbf{83.69\pm0.57}$
& $83.62\pm0.38$ \\
& 10\%
& $70.76\pm1.37$ & $86.69\pm0.31$
& $\mathbf{86.71\pm0.32}$ \\
\midrule
CIFAR-100N & 1\%
& $50.49\pm0.63$ & $39.90\pm0.59$
& $\mathbf{52.79\pm0.46}$ \\
& 5\%
& $52.68\pm0.61$ & $57.70\pm0.31$
& $\mathbf{61.65\pm0.15}$ \\
& 10\%
& $55.31\pm0.05$ & $61.23\pm0.87$
& $\mathbf{63.95\pm0.30}$ \\
\bottomrule
\end{tabular}
\end{table}

\paragraph{Interpretation.}
By the law of total probability,
\[
\sum_{\tilde y}
P(\Yt=\tilde y\mid X=x)
g(y\mid x,\tilde y)
=
P(Y=y\mid X=x).
\]
Consequently, both the true instance-only posterior
and the true instance-and-noisy-label posterior recover
the same population clean risk.
The ablation therefore examines their finite-sample
behavior under matched training conditions.
It does not establish that one posterior is universally
easier to estimate, nor does it isolate every effect of
the differing correction-head parameterizations.

\subsection{DivideMix Baseline Clarification and Training-Recipe Ablations}
\label{app:dividemix_ablation}

\paragraph{Experimental configurations.}
The DivideMix baseline in Table~\ref{tab:e2b} uses a trusted-data adaptation in which the available audited labels are incorporated into training, as described in Appendix~\ref{app:benchconfig}. This ensures that the comparison with PCL uses the same audited subset, but differs from the original audit-free DivideMix algorithm.

To clarify the effect of this adaptation and investigate the contribution of PCL, we conduct additional ablations under two training configurations:
(i) the setting used in Table~\ref{tab:e2b}, with PreAct ResNet-18, 100 epochs, batch size 128, and a cosine learning-rate schedule; and
(ii) the original DivideMix recipe, with ResNet-34, 300 epochs, batch size 64, and a step learning-rate schedule.
We also include the previously reported DivideMix results from \citet{wei2022learning} for reference.

For each configuration, we compare audit-free DivideMix with PCL-based variants and, where applicable, their trusted-data-adapted counterparts. Within each training configuration and audit rate, the adapted methods use the same audited subset. All results are clean test accuracy (\%), reported as mean $\pm$ standard deviation over seeds.

\begin{table}[t]
\centering
\caption{DivideMix training-recipe and trusted-data ablations on CIFAR-N. Audit rates are 1\%, 5\%, and 10\%. A dash indicates that no audited labels are used; these results therefore do not vary with the audit rate. The submitted Table 1 corresponds to the trusted-data-adapted rows under PreAct ResNet-18.}
\label{tab:dividemix_ablation}
\footnotesize
\setlength{\tabcolsep}{4pt}
\renewcommand{\arraystretch}{1.08}
\resizebox{\linewidth}{!}{%
\begin{tabular}{llccc}
\toprule
Method & Audit & CIFAR-10N (Agg.) & CIFAR-10N (Worst) & CIFAR-100N \\
\midrule

\multicolumn{5}{l}{\textit{Reported results: Wei et al. (2022), ResNet-34}} \\
DivideMix & -- & $95.01\pm0.71$ & $92.56\pm0.42$ & $71.13\pm0.48$ \\
\midrule

\multicolumn{5}{l}{\textit{Table 1 recipe: PreAct ResNet-18, 100 epochs}} \\
DivideMix & -- & $93.89\pm0.24$ & $87.93\pm0.63$ & $65.59\pm0.23$ \\
DivideMix + adaptation & 1\% & $89.39\pm0.81$ & $88.52\pm0.84$ & $65.04\pm0.90$ \\
 & 5\% & $90.02\pm0.19$ & $90.06\pm0.38$ & $66.41\pm0.29$ \\
 & 10\% & $90.71\pm0.33$ & $90.84\pm0.53$ & $67.56\pm0.11$ \\
PCL + DivideMix + adaptation & 1\% & $89.56\pm0.73$ & $86.27\pm0.23$ & $63.05\pm0.60$ \\
 & 5\% & $89.71\pm0.20$ & $90.31\pm0.24$ & $67.27\pm0.16$ \\
 & 10\% & $90.69\pm0.43$ & $91.21\pm0.49$ & $68.76\pm0.26$ \\
\midrule

\multicolumn{5}{l}{\textit{Original DivideMix recipe: ResNet-34, 300 epochs}} \\
DivideMix & -- & $95.79\pm0.18$ & $93.53\pm0.17$ & $70.11\pm0.12$ \\
PCL + DivideMix ($\hat{g}$ prior) & 1\% & $95.76\pm0.12$ & $89.07\pm1.44$ & $66.86\pm0.29$ \\
 & 5\% & $95.63\pm0.04$ & $92.18\pm0.06$ & $71.47\pm0.32$ \\
 & 10\% & $95.61\pm0.18$ & $93.60\pm0.17$ & $72.07\pm0.68$ \\
\midrule

\multicolumn{5}{l}{\textit{Original DivideMix recipe with trusted-data adaptation}} \\
DivideMix + adaptation & 1\% & $95.55\pm0.22$ & $93.11\pm0.31$ & $70.74\pm0.39$ \\
 & 5\% & $95.89\pm0.23$ & $94.10\pm0.30$ & $72.19\pm0.34$ \\
 & 10\% & $95.91\pm0.13$ & $94.47\pm0.12$ & $73.27\pm0.28$ \\
PCL + DivideMix + adaptation & 1\% & $95.71\pm0.08$ & $89.37\pm0.89$ & $67.60\pm0.54$ \\
 & 5\% & $95.71\pm0.26$ & $92.41\pm0.50$ & $72.57\pm0.17$ \\
 & 10\% & $95.58\pm0.11$ & $93.88\pm0.18$ & $73.48\pm0.46$ \\
\bottomrule
\end{tabular}%
}
\end{table}

\paragraph{Results and discussion.}
The results highlight the importance of the training recipe when comparing DivideMix-based methods. Under the original ResNet-34 recipe, our reproduction of audit-free DivideMix achieves performance comparable to or higher than the results reported by \citet{wei2022learning}. The lower results in Table~\ref{tab:e2b} therefore reflect differences in the experimental configuration, including the backbone, training schedule, and trusted-data adaptation.

The additional ablations also reveal that the benefits of PCL are not uniform. On CIFAR-10N Aggregate, the original DivideMix recipe already achieves near-saturated performance, leaving little room for improvement. On CIFAR-10N Worst, adding PCL provides modest gains over the adapted DivideMix baseline at higher audit rates under the PreAct ResNet-18 recipe, but trusted-data adaptation alone performs better under the original ResNet-34 recipe.

On CIFAR-100N, the contribution of PCL becomes more apparent as additional corrections are available. Under the original DivideMix recipe, incorporating the estimated correction prior improves performance over audit-free DivideMix at 5\% and 10\% audits. When controlling for the same audited subset through trusted-data adaptation, PCL provides smaller additional improvements at these audit rates, while degrading performance at 1\%.

These findings indicate that PCL is not a universal replacement for established robust-learning methods. Rather, its correction signal can complement them under suitable conditions, with benefits depending on the correction budget and the underlying training configuration.

\subsection{AlleNoise cardinality stress test}
\label{app:allenoise}

AlleNoise provides a stress test for correction-posterior estimation in an
extreme label space.
The full dataset contains \(5{,}692\) classes, so even a substantial audit
budget yields relatively sparse paired supervision for each observed label.
As shown in Table~\ref{tab:e2b}, vanilla PCL performs poorly at very small
audit fractions but improves sharply as additional correction pairs become
available.

This behavior suggests a finite-sample estimation problem rather than a
limitation caused simply by the parameterization of the correction model.
Our AlleNoise implementation uses an embedding-conditioned correction head
rather than a fully interacted \(K\times K\) categorical transition matrix,
allowing parameters to be shared across labels.
Nevertheless, as the label space grows, each observed noisy label is supported
by fewer audited corrections, making the instance-dependent correction
posterior
\[
g(y\mid x,\tilde y)
\]
increasingly difficult to estimate.

To examine this effect directly, we construct nested AlleNoise subsets with
\[
K\in\{100,500,1000,2000,5692\}.
\]
Classes are ranked by frequency in the fixed training split, and each smaller
benchmark contains the \(K\) most frequent classes.
The subsets are therefore nested and deterministic across random seeds.
The test split is restricted to the same label set, labels are remapped to
contiguous indices, and no examples are synthesized.

For every value of \(K\), we train Noisy CE and All-clean once per random seed
and evaluate PCL at
\[
\rho\in\{1,5,10\}\%.
\]
The model architecture, optimization procedure, cross-fitting scheme, and
top-\(16\) posterior approximation are kept identical to the full AlleNoise
experiment, except for the output-label dimension.
No additional hyperparameter tuning is performed for any value of \(K\).

\begin{figure}[t]
    \centering

    \begin{minipage}[t]{0.48\textwidth}
        \centering
        \includegraphics[width=\linewidth]
            {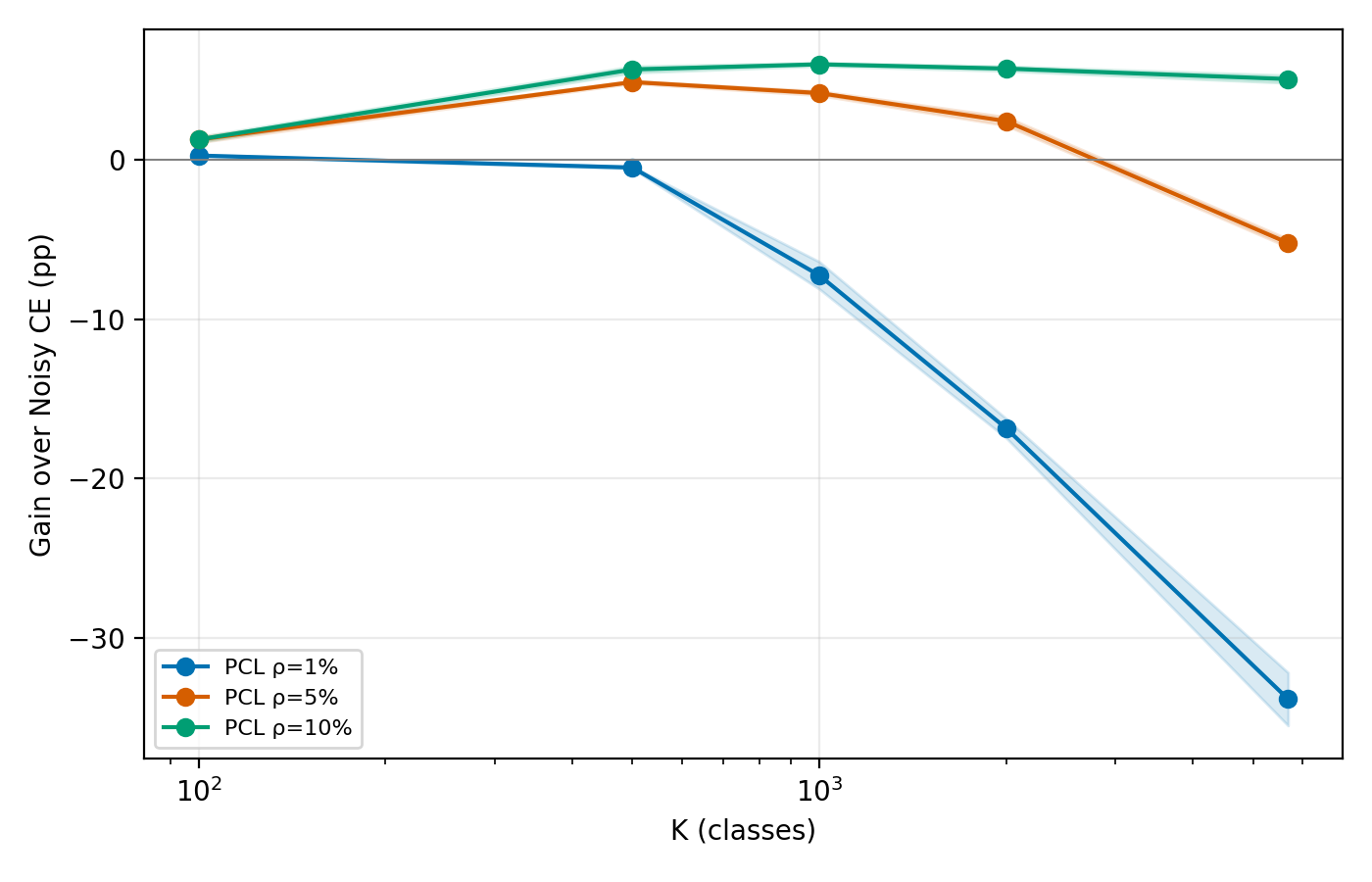}
        \textbf{(a)} Gain over Noisy CE
    \end{minipage}
    \hfill
    \begin{minipage}[t]{0.48\textwidth}
        \centering
        \includegraphics[width=\linewidth]
            {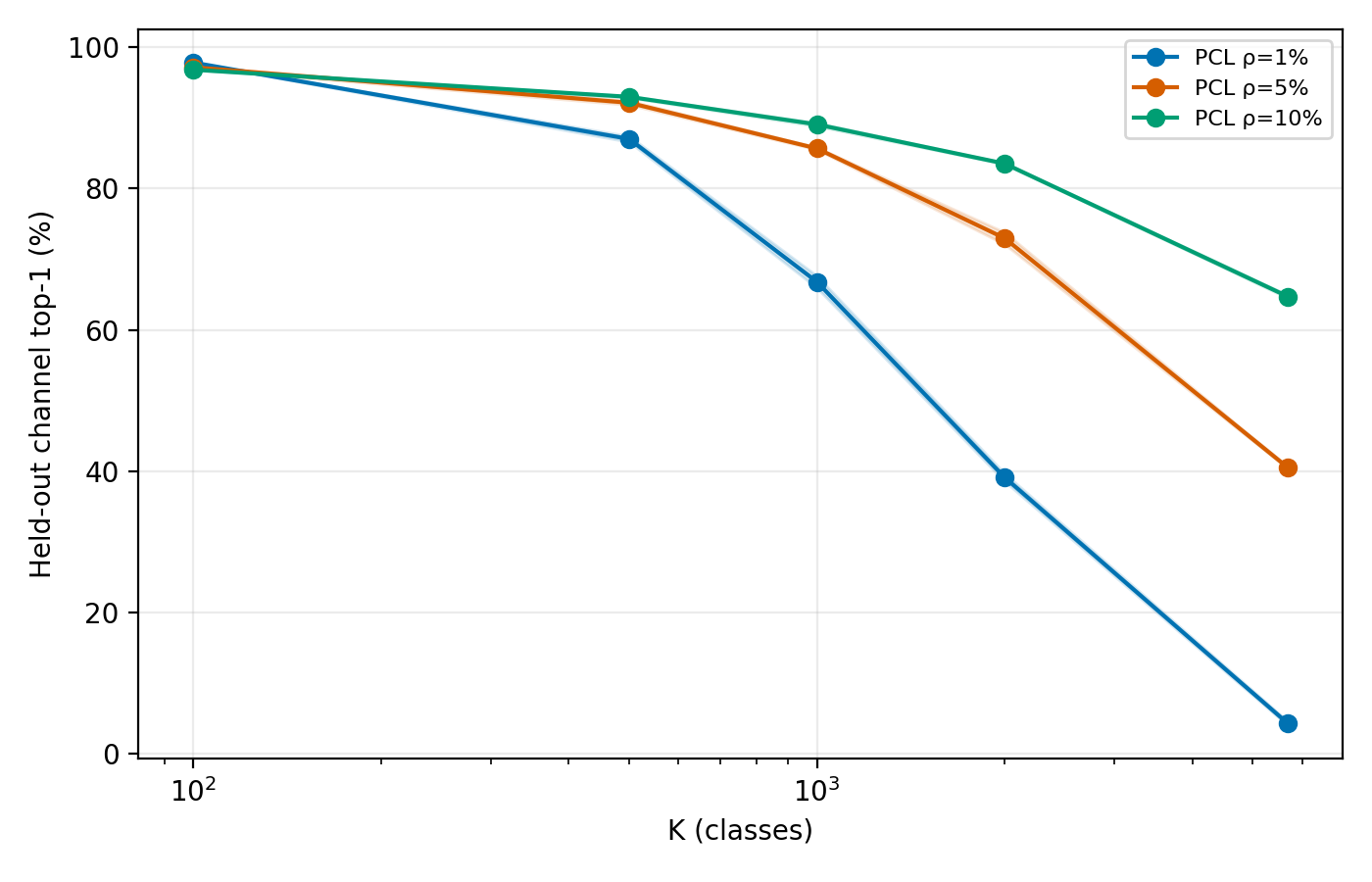}
        \textbf{(b)} Correction-posterior accuracy
    \end{minipage}

    \caption{
        \textbf{Effect of label-space cardinality on paired correction.}
        PCL is evaluated on nested AlleNoise subsets with
        \(K\in\{100,500,1000,2000,5692\}\) while keeping the architecture and
        training procedure fixed.
        \textbf{(a)} Gain in clean-test accuracy over Noisy CE.
        At low audit rates, the benefit of PCL deteriorates as the label space
        grows, whereas larger audit budgets substantially mitigate the effect.
        \textbf{(b)} Held-out top-\(1\) accuracy of the estimated correction
        posterior \(\widehat g(y\mid x,\tilde y)\).
        The degradation in downstream performance closely tracks the difficulty
        of correction-posterior estimation.
        Shaded regions denote one standard deviation over three seeds.
    }
    \label{fig:allenoise-cardinality}
\end{figure}

\paragraph{Cardinality-dependent degradation.}
Figure~\ref{fig:allenoise-cardinality} reports two quantities that directly
characterize the failure mode: the downstream gain of PCL over Noisy CE and
the held-out top-\(1\) accuracy of the estimated correction posterior.

At low audit rates, PCL performs competitively when \(K\) is small but
deteriorates as the number of classes grows.
Larger audit budgets substantially mitigate this degradation:
at \(\rho=10\%\), PCL remains above Noisy CE throughout the cardinality sweep.
The correction-posterior diagnostic exhibits the same pattern.
At \(\rho=1\%\), held-out top-\(1\) accuracy of
\[
\widehat g(y\mid x,\tilde y)
\]
falls sharply as \(K\) increases, reaching only about \(4\%\) on the full
\(5{,}692\)-class problem.
Increasing the audit fraction to \(10\%\) raises this accuracy to roughly
\(65\%\), alongside a corresponding recovery in downstream PCL performance.

These results support a finite-sample explanation for the low-audit AlleNoise
regime.
Positive audit coverage may ensure identification, but it does not guarantee
accurate estimation of a high-cardinality correction posterior from a small
number of correction pairs.
As the label space grows, paired supervision becomes increasingly sparse
relative to the estimation problem, and downstream performance deteriorates
when the correction-posterior estimator becomes inaccurate.
We do not interpret this experiment as establishing a \(K^2\)
sample-complexity law, since the correction structure need not be dense and
our embedding-conditioned model shares information across labels.

\begin{figure}[t]
\centering

\begin{minipage}[t]{0.32\textwidth}
    \centering
    \includegraphics[width=\linewidth]
        {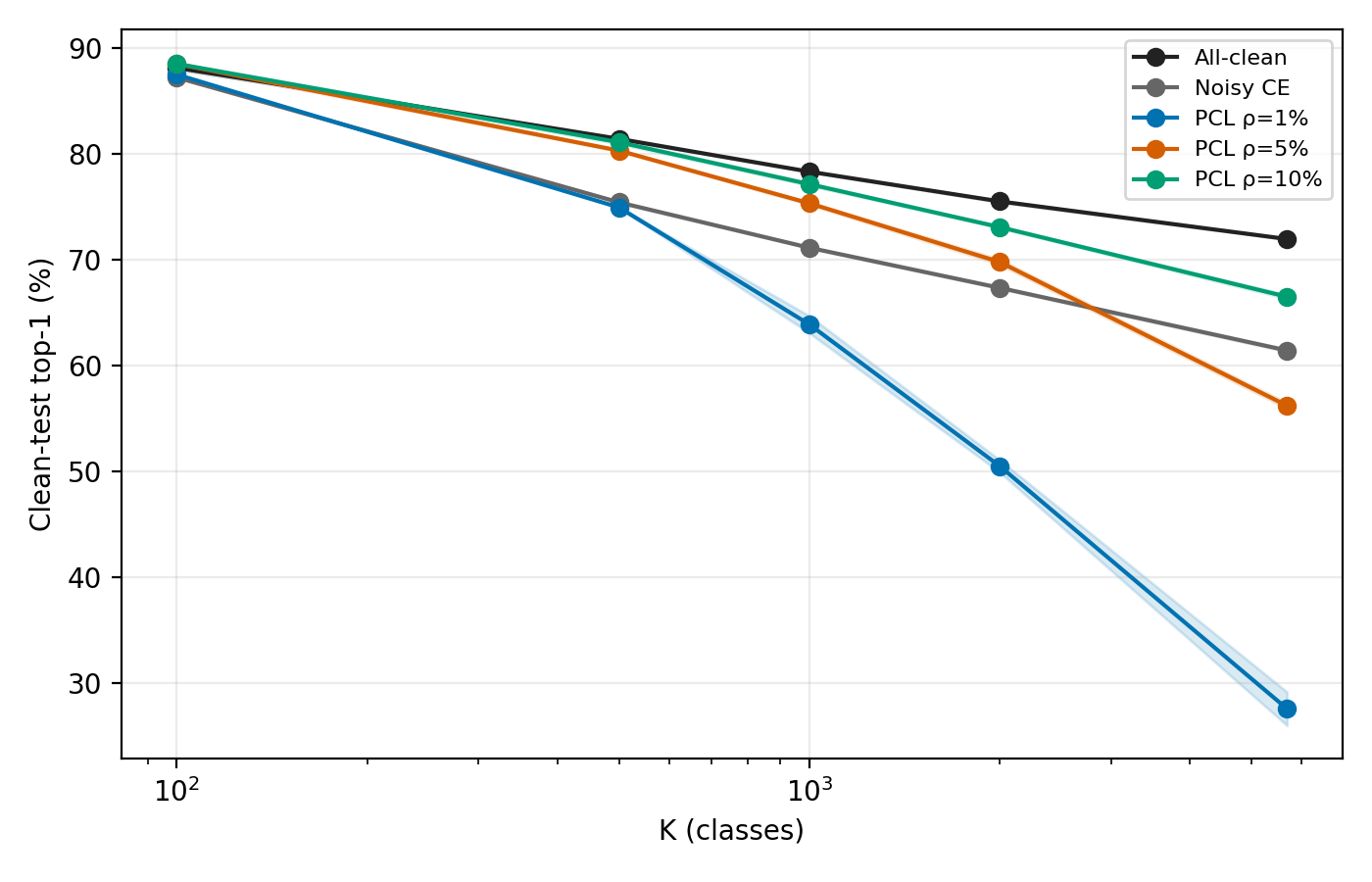}
    \textbf{(a)} Absolute accuracy
\end{minipage}
\hfill
\begin{minipage}[t]{0.32\textwidth}
    \centering
    \includegraphics[width=\linewidth]
        {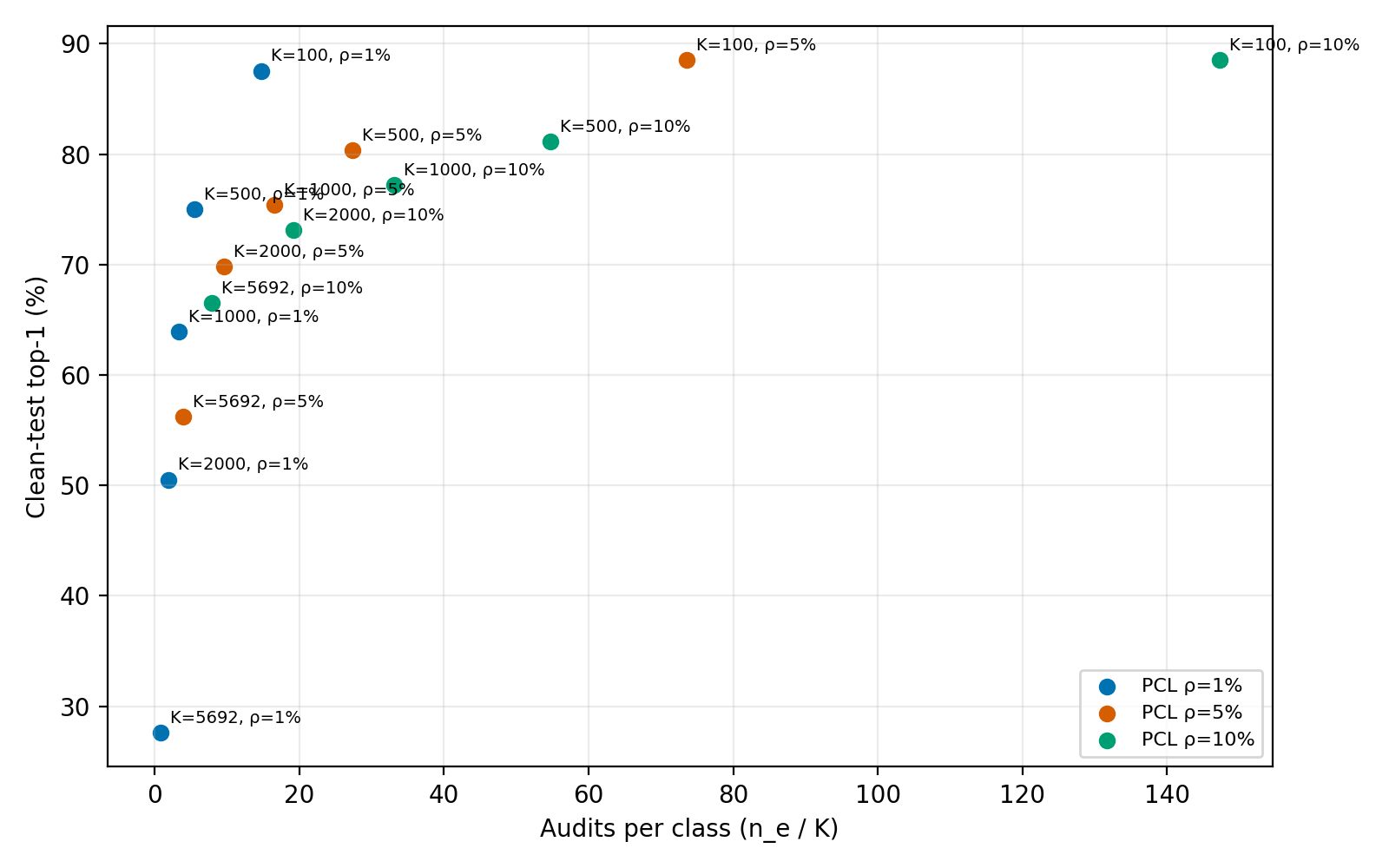}
    \textbf{(b)} Audit density
\end{minipage}
\hfill
\begin{minipage}[t]{0.32\textwidth}
    \centering
    \includegraphics[width=\linewidth]
        {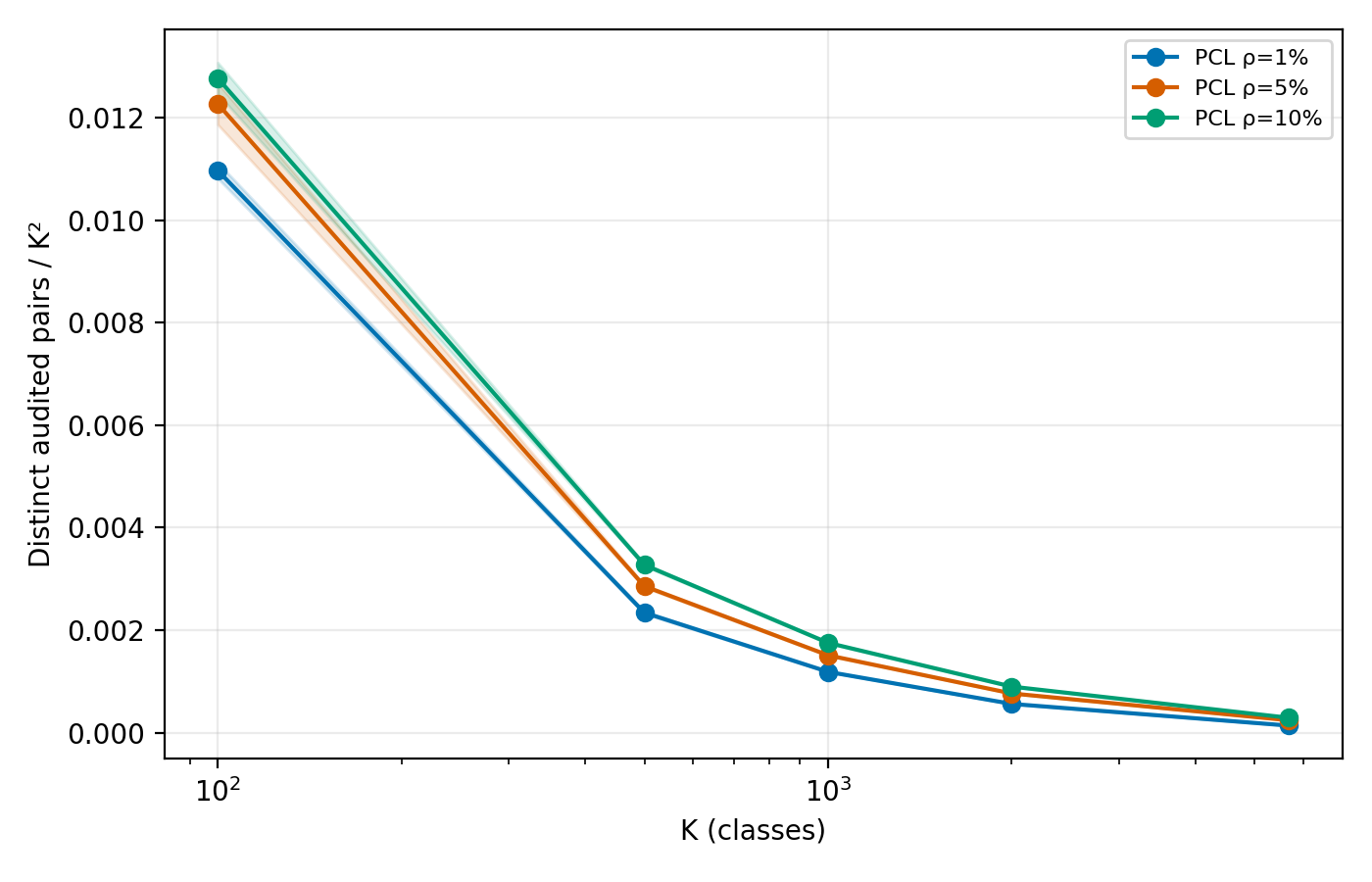}
    \textbf{(c)} Correction-pair coverage
\end{minipage}

\caption{
    \textbf{Additional diagnostics for the AlleNoise cardinality stress test.}
    \textbf{(a)} Absolute clean-test accuracy of PCL, Noisy CE, and the
    All-clean skyline as the label space grows.
    The underlying classification problem becomes harder with increasing
    \(K\), while PCL exhibits additional audit-dependent degradation at low
    audit rates.
    \textbf{(b)} PCL accuracy versus the mean number of audited examples
    per class, \(n_{\mathrm e}/K\).
    Effective paired supervision becomes increasingly sparse in the
    high-cardinality, low-audit regime.
    \textbf{(c)} Fraction of possible \((\tilde y,y)\) class pairs observed
    at least once in the audited subset.
    Pair coverage decreases rapidly with \(K\); this quantity is used only
    as a descriptive sparsity diagnostic and does not imply a \(K^2\)
    sample-complexity requirement.
    Shaded regions denote one standard deviation over three seeds where
    applicable.
}
\label{fig:allenoise-diagnostics}
\end{figure}

\paragraph{Additional diagnostics.}
Figure~\ref{fig:allenoise-diagnostics} provides three complementary views of
the same finite-sample effect.

First, absolute accuracy helps distinguish correction-posterior estimation
difficulty from the increasing difficulty of the underlying classification
problem.
As shown in Figure~\ref{fig:allenoise-diagnostics}(a), both Noisy CE and the
All-clean skyline decline as \(K\) grows.
PCL exhibits an additional audit-dependent degradation:
at \(\rho=1\%\), its performance increasingly falls below Noisy CE as the
label space grows, whereas at \(\rho=10\%\) it remains above Noisy CE
throughout the sweep.
At the largest audit rate, PCL also more closely tracks the All-clean
trajectory.

Second, a fixed audit fraction need not correspond to a comparable
correction-estimation problem across different values of \(K\).
Figure~\ref{fig:allenoise-diagnostics}(b) relates downstream performance to
the effective audit density
\(
\frac{n_{\mathrm e}}{K},
\)
the mean number of audited examples per class.
For the full \(K=5{,}692\) label space, \(\rho=1\%\) yields fewer than one
audited example per class on average.
At \(\rho=5\%\) and \(10\%\), this increases to roughly four and eight audited
examples per class, respectively.
The same audit fractions provide substantially denser paired supervision on
smaller label spaces.

We emphasize that \(\frac{n_{\mathrm e}}{K}\) is only a coarse diagnostic.
AlleNoise is class-imbalanced, and correction-posterior estimation depends on
the joint distribution of \((X,\tilde Y,Y)\) rather than on the average number
of audited examples per class alone.
Nevertheless, the statistic illustrates how rapidly effective paired
supervision becomes sparse in the extreme-cardinality regime.

Third, we measure the fraction of all possible class pairs
\((\tilde y,y)\) that are observed at least once in the audited subset:
\[
C_{\mathrm{pair}}
=
\frac{
    \left|
    \left\{
    (\tilde y_i,y_i): O_i=1
    \right\}
    \right|
}{K^2}.
\]
Figure~\ref{fig:allenoise-diagnostics}(c) shows that this quantity decreases
rapidly as the label space grows, even when the audit fraction is increased.
The decline in \(C_{\mathrm{pair}}\) is consistent with increasingly sparse
direct supervision of the correction structure.

We do \emph{not} interpret \(C_{\mathrm{pair}}\) as implying that PCL
requires observing a constant fraction of all \(K^2\) class pairs, nor as
evidence for a \(K^2\) sample-complexity law.
The true correction support may be highly sparse, and the
embedding-conditioned correction model shares statistical strength across
labels rather than estimating an independent parameter for every class pair.
Accordingly, \(C_{\mathrm{pair}}\) is used only as a descriptive sparsity
diagnostic.

Taken together, the cardinality sweep and accompanying diagnostics indicate
that the low-audit failure on full AlleNoise is a finite-sample limitation of
correction-posterior estimation in an extreme-cardinality label space.
As \(K\) grows, the available paired supervision becomes increasingly sparse,
the held-out accuracy of \(\widehat g(y\mid x,\tilde y)\) deteriorates, and
the downstream advantage of PCL over Noisy CE disappears.
Increasing the audit budget reverses these trends without changing the PCL
architecture or optimization procedure.

\paragraph{Sensitivity to the Top-k Approximation.} To examine whether the top-16 approximation contributes to the observed performance degradation on AlleNoise, we vary the number of retained correction-posterior entries over \(k \in \{4, 8, 16, 64\}\), while keeping the remaining experimental settings fixed.

\begin{table}[h!]
\centering
\small
\setlength{\tabcolsep}{3.5pt} 
\begin{tabular}{lcccccc}
\toprule
& \multicolumn{3}{c}{Acc} & \multicolumn{3}{c}{Mass kept} \\
\cmidrule(lr){2-4} \cmidrule(lr){5-7}
top-$k$ & 1\% & 5\% & 10\% & 1\% & 5\% & 10\% \\
\midrule
4 & 29.52 $\pm$ 1.51 & 54.86 $\pm$ 0.10 & 66.13 $\pm$ 0.20 & 0.0087 $\pm$ 0.0002 & 0.1742 $\pm$ 0.0015 & 0.6087 $\pm$ 0.0012 \\
8 & 28.87 $\pm$ 1.57 & 55.75 $\pm$ 0.16 & 66.44 $\pm$ 0.10 & 0.0139 $\pm$ 0.0002 & 0.1963 $\pm$ 0.0015 & 0.6438 $\pm$ 0.0011 \\
16 & 27.59 $\pm$ 1.59 & 56.24 $\pm$ 0.26 & 66.54 $\pm$ 0.18 & 0.0229 $\pm$ 0.0002 & 0.2224 $\pm$ 0.0015 & 0.6772 $\pm$ 0.0011 \\
64 & 24.96 $\pm$ 1.48 & 56.39 $\pm$ 0.33 & 66.71 $\pm$ 0.25 & 0.0662 $\pm$ 0.0001 & 0.2974 $\pm$ 0.0021 & 0.7454 $\pm$ 0.0010 \\
\bottomrule
\end{tabular}
\caption{Full AlleNoise ($K = 5{,}692$): PCL with the corrected target $\hat g(x,\tilde y)$ truncated to its top-$k$ entries. Clean test accuracy (\%) and retained posterior mass (mean over pool rows of the $\hat g$ mass inside the top-$k$ support, before renormalisation), mean $\pm$ std over 3 seeds.}
\label{tab:smvk_allenoise_topk}
\end{table}

Table~\ref{tab:smvk_allenoise_topk} shows that at audit fractions of 5\% and 10\%, increasing k from 16 to 64 improves downstream accuracy by only 0.15 and 0.17 percentage points, respectively, suggesting that top-16 provides a reasonable computational trade-off in these regimes despite discarding some estimated posterior mass. At 1\%, however, increasing k decreases accuracy, suggesting that retaining more entries from a poorly estimated correction posterior does not necessarily improve downstream learning. Together with the cardinality-dependent estimation difficulties observed above, these results indicate that the low-audit degradation cannot be attributed solely to the top-16 approximation.

\section{Additional Details for Real-World Human-in-the-Loop Curation}
\label{app:real-world-curation-details}

This appendix provides additional details for the real-world curation
experiment in Section~\ref{sec:real-world-curation}, including the
historical prediction protocol, deployment model selection, complete user
actions, editing behavior, participant-level results, and order-stratified
analyses.

\subsection{System and Pipeline Implementation}
\label{app:system}

The curation system consists of an offline pre-processing pipeline, which
converts a source corpus into a pool of MCQ candidates with supporting
evidence, and a web-based review interface.
The pre-processing pipeline and the historical review records
(Appendix~\ref{app:historical-curation}) are shared with a concurrent
study on MCQ dataset construction that is currently under review; we
therefore summarize only the components needed to interpret the present
experiment.

\paragraph{Source corpus and pre-processing.}
All candidates are generated from the Japanese Wikipedia article on the
Sengoku period~\citep{wikipedia_sengoku}, split into chunks at sentence
boundaries.
The pipeline combines standard components of automatic question
generation~\citep{kurdi2020systematic}:
(i) \emph{answer-candidate extraction}, in which an LLM extracts
history-relevant entities (e.g., persons, places, years and eras, events)
and only candidates that appear verbatim in the source text are retained,
following the approach used in answer-aware question generation~\citep{du2017learning};
(ii) \emph{over-generation and filtering}~\citep{heilman2010good}, in which
several questions are drafted for each entity and its source sentences,
and LLM judges~\citep{zheng2023judging} discard questions that are
inconsistent with the source or duplicate existing ones;
(iii) \emph{distractor construction}, which selects same-category entities
from the extracted candidate pool~\citep{liang2018distractor},
complements them with LLM-generated distractors, and validates the
resulting option set through an LLM critique
step~\citep{madaan2023selfrefine,yao2025mcqgsrefine};
(iv) \emph{evidence attachment}, which retrieves supporting sentences from
the corpus~\citep{lewis2020retrieval} and generates a short explanation that 
grounds the answer in them.
All LLM calls use a model from the Sarashina series, which is trained for
the Japanese language~\citep{sbintuitions_sarashina}.
Each resulting candidate $Z$ consists of a question, one correct answer,
and four distractors, accompanied by its reference sentences and
explanation.
The pipeline produces a pool of 559 Sengoku MCQ candidates
(Appendix~\ref{app:historical-curation}).

\begin{figure}[t]
    \centering
    \includegraphics[width=\textwidth]{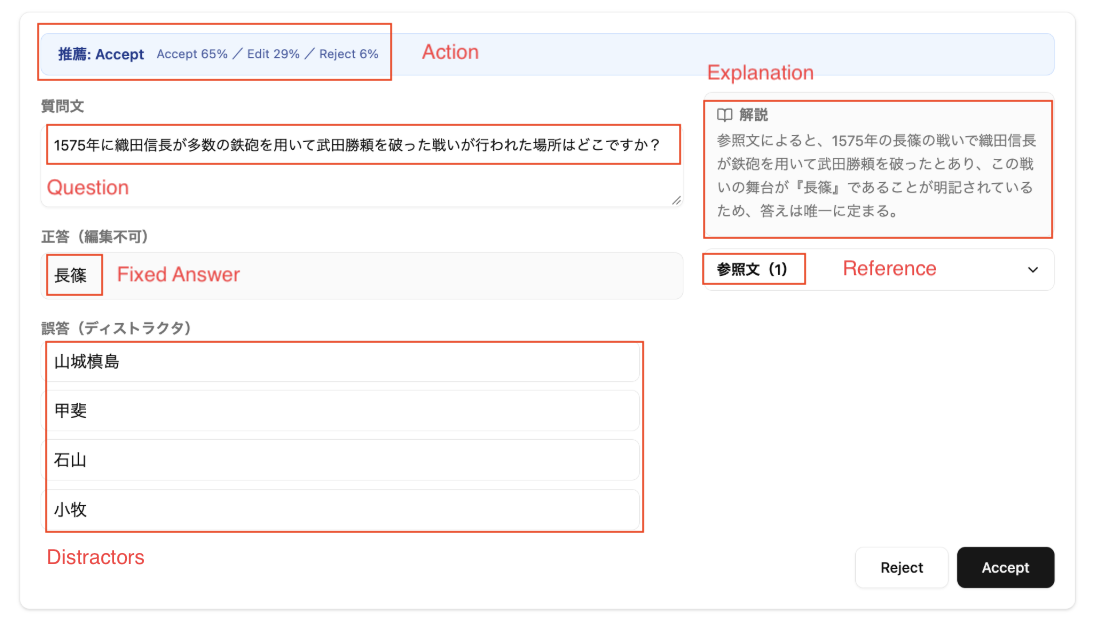}
    \caption{
    Review interface used in the prospective study (model-guided condition;
    the interface is in Japanese).
    The top banner shows the recommended action together with the
    three-class model probabilities.
    Below are the editable question, the fixed correct answer, the four
    editable distractors, and, on the right, the explanation and the
    collapsible reference sentences.
    The baseline condition uses the same interface without the banner.
    }
    \label{fig:system-ui}
\end{figure}

\paragraph{Review interface.}
We implemented a new review interface for the prospective study
(Figure~\ref{fig:system-ui}).
Each candidate displays its question, correct answer, and four
distractors.
The question and distractors are editable, whereas the correct answer is
fixed.
The explanation and reference sentences are shown alongside the item for
fact-checking.
Annotators finalize each item with \textsc{Reject} or \textsc{Accept};
an acceptance after any modification is recorded as edit-and-accept.
In the model-guided condition, a banner additionally shows the recommended
action and the precomputed
\textsc{Accept}/\textsc{Edit}/\textsc{Reject} probabilities; the baseline
condition hides the banner and is otherwise identical.
Candidates are presented in batches of five.
The interface logs the original and final state of every presented item
together with its final decision, which form the analysis records in
Appendices~\ref{app:user-study-protocol}--\ref{app:participant-results}.

\paragraph{Annotation guidelines.}
Both the historical records and the prospective study follow the same
annotation guidelines.
Each MCQ must have exactly one correct answer and four distractors that are
definitively incorrect; in particular, other historically valid answers
must not appear among the distractors.
Annotators briefly verify each item against the displayed evidence, the
source article, or a web search.
The remaining rules enforce option consistency, e.g., the same calendar
system for years, the same suffix type (such as castle or temple names),
the same personal-name format, the same category as the question asks
for, and a uniform level of abstraction across options.
Annotators edit an item when it can be repaired and reject it when the
question is ambiguous or cannot be fixed within a reasonable time.

\subsection{Historical Curation Data and Evaluation Protocol}
\label{app:historical-curation}

\paragraph{Data construction.}
The historical records were produced by ten experienced professional annotators in an earlier annotation session.
The historical annotation files contain 735 question presentations.
We exclude 51 pending presentations with no final curation decision, leaving
684 completed judgments over 156 question, answer families and 167 exact
MCQ versions. 
The three-way target distribution is
109 \textsc{Accept},
485 \textsc{Edit}, and
90 \textsc{Reject} judgments.

For auditing purposes, the original edit records can also be decomposed into
109 direct accepts, 346 distractor-only edits, 139 stem edits, and 90
rejections.
A stem edit includes both stem-only changes and changes affecting both the
stem and distractors.

A question \emph{family} is defined by the normalized original question and
answer.
A \emph{version} additionally includes the original distractor set.
Unicode NFKC normalization is applied, leading and trailing whitespace are
removed, and internal whitespace is collapsed.

Each model receives only
\[
    (\text{original question},\text{ answer},\text{ original distractors}).
\]
The final edited question, edit subtype, participant identifier, item
identifier, event history, reference material, and final human decision are
excluded from the model input.

\paragraph{Family-disjoint evaluation.}
We use five-fold stratified group cross-validation with question family as
the grouping variable and split seed 42.
All judgments belonging to the same question family therefore remain in
the same outer fold.
Within each outer training fold, hyperparameters are selected using a
family-disjoint inner validation split.
Every judgment receives an out-of-fold prediction from a model that has
never observed its family during training.

During training, each record receives inverse-family-size weight to prevent
families with many repeated judgments from dominating the objective.
Neural encoders are trained with seeds 13, 21, and 42.

\paragraph{Models and selection rationale.}
We compare models spanning lexical, discriminative pretrained, and generative
in-context regimes.
The historical curation records are non-public, so all model training and
evaluation is performed locally rather than by sending candidate content or
human curation labels to third-party inference APIs.
The original annotation system used a Sarashina-based model~\citep{sbintuitions_sarashina}, whereas for the
reproducible generative baseline reported here we use the open-weight 9B-parameter \texttt{Qwen/Qwen3.5-9B}~\citep{qwen2026qwen35}, which can be
evaluated locally under the same data-governance constraint.

Specifically, we compare a family-weighted class-prior predictor,
character 2-5-gram TF-IDF with multinomial logistic regression,
Japanese BERT
(\texttt{tohoku-nlp/bert-base-japanese-v3})
\citep{devlin2019bert,tohoku2023bertjapanese},
Japanese DeBERTa V2
(\texttt{izumi-lab/deberta-v2-base-japanese})
\citep{he2021deberta,Suzuki-etal-2023-ipm},
and Qwen3.5-9B.
Qwen is evaluated both zero-shot and with deterministic demonstrations drawn
from the corresponding outer training fold.
We do not fine-tune the LLM: with only 684 historical judgments, our goal is
to test whether historical curation records themselves provide transferable
predictive signal without introducing an additional supervised adaptation
stage whose cost and variance would be difficult to separate from the value
of the history itself.
No LLM parameters are updated in either Qwen condition.
We additionally report a fixed equal-weight BERT+TF-IDF ensemble.

This action-prediction experiment is intentionally narrower than direct
estimation of the full structured correction posterior.
Fine-tuning an open-weight generative model to predict the reviewed structured
outcome, and thereby approximate a structured
\(g(Y\mid X,\tilde Y)\), is a natural extension beyond the present
action-prediction formulation.

\begin{table*}[t]
    \centering
    \small
    \setlength{\tabcolsep}{4pt}
    \caption{
        Five-fold family-disjoint out-of-fold results on the historical
        annotation data.
        Macro-F1 and Reject AP are computed over all 684 judgment-level
        predictions.
        P@10\% and Cov.@10\% are computed over 167 MCQ versions ranked by
        the version-level mean $p(\textsc{Reject})$, using a 10\% review
        budget.
        Results for BERT, DeBERTa V2, and BERT+TF-IDF are means
        $\pm$ sample standard deviations over three encoder seeds
        $\{13,21,42\}$; single-run methods are reported without dispersion.
        Bold values indicate the best result among evaluated models.
        The empirical content-only oracle uses all observed labels and is
        included only as a descriptive reference; it is neither an OOF
        result nor a trainable-model result.
    }
    \label{tab:historical-models}
    \resizebox{\linewidth}{!}{%
    \begin{tabular}{@{}lcccccccc@{}}
        \toprule
        & \multicolumn{8}{c}{Model} \\
        \cmidrule(l){2-9}
        Metric 
        & Constant 
        & TF-IDF 
        & Japanese BERT 
        & Japanese DeBERTa V2 
        & Qwen-ZeroShot 
        & Qwen-History 
        & BERT+TF-IDF 
        & Empirical Oracle \\
        \midrule
        Macro-F1 
        & 0.2766 
        & 0.3589 
        & $0.3974{\pm}0.0129$ 
        & $0.3013{\pm}0.0221$ 
        & 0.2086 
        & 0.3193 
        & $\mathbf{0.4003{\pm}0.0127}$ 
        & 0.6734 \\
        
        Reject AP 
        & 0.1257 
        & 0.2170 
        & $0.2133{\pm}0.0016$ 
        & $0.1819{\pm}0.0236$ 
        & 0.1894 
        & 0.1721 
        & $\mathbf{0.2231{\pm}0.0009}$ 
        & -- \\
        
        P@10\% 
        & -- 
        & 0.3794 
        & $\mathbf{0.3904{\pm}0.0317}$ 
        & $0.2728{\pm}0.0166$ 
        & 0.2326 
        & 0.2245 
        & $0.3704{\pm}0.0129$ 
        & -- \\
        
        Cov.@10\% 
        & -- 
        & 0.2662 
        & $\mathbf{0.2739{\pm}0.0222}$ 
        & $0.1914{\pm}0.0116$ 
        & 0.1632 
        & 0.1575 
        & $0.2599{\pm}0.0090$ 
        & -- \\
        \bottomrule
    \end{tabular}%
    }
\end{table*}

\paragraph{Version-level screening metrics.}
For each version $v$, predictions from repeated historical judgments are
averaged to obtain a single rejection score.
Let
\[
    r_v =
    \frac{
        \#\{\textsc{Reject judgments on }v\}
    }{
        \#\{\text{all judgments on }v\}
    }
\]
denote the empirical reject mass of version $v$.
At a review budget selecting the top $k$ versions, we compute
\begin{align}
    \mathrm{Precision@}k
    &=
    \frac{1}{k}
    \sum_{v\in\mathrm{Top}_k}r_v,
    \\
    \mathrm{Coverage@}k
    &=
    \frac{
        \sum_{v\in\mathrm{Top}_k}r_v
    }{
        \sum_v r_v
    },
    \\
    \mathrm{Enrichment@}k
    &=
    \frac{
        \mathrm{Precision@}k
    }{
        V^{-1}\sum_v r_v
    }.
\end{align}
Here $V=167$.
At a 10\% budget, $k=\lceil0.1V\rceil=17$. 

Table \ref{tab:historical-models} showcases these metric values on historical family-disjoint out-of-fold prediction.

To quantify the limitation caused by conflicting human decisions for identical
inputs, we partition the 684 historical judgments into 179 groups according to
the exact model input string, preserving distractor order. A deterministic
content-only predictor must assign the same class to every judgment in the same
group. We then select one label from
$\{\textsc{Accept},\textsc{Edit},\textsc{Reject}\}$ for each group so as to
maximize Macro-F1 over all 684 judgments. We solve this joint discrete
optimization exactly using mixed-integer linear programming, obtaining a
maximum Macro-F1 of $0.6734$. Because the optimization uses all observed labels,
this value is an empirical oracle on the current dataset, rather than
out-of-fold performance, the result of a trainable model, or a population-level
upper bound.

Uncertainty is estimated using 500 paired family-cluster bootstrap samples.
Each bootstrap draw resamples complete question families together with all
their judgments and versions.
The intervals condition on the already fitted models.

\paragraph{Deployment model selection.}
Although the fixed BERT+TF-IDF ensemble achieves slightly higher
macro-F1 and Reject AP in Table~\ref{tab:historical-models},
Japanese BERT achieves the best P@10\% and Cov.@10\%.
Because the deployment workflow uses the model primarily to prioritize
candidates under a limited human-review budget, we therefore use
Japanese BERT as the base deployment model.

The deployed model is trained from the same 684 historical judgments. The original Sengoku MCQ pool contains 559 questions. Of the 156 families in the historical training data, 150 matched families in the 559-question Sengoku pool. We excluded the corresponding 150 pool questions, leaving 409 family-disjoint questions for deployment inference.
The remaining six training families did not occur in the pool but were identified as Sengoku through their session metadata.

We compare a three-class head with a four-class head that separately predicts
direct acceptance, distractor editing, stem editing, and rejection.
For task-level comparison, the two edit probabilities of the four-class
model are collapsed as
\[
    p(\textsc{Edit})
    =
    p(\textsc{DistractorEdit})
    +
    p(\textsc{StemEdit}).
\]
Both variants use the same Japanese BERT checkpoint, nested
family-disjoint folds, hyperparameter grid, and random seeds.
The three-class model reaches
$0.3914\pm0.0059$ pooled three-way OOF macro-F1, compared with
$0.3768\pm0.0157$ for the collapsed four-class model, and is therefore used
for deployment.

The selected configuration uses learning rate $2\times10^{-5}$,
eight epochs, family weighting without additional class-frequency weighting,
weight decay $0.01$, maximum sequence length 256, batch size 16, and 10\%
linear warmup.
The final model is refit on all 684 historical judgments with seed 42 and
exports uncalibrated
\textsc{Accept}/\textsc{Edit}/\textsc{Reject} softmax scores for the
409 unseen candidates.
The scores are used as ranking and recommendation signals rather than as
automated final decisions.

\subsection{Prospective Study Protocol}
\label{app:user-study-protocol}

\paragraph{Participants.}
Eight professional annotators participate in the deployed-system
evaluation.
All eight are employed in dataset annotation work, with a median of 17.5
months of annotation experience (range 6--21), and all had also
contributed to the historical records
(Appendix~\ref{app:historical-curation}).
Six participants reported their age (mean 42.7, SD 12.2, range 27--60)
and gender (five male, one female).
Seven of the eight reported no professional experience in machine-learning
or LLM development.
The study followed a process approved by our institution's ethics review
board.

\paragraph{Design and procedure.}
All sessions take place on a single day.
Before the main task, participants review the annotation guidelines
(Appendix~\ref{app:system}).
Each participant then completes two annotation blocks of approximately
30 minutes each in a counterbalanced
crossover design:
P01$\sim$P04 experience the model-guided condition followed by the baseline,
whereas P05$\sim$P08 experience the baseline followed by the model-guided
condition.
Both blocks draw from the 409 unseen candidates
(Appendix~\ref{app:historical-curation}).
Each block ends at the time limit, and items presented but not decided by
then are recorded as pending.

The model-guided condition presents five-question chunks that alternate
between candidates predicted as \textsc{Accept} and as \textsc{Edit} by
the deployed three-class model, and displays the corresponding
\textsc{Accept} or \textsc{Edit} recommendation.
The baseline samples questions uniformly from the candidate pool and
displays no recommendation.
In both conditions, annotators retain complete control over the final action
and may:
\begin{itemize}
    \item accept the question without modification;
    \item edit and accept the question;
    \item reject the question; or
    \item leave the question pending.
\end{itemize}

The study contains 510 candidate presentations:
235 under the model-guided condition and 275 under the baseline.
Among the 235 model-guided presentations, 85 carry an
\textsc{Accept} recommendation and 110 carry an \textsc{Edit}
recommendation.
For the first five-question chunk of each participant (40 presentations in
total), the recommendation-type label was not retained in the analysis
record.
These 40 observations are included in overall model-guided versus baseline
comparisons, but excluded from recommendation-specific analyses.

\paragraph{Final-quality verification.}
The correctness of each final answer was independently assessed by an evaluator who did not participate in the user study. The evaluator checked each answer against the original source material and was blinded to whether the question originated from the model-guided or baseline condition.
One item is indeterminate and is excluded where answer correctness is
required.

We define:
\begin{align}
    \text{Accepted-set accuracy}
    &=
    \frac{
        \#\{\text{correct accepted final items}\}
    }{
        \#\{\text{all accepted final items}\}
    }, \notag
    \\
    \text{Missed-error rate}
    &=
    \frac{
        \#\{\text{incorrect unedited acceptances}\}
    }{
        \#\{\text{unedited acceptances}\}
    }, \notag
    \\
    \text{Failed-edit rate}
    &=
    \frac{
        \#\{\text{incorrect edited acceptances}\}
    }{
        \#\{\text{edited acceptances}\}
    }. \notag
\end{align}

The quality verification targets final-answer correctness.
Other dimensions of MCQ quality, such as distractor plausibility or wording
clarity, are not included in this particular audit.

\subsection{Editing depth}
\label{app:editing-depth}

For edited questions, we characterize intervention depth by the number of
distractors replaced.
A value of zero denotes a stem-only edit.

\begin{table}[t]
    \centering
    \small
    \caption{
    Number of distractors replaced among questions receiving an edit.
    }
    \label{tab:editing-depth}
    \begin{tabular}{lrrrrrrr}
        \toprule
        Condition
        & $n$
        & 0
        & 1
        & 2
        & 3
        & 4
        & Mean \\
        \midrule
        \textsc{Accept} recommendation
        & 33 & 1 & 9 & 8 & 12 & 3 & 2.21 \\
        \textsc{Edit} recommendation
        & 63 & 7 & 12 & 19 & 8 & 17 & 2.25 \\
        No recommendation
        & 132 & 2 & 70 & 29 & 14 & 17 & 1.80 \\
        \bottomrule
    \end{tabular}
\end{table}

Table~\ref{tab:editing-depth} shows that edits made under model
recommendations tend to involve more distractor replacements than those in
the no-recommendation condition.
Single-distractor replacements account for 70/132 (\(53.0\%\)) baseline
edits, compared with 9/33 (\(27.3\%\)) under an
\textsc{Accept} recommendation and 12/63 (\(19.0\%\)) under an
\textsc{Edit} recommendation.
Conversely, replacing at least three distractors occurs in
\(45.5\%\), \(39.7\%\), and \(23.5\%\) of edited items under
\textsc{Accept}, \textsc{Edit}, and no recommendation, respectively.
\subsection{Participant-Level and Order-Stratified Results}
\label{app:participant-results}

Table~\ref{tab:participant-results} reports participant-level accepted-set
accuracy and processing rate.
All eight participants achieve 100\% accepted-set answer accuracy under the
model-guided workflow, whereas baseline accepted-set accuracy varies across
participants.

\begin{table}[t]
    \centering
    \small
    \setlength{\tabcolsep}{3.8pt}
    \caption{
    Participant-level results.
    ``A$\rightarrow$B'' denotes model guidance followed by baseline;
    ``B$\rightarrow$A'' denotes the reverse order.
    }
    \label{tab:participant-results}
    \begin{tabular}{lrrrrrr}
        \toprule
        &
        \multicolumn{2}{c}{Presented}
        &
        \multicolumn{2}{c}{Accepted-set acc.}
        &
        \multicolumn{2}{c}{Items/min} \\
        \cmidrule(lr){2-3}
        \cmidrule(lr){4-5}
        \cmidrule(lr){6-7}
        Participant & A & B & A & B & A & B \\
        \midrule
        P01 (A$\rightarrow$B)
            & 35 & 50 & 100 & 88.9 & 1.06 & 1.75 \\
        P02 (A$\rightarrow$B)
            & 30 & 40 & 100 & 97.0 & 0.64 & 0.77 \\
        P03 (A$\rightarrow$B)
            & 20 & 35 & 100 & 100 & 0.60 & 1.30 \\
        P04 (A$\rightarrow$B)
            & 50 & 65 & 100 & 94.9 & 1.01 & 2.21 \\
        P05 (B$\rightarrow$A)
            & 30 & 30 & 100 & 100 & 0.93 & 0.61 \\
        P06 (B$\rightarrow$A)
            & 25 & 25 & 100 & 95.8 & 0.71 & 0.76 \\
        P07 (B$\rightarrow$A)
            & 20 & 15 & 100 & 100 & 0.61 & 0.51 \\
        P08 (B$\rightarrow$A)
            & 25 & 15 & 100 & 93.3 & 0.76 & 0.46 \\
        \bottomrule
    \end{tabular}
\end{table}

Direct acceptance is higher under the model-guided workflow for seven of
eight participants.
The participant-level mean is $32.9\%$ under model guidance and $24.9\%$
under baseline presentation (paired Wilcoxon $p=0.063$).

Mean processing rate is $0.79$ items/minute under model guidance and
$1.05$ under the baseline.
This participant-level difference is not significant
(paired Wilcoxon $p=0.38$).
The baseline rate is also substantially more variable across participants
(SD $0.66$ vs.\ $0.18$).

\paragraph{Model guidance reallocates human effort.}
The interaction logs reveal how the learned signal changes annotation
behavior.
When the system recommends \textsc{Accept}, annotators accept a candidate
without modification in $56.5\%$ of cases, compared with $29.8\%$ under
the no-recommendation baseline.
When the system recommends \textsc{Edit}, direct acceptance falls to
$13.6\%$; instead, $54.5\%$ of candidates are edited and accepted, while
the remaining cases are primarily rejected or deferred.

Importantly, this behavioral shift is not explained by simply inducing more
editing.
The overall edit rate is nearly unchanged between the model-guided and
baseline workflows ($49.8\%$ vs.\ $48.0\%$).
Rather, the model changes \emph{where} human effort is spent.
Among edited questions, replacing only one distractor accounts for
$53.0\%$ of baseline edits, compared with $27.3\%$ under
\textsc{Accept} recommendations and $19.0\%$ under
\textsc{Edit} recommendations.
Conversely, edits affecting at least three distractors are substantially
more frequent under model guidance.

\paragraph{Order-stratified baseline behavior.}
Because the study is counterbalanced, we can also inspect baseline behavior
according to whether the baseline is experienced before or after the
model-guided workflow.

\begin{table}[t]
    \centering
    \small
    \caption{
    Descriptive baseline behavior stratified by block order.
    Each group contains four participants.
    }
    \label{tab:order-effects}
    \begin{tabular}{lrr}
        \toprule
        Metric
        & Baseline first
        & Baseline after guidance \\
        \midrule
        Editing rate
        & 67.1\%
        & 39.5\% \\
        Rejection rate
        & 4.7\%
        & 22.6\% \\
        Missed errors
        & 1/16 (6.2\%)
        & 8/66 (12.1\%) \\
        Accepted-set accuracy
        & 95.9\%
        & 92.7\% \\
        Throughput (items/min)
        & 0.58
        & 1.51 \\
        \bottomrule
    \end{tabular}
\end{table}

The baseline becomes substantially faster when it follows the model-guided
block, while editing decreases and rejection increases.
Eight of the nine observed baseline missed errors also occur in this order
group.
We therefore report the order-stratified results as descriptive evidence
rather than attributing them to a single mechanism.

\subsection{Statistical Scope}
\label{app:user-study-statistics}

The study combines two levels of analysis.
Final-item quality outcomes are summarized over individual reviewed items,
for which the main-text comparisons use Fisher's exact tests.
Participant-level behavioral summaries use paired Wilcoxon signed-rank
tests because every participant experiences both conditions.

Because the study contains eight annotators and repeated observations within
each participant, the item-level tests should be interpreted together with
the participant-level and order-stratified results above rather than as
independent evidence from 510 separate annotators.
Accordingly, the main paper uses the prospective study primarily to evaluate
the deployed \emph{human-AI workflow} and the quality of its resulting
dataset, rather than to estimate a population-level effect of the
recommendation display in isolation.

The intervention also combines candidate curation and recommendation
display.
The study therefore evaluates their joint system-level effect.
Disentangling these components would require a factorial design in which
candidate selection and recommendation display are independently
randomized.

\subsection{Clustering, initial errors, and candidate selection}
\label{app:clustering}

\paragraph{Design of the model-guided list.}
In the model-guided condition, candidates are served by a deterministic rule:
five-question chunks alternate between the candidates with the highest
$p(\textsc{accept})$ and those with the highest $p(\textsc{edit})$, and
candidates predicted \textsc{reject} are never shown. All eight participants
therefore worked down the same ordered list: 50 distinct questions (5 warm-up,
20 \textsc{accept}-recommended, 25 \textsc{edit}-recommended), of which 18 were
seen by all eight participants. The list covers only the confidence tail:
$p(\textsc{accept}) \in [0.604, 0.667]$ and $p(\textsc{edit}) \in [0.922, 0.946]$.
The baseline presents questions in a participant-specific random order drawn from
the whole pool of 409 candidates (207 distinct questions). Only 17 questions
appear in both conditions, and none of the 13 baseline accepted errors is among
them. Presentations are thus nested within participants and, for the
model-guided arm, within a small set of shared questions.

\paragraph{Initial (pre-review) state.
The interface logs the original state of each item. For a presentation that ends
unedited (accept, reject, or pending), the final state equals the original state, so
its correctness label is the correctness of the original item. Because the
original state is identical across participants (verified for all 240 questions),
we propagate this label to every presentation of the same question. A question is
\emph{initially erroneous} if some unedited presentation is incorrect,
\emph{initially correct} if some unedited presentation is correct, and
\emph{undetermined} if it was only seen in edited form (or if labels conflict;
one question). Lower bounds count only confirmed errors; upper bounds also count
undetermined questions as erroneous.}

\paragraph{Statistical methods.
(i) Exact conditional tests stratified by participant: within each participant, the
condition labels of the accepted presentations are exchangeable under the null;
we convolve the per-participant hypergeometric distributions of the number of
errors in the model-guided arm. (ii) A participant-level sign-flip test on the
per-participant difference in accepted-set error rate ($2^8$ sign assignments).
(iii) Fisher tests on distinct questions. (iv) Clopper--Pearson bounds with
questions or participants as the unit. (v) A Bayesian logistic mixed model with
crossed random intercepts for participant and question, fixed effects for
condition and block order, and weakly informative normal priors (variational
Bayes). Because the model-guided arm has zero events, maximum-likelihood
estimation is degenerate (complete separation) and the posterior depends on the
prior; we report it as a robustness check on the direction of the effect only.}

\begin{table}[t]
\centering
\small
\caption{Robustness of the accepted-set error difference (model-guided 0/193
vs.\ baseline 13/210) to clustering and block order.}
\label{tab:robust}
\begin{tabular}{p{0.50\linewidth}p{0.42\linewidth}}
\toprule
Analysis & Result \\
\midrule
Fisher on presentations (reference, assumes independence) & $p = 0.0002$ \\
Exact test stratified by participant & $p = 0.0002$ \\
Leave-one-participant-out (8 analyses) & $p \in [0.0002, 0.007]$ \\
Participant-level sign-flip test & baseline worse for 6, tied for 2, better for 0; $p = 0.031$ \\
Distinct questions, Fisher & 0/44 vs.\ 13/174; $p = 0.076$; model-guided 95\% upper bound 6.6\% \\
Excluding the two participants with most baseline errors (9/13) & 0/116 vs.\ 4/125; $p = 0.12$ \\
Order A$\rightarrow$B (4 participants), stratified exact & 0/118 vs.\ 10/137; $p = 0.002$ \\
Order B$\rightarrow$A (4 participants), stratified exact & 0/75 vs.\ 3/73; $p = 0.115$ \\
Mixed model, condition effect (odds ratio) & 0.04 (95\% interval 0.006--0.27); prior-sensitive: 0.13 (0.04--0.41) and 0.003 ($<$0.001--0.13) \\
Mixed model, block order / block number (odds ratio) & 0.48 (0.16--1.4) / 0.86 (0.45--1.65) \\
\bottomrule
\end{tabular}
\end{table}

The effect is stable under participant clustering and block order: no single
participant drives the stratified result, the direction is the same in both order
groups, and the order and block terms are not significant (with wide intervals,
so small order effects cannot be excluded). Evidence at
the question level is weaker, because the model-guided arm rests on 44 distinct
accepted questions and the baseline errors are concentrated in two participants
(both processed the baseline after the model-guided block and at the highest
rates). The B$\rightarrow$A group is underpowered (3 baseline errors).

\begin{table}[t]
\centering
\small
\caption{Initial error rates by condition. ``Confirmed'' counts questions whose
original state is known to be incorrect; the upper bound adds undetermined
questions.}
\label{tab:initial}
\begin{tabular}{lrrrrr}
\toprule
 & Pres. & Questions & \multicolumn{2}{c}{Initial error, presentations (\%)} & Questions confirmed \\
 &       &           & confirmed & upper bound & erroneous \\
\midrule
Model-guided (all)  & 235 &  50 & 21.3 & 32.8 & 12 \\
\quad \textsc{accept} rec. &  85 &  20 &  0.0 & 14.1 &  0 \\
\quad \textsc{edit} rec.   & 110 &  25 & 45.5 & 51.8 & 12 \\
\quad warm-up              &  40 &   5 &  0.0 & 20.0 &  0 \\
Baseline            & 275 & 207 & 21.5 & 54.9 & 39 \\
\bottomrule
\end{tabular}
\end{table}

The model-guided condition did not receive a cleaner input set overall: the
confirmed initial error rate is 21.3\% vs.\ 21.5\%, and the \textsc{edit}-recommended
questions are markedly harder (12 of 21 determined questions erroneous, vs.\ 30 of
89 for baseline questions predicted \textsc{edit}). The \textsc{accept}-recommended
questions are clean (0 of 21 determined, vs.\ 8 of 37 for baseline questions
predicted \textsc{accept}). The model scores carry information about initial errors
(over the 158 questions with a determined original state, AUC 0.71 for
$p(\textsc{edit})$ and 0.26 for $p(\textsc{accept})$). Among presentations of
questions whose original state was erroneous, 0/50 ended as an incorrect accepted
item in the model-guided condition vs.\ 10/59 in the baseline; this contrast favors
the model-guided arm because a successful edit by a single baseline annotator
leaves the original state undetermined. Treating a fraction $q$ of the undetermined
presentations as initially erroneous, the exposure to initial errors is 21.3\% vs.\
21.5\% ($q{=}0$), 27.0\% vs.\ 38.2\% ($q{=}0.5$), and 32.8\% vs.\ 54.9\% ($q{=}1$),
so differences in exposure explain between 1\% and 40\% of the gap in errors per
presentation, and the remainder is attributable to the review outcome.

\begin{table}[t]
\centering
\small
\caption{Role of candidate selection. Pred.\ = class with the largest model
probability; ``accepted errors'' are incorrect accepted presentations.}
\label{tab:selection}
\begin{tabular}{p{0.40\linewidth}p{0.52\linewidth}}
\toprule
Analysis & Result \\
\midrule
Accepted errors, pred.\ \textsc{edit} & model-guided 0/75 vs.\ baseline 11/141; $p = 0.009$ \\
Accepted errors, pred.\ \textsc{accept} & model-guided 0/118 vs.\ baseline 2/64; $p = 0.12$ \\
Baseline presentations inside the model-guided region ($p(\textsc{accept})\ge0.604$ or $p(\textsc{edit})\ge0.922$) & 17 presentations; 0/16 accepted errors (95\% upper bound 17\%); the 13 baseline errors all lie outside \\
Baseline inside a relaxed region ($p(\textsc{accept})\ge0.55$ or $p(\textsc{edit})\ge0.85$) & 2/74 (2.7\%) vs.\ 11/136 (8.1\%) outside; vs.\ model-guided 0/193: $p = 0.076$ \\
Baseline, pred.\ \textsc{edit}: accepted-error rate vs.\ $p(\textsc{edit})$ & logistic slope $p = 0.48$; predicted rate at $p(\textsc{edit}){=}0.93$ is 10\% (95\% CI 4--23\%) \\
Baseline presentations of pred.\ \textsc{reject} questions & 7 (4 questions); 0 accepted errors \\
\bottomrule
\end{tabular}
\end{table}

Candidate selection and recommendation display are changed together, so their
contributions cannot be separated in this design; we report ranges. Class-level
selection does not explain the improvement, since the \textsc{edit}-recommended
questions are harder and still yield no accepted errors. Confidence-level selection
may: every baseline error lies outside the narrow high-confidence region served in
the model-guided condition, only 17 baseline presentations fall inside it
(0/16 errors, a bound too wide to be informative), and in a relaxed region the
baseline error rate falls to 2.7\%. If the baseline error rate in the relaxed
region applied to the whole baseline, selection would account for roughly half of
the gap ($6.2\% \rightarrow 2.7\%$); the data cannot rule out smaller or larger
shares. Attributing the effect to the recommendation display alone would require
the factorial design described in Appendix D.6, in which selection and display
are randomized independently.
\end{document}